\documentclass[11pt,reqno]{amsart}
\usepackage{amsmath,amssymb,mathtools,mathrsfs}
\usepackage[margin=28mm]{geometry}
\usepackage{float,graphicx,tikz}
\usetikzlibrary{arrows.meta}
\usepackage{hyperref}
\newcommand{\IA}{\mathbb A}
\newcommand{\IM}{\mathbb M}
\newcommand{\IT}{\mathbb T}
\newcommand{\II}{\mathbb I}
\newcommand{\V}{\mathbb V}
\newcommand{\E}{\mathbb E}
\newcommand{\R}{\mathbb R}
\newcommand{\N}{\mathbb N}
\renewcommand{\P}{\mathbb P}
\newcommand{\cA}{\mathcal A}
\newcommand{\cD}{\mathcal D}
\newcommand{\cF}{\mathcal F}
\newcommand{\cG}{\mathcal G}
\newcommand{\cK}{\mathcal K}
\newcommand{\cL}{\mathcal L}
\newcommand{\cN}{\mathcal N}
\newcommand{\cX}{\mathcal X}
\newcommand{\cY}{\mathcal Y}
\newcommand{\In}{\mathrm{in}}
\newcommand{\out}{\mathrm{out}}
\newcommand{\hidd}{\mathrm{hidd}}
\newcommand{\bou}{\mathrm{bou}}
\newcommand{\final}{\mathrm{final}}
\newcommand{\op}{\mathrm{op}}
\newcommand{\backvec}[1]{\overleftarrow{#1}}
\DeclareMathOperator{\Lip}{Lip}
\DeclareMathOperator{\ran}{ran}
\DeclareMathOperator{\Law}{Law}

\newtheorem{theorem}{Theorem}[section]
\newtheorem{prop}[theorem]{Proposition}
\newtheorem{lemma}[theorem]{Lemma}
\newtheorem{cor}[theorem]{Corollary}
\theoremstyle{definition}
\newtheorem{defi}[theorem]{Definition}
\newtheorem{nota}[theorem]{Notation}
\newtheorem{convention}[theorem]{Convention}
\newtheorem{setting}[theorem]{Setting}
\newtheorem{rem}[theorem]{Remark}

\numberwithin{equation}{section}
\newcommand{\bas}[1]{\begin{align}\begin{split} #1 \end{split}\end{align}}
\title[Mean-field representations and compact-domain convergence]{Maximal-update limits of neural networks: Operator representations, sample path regularity and uniform coupling bounds}
\author{Frederick Altrock} \author{Steffen Dereich}
\thanks{Institute of Mathematical Stochastics, Faculty of
Mathematics and Computer Science, University of M\"unster, Orl\'eans-Ring 10,
48149 M\"unster, Germany. E-mail:
\texttt{\{f.altrock, steffen.dereich\}@uni-muenster.de}.}
\date{}
\begin{document}
\raggedbottom
\begin{abstract}We construct the infinite-width activation fields
of neural networks trained under the maximal-update parametrization
($\mu P$) on the entire input domain, and prove a finite-width coupling
that is uniform on compact input sets. The considered networks have Gaussian
initialization and a fixed finite directed acyclic architecture.
The joint law of the limiting activations across all inputs and training steps
factors over the hidden vertices. The limiting forward fields admit a version with $C^1$ paths in the input.
The backward fields admit a version that is continuous in the input
and linear in the backward signal.

The construction assigns an independent isonormal Gaussian map to
each orientation of a hidden edge. In each direction, the initial
transport operator is the sum of its Gaussian map and the scaled
adjoint of the reverse-direction map. The adjoint accounts for the
dependence caused by reusing the same weight matrix in the backward propagation. 

Under regularity and width-ratio assumptions, we couple the finite
network with mutually independent copies of these limiting activations, 
one per hidden neuron. Of the constructed couplings we control the errors of the foward and backward activations over an arbitrary compact input set. 
Finally the finite-network outputs are uniformly close
on the compact set to a deterministic $C^1$ function. For each fixed training horizon and
error tolerance, the error tolerance is exceeded only with a stretched-exponentially small probability in the hidden width.

\end{abstract}
\maketitle
\tableofcontents
\newpage

\section{Introduction}
\label{sec:compact-op-introduction}
We study dense neural networks with Gaussian initialization on a fixed finite directed acyclic graph, trained under~$\mu P$ as introduced in \cite{yang2021tensorprogramsiv}. Each hidden vertex represents a layer of neurons. We fix a horizon of~$T$ training steps, deterministic training batches, losses, and coordinatewise update rules. Each update rule may use the full gradient history of its parameter. We let all hidden widths tend to infinity, with the source-to-target width ratio along each hidden edge converging to a finite positive limit.

Wide-network limits are commonly divided into lazy and feature-learning
regimes. In the classical neural-tangent regime, tangent features remain
asymptotically frozen
\cite{jacot2018ntk,lee2019wide,arora2019ntkexact}; the resulting fixed-kernel
dynamics need not be linear for general losses or adaptive optimizers
\cite{yang2021tensorprogramsiib,yang2023tensorprogramsivb}. In feature-learning
regimes, hidden representations evolve at leading order
\cite{geiger2020disentangle,woodworth2020kernelrich}. Nonlinear mean-field
limits describe such training dynamics for two-layer networks
\cite{rotskoff2018particles,sirignano2020meanfield,wojtowytsch2020twolayer}
and, under additional structural assumptions, for deeper networks
\cite{araujo2019meanfield,sirignano2022deepmeanfield,nguyen2023rigorous,fang2021featureflow,hajjar2024integrable}.

Tensor programs, introduced by Yang in his work on scaling limits of wide
networks with weight sharing~\cite{yang2019scalinglimits}, provide the principal architecture-independent
framework for such limits. Tensor Programs I-III develop a
representative-coordinate calculus for initialization, transpose evaluations,
and repeated use of a matrix and its transpose
\cite{yang2019tensorprogramsi,yang2020tensorprogramsii,yang2021tensorprogramsiii}.
Tensor Programs IIb treats finite-horizon training in the neural-tangent regime
\cite{yang2021tensorprogramsiib}; Tensor Programs IV identifies \(\mu P\) as a
feature-learning scaling \cite{yang2021tensorprogramsiv}.  Tensor Programs IVb \cite{yang2023tensorprogramsivb}
extended this to general entrywise optimizers, including nonstationary adaptive updates with memory. 

In \cite{altrock:hal-05765241} we coupled the finite network with independent neuron histories for finite-horizon $\mu P$ training with history-dependent coordinatewise update rules under pseudo-Lipschitz regularity. The error estimates covered only finitely many inputs. Theorem~\ref{thm:compact-op-uniform} extends the coupling to the full input domain, with $C^1$ forward paths and continuous backward paths. For each prescribed error tolerance, the theorem gives a stretched-exponential bound on the probability that the uniform error on a fixed compact input set exceeds that tolerance.

Another related contribution is that for residual networks with inverse-depth branch scaling, Chaintron, Chizat, and Maass~\cite[Sections~2.1, 2.3, and~3.2]{chaintron2026infiniteresnetsgaussianmean} identify the limiting training dynamics in a joint large-depth and large-embedding-dimension regime as gradient descent on a Gaussian Mean ODE. They formulate the forward and backward equations using scaled isonormal Gaussian maps and their Hilbert-space adjoints. Gaussian integration by parts expresses the Gaussian-adjoint contribution to the forward velocity as a response term in the dynamical mean-field equations. Before their preprint appeared, we had independently developed an operator representation for the fixed-depth limit in which adjoints of isonormal Gaussian maps account for the dependence between the forward and backward passes through the same hidden edge.

\subsection{Contributions}

\emph{Our first contribution} is to realize the forward and backward activations at each hidden vertex jointly on a path space over the full input domain. Theorem~\ref{thm:compact-op-full-law} establishes existence and uniqueness of the mean-field laws for all inputs and backward signals and shows that they can be realized by~$C^1$ forward paths and continuous backward paths. Moreover in our representation it is immediate that hidden layers decouple stochastically in the mean-field.

\emph{Our second contribution} is an operator representation  with the joint mean-field law as a solution of this representation. It uses a recursion on fixed~$L^2$ spaces with isonormal Gaussian maps and their Hilbert-space adjoints.

More specifically we associate layers with vertices in a graph. Each hidden vertex $v$ has an associated probability space $(\Omega_v,\mathcal F_v,\P_v)$. Write $H_v=L^2(\Omega_v,\mathcal F_v,\P_v)$. For each edge $e=(u,v)\in\bar\E_\hidd$ connecting two hidden vertices, we choose an isonormal Gaussian map~$\mathsf Z^{(e)}:H_u\to H_v$ so that the images are mutually independent for distinct edges. Write~$\backvec e=(v,u)$ for the edge reversal. Then backward propagation amounts to propagation among reversed edges $\backvec e$. The operator on $e$ for both forward and backward propagation across hidden layers/vertices is then given by
\begin{equation*}
 \Bigl[(1-r)^{t-1}\bigl(\mathsf Z^{(e)}+\mathfrak r^{(e)}(\mathsf Z^{(\backvec e)})^*\bigr)+\cK^{(e,t)}\Bigr]:\ H_u \longrightarrow H_v
\end{equation*}
Here~$(\mathfrak r^{(e)})^2$ is the limiting ratio of the width at~$u$ to the width at~$v$. The weight-decay rate is~$r$. The operator~$\cK^{(e,t)}$ accumulates the training updates as given by the optimizer. The forward and reverse edge's operators transitioning between the hidden Hilbert-spaces above are therefore scaled adjoints of one another. The exact representation is found in Definition~\ref{def:operator-mean-field-dynamics}.

\emph{Our third contribution} is to couple the finite-network activations with independent copies of the mean-field activation processes, each with the path law of its layer as in Theorem~\ref{thm:compact-op-full-law}. The forward and backward error bounds hold uniformly on any fixed compact input set. The forward activation functions are globally Lipschitz and~$C^1$. Their first derivatives, the coordinatewise optimizers, and the loss gradients are assumed to be pseudo-Lipschitz (Setting~\ref{setting:compact-op}). Writing~$d_{\min}$ for the smallest hidden width, we allow unequal widths provided the square roots of their ratios along hidden edges are within~$d_{\min}^{-1/2}$ of their strictly positive limits, as in~\eqref{eq:compact-op-ratios}.

For any compact set~$X$ in the input space~$\cX$ and any tolerance~$\varepsilon>0$, Theorem~\ref{thm:compact-op-uniform} couples the network with one joint forward and backward activation process per hidden neuron. These processes are independent across neurons, and each has the mean-field law of its layer. On an event of probability at least
\begin{equation*}
 1-C_\varepsilon\exp(-c_\varepsilon d_{\min}^{a_\varepsilon})\,,
\end{equation*}
all forward and backward pre- and post-activations in the hidden layers differ from their coupled fields by at most~$\varepsilon$, simultaneously over~$x\in X$ and~$t=1,\ldots,T$. We measure forward errors in the Euclidean norm and backward errors in the Frobenius norm, in each case dividing by the square root of the corresponding hidden width. On the same event, the realization functions are uniformly within~$\varepsilon$ of the deterministic~$C^1$ full network response~$\cG(t,\cdot)$ in Euclidean norm. 

To our knowledge, this is the first result for~$\mu P$ training that realizes both forward and backward activation fields on path spaces over the full input domain and couples them to their finite-width counterparts uniformly on compact input sets.

\section*{Use of AI}

We used Astra~6.2 and Sol~6.2 to find references and revise the exposition. These tools also helped us extend the coupling result to the backward activations. In particular, they helped us use the $L^2$ continuity of the Gaussian adjoint term to establish the existence of a continuous modification (Lemma~\ref{lem:compact-op-memory-continuity}).

\section{Architectures and finite training}
\label{sec:compact-op-setup}

We use the following notation in the article: $[n]=\{1,\ldots,n\}$ for $n\in\N$, with $[0]=\varnothing$, $\|\cdot\|_2$ for the Euclidean norm, $\|\cdot\|_{\op}$ for the matrix operator norm induced by the $L^2$-norm, $\|\cdot\|_{\mathrm F}$ for the Frobenius norm, and ${}^\dagger$ for transpose. For a matrix $Q$, $Q^+$ denotes its Moore--Penrose pseudoinverse. For normed spaces $E_1,E_2$, write $\mathcal L(E_1,E_2)$ for the space of bounded linear maps from $E_1$ to $E_2$ with the operator norm.

\subsection{Graphs and architectures}

In this section, we introduce the setting in which we work. We consider  DAG networks. More precisely we consider the following graphs.

\begin{defi}\label{graph identities}
  We call a tuple $(\V,\E)$ consisting of a finite set $\V$ (the set of vertices)
  and a subset $\E\subset \V\times \V$ (the set of edges) a \emph{directed graph}. A directed graph $(\V,\E)$ is said to be \emph{standard} if
  \begin{enumerate}
    \item $\V\neq\varnothing$ and it is acyclic,
    \item every vertex has at least one outgoing or incoming edge,
    \item every vertex with outdegree $0$ has indegree $1$, and
    \item there is no edge $(v_1,v_2)\in\E$ such that $v_1$ has indegree $0$ and $v_2$ has outdegree $0$.
  \end{enumerate}
\end{defi}

We will use families of realization functions that are specified as a DAG network by a standard directed graph and a width-assignment to the hidden layers/vertices. 
In this context, we will use the following graph notation, illustrated in Figure~\ref{fig:hidden-boundary-edge-notation}.

{\color{blue}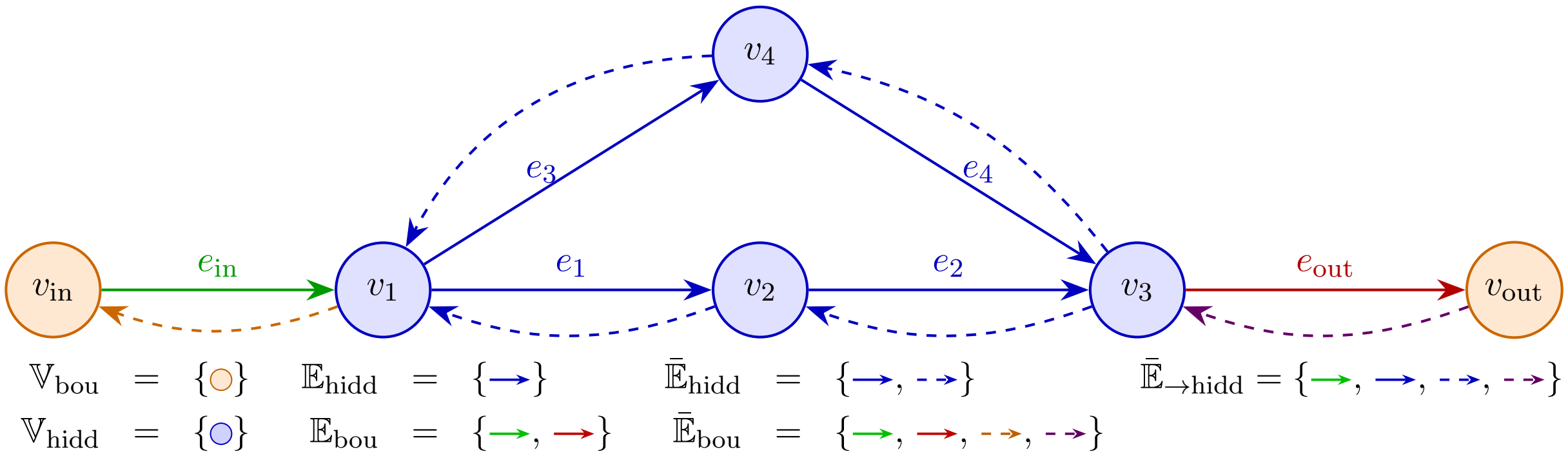
\begin{figure}[h]
	\centering
	\newcommand{\minicircle}[1]{\tikz[baseline=-0.55ex]\node[circle,draw=#1!75!black,fill=#1!18,minimum size=1.4ex,inner sep=0pt]{};}
	\newcommand{\miniarrow}[2]{\tikz[baseline=-0.55ex]\draw[-{Stealth[length=1.5mm]},#1!75!black,line width=0.75pt,#2] (0,0)--(1.15em,0);}
	\resizebox{\linewidth}{!}{%
	\begin{tikzpicture}[
		node/.style={circle, draw, minimum size=1cm, thick},
		bnode/.style={node, draw=orange!80!black, fill=orange!18},
		hnode/.style={node, draw=blue!75!black, fill=blue!12},
		inedge/.style={-{Stealth[length=3mm]}, thick, green!60!black},
		hidedge/.style={-{Stealth[length=3mm]}, thick, blue!75!black},
		outedge/.style={-{Stealth[length=3mm]}, thick, red!70!black},
		revhid/.style={-{Stealth[length=3mm]}, thick, blue!75!black, dashed},
		revtohidden/.style={-{Stealth[length=3mm]}, thick, violet!80!black, dashed},
		revtoboundary/.style={-{Stealth[length=3mm]}, thick, orange!80!black, dashed}
	]
		\node[bnode] (input) at (.5,0) {$v_{\mathrm{in}}$};
		\node[hnode] (n1) at (4,0) {$v_1$};
		\node[hnode] (n2) at (8,0) {$v_2$};
		\node[hnode] (n3) at (12,0) {$v_3$};
		\node[hnode] (n4) at (8,2.5) {$v_4$};
		\node[bnode] (term) at (16,0) {$v_{\mathrm{out}}$};

		\draw[inedge] (input) -- node[above] {$e_{\mathrm{in}}$} (n1);
		\draw[hidedge] (n1) -- node[above] {$e_1$} (n2);
		\draw[hidedge] (n2) -- node[above] {$e_2$} (n3);
		\draw[outedge] (n3) -- node[above] {$e_{\mathrm{out}}$} (term);
		\draw[hidedge] (n1) -- node[left,pos=.5] {$e_3$} (n4);
		\draw[hidedge] (n4) -- node[right,pos=.5] {$e_4$} (n3);

		\draw[revtoboundary,bend left=20] (n1) to (input);
		\draw[revhid,bend left=20] (n2) to (n1);
		\draw[revhid,bend left=20] (n3) to (n2);
		\draw[revtohidden,bend left=20] (term) to (n3);
		\draw[revhid,bend left=-30] (n4) to (n1);
		\draw[revhid,bend right=20] (n3) to (n4);
	\end{tikzpicture}}

	\vspace{0.25em}
	\normalsize
	\setlength{\tabcolsep}{3pt}
	\resizebox{\linewidth}{!}{%
	\begin{tabular}{@{}llll@{}}
	$\begin{array}[t]{rcl}
	\V_{\bou}&=&\{\minicircle{orange}\}\\[0.35em]
	\V_{\hidd}&=&\{\minicircle{blue}\}
	\end{array}$
	&
	$\begin{array}[t]{rcl}
	\E_{\hidd}&=&\{\miniarrow{blue}{}\}\\[0.35em]
	\E_{\bou}&=&\{\miniarrow{green}{},\,\miniarrow{red}{}\}
	\end{array}$
	&
	$\begin{array}[t]{rcl}
	\bar\E_{\hidd}&=&\{\miniarrow{blue}{},\,\miniarrow{blue}{dashed}\}\\[0.35em]
	\bar\E_{\bou}&=&\{\miniarrow{green}{},\,\miniarrow{red}{},\,\miniarrow{orange}{dashed},\,\miniarrow{violet}{dashed}\}
	\end{array}$
	&
	$\bar\E_{\to\hidd}=\{\miniarrow{green}{},\,\miniarrow{blue}{},\,\miniarrow{blue}{dashed},\,\miniarrow{violet}{dashed}\}$
	\end{tabular}}
	\caption{Boundary and hidden vertices and edge classes in the extended graph.}
	\label{fig:hidden-boundary-edge-notation}
\end{figure}}

\begin{nota}[Vertex and edge notation]\label{nota:graph1}
Let $(\V,\E)$ be a standard graph.
For $F\subset\V\times\V$ and $S\subset\V$, put
\[
 F_\In(S)=F\cap(\V\times S),\qquad
 F_\out(S)=F\cap(S\times\V).
\]
For a singleton $S=\{v\}$, we also write $F_\In(v)$ and $F_\out(v)$.
The input, output, boundary, and hidden vertex sets are defined as
\[
 \begin{aligned}
 \V_\In&=\{v\in\V:\E_\In(v)=\varnothing\},&
 \V_\out&=\{v\in\V:\E_\out(v)=\varnothing\},\\
 \V_\bou&=\V_\In\cup\V_\out,&
 \V_\hidd&=\V\setminus\V_\bou.
 \end{aligned}
\]
For $e=(u,v)\in\V\times\V$, its reversal is $\backvec e=(v,u)$.
For edge sets, $\backvec F=\{\backvec e:e\in F\}$, and $\bar\E=\E\cup\backvec\E$ is the extended edge set.
The hidden and boundary edge sets are
\[
 \begin{aligned}
 \E_\hidd&=\E\cap(\V_\hidd\times\V_\hidd),&
 \E_\bou&=\E\setminus\E_\hidd,\\
 \bar\E_\hidd&=\bar\E\cap(\V_\hidd\times\V_\hidd),&
 \bar\E_\bou&=\bar\E\setminus\bar\E_\hidd.
 \end{aligned}
\]
Also put $\bar\E_{\to\hidd}=\bar\E\cap(\V\times\V_\hidd)$.
Edges in $\E_\out(\V_\In)$ and $\E_\In(\V_\out)$ are called \emph{input edges} and \emph{output edges}, respectively.
The input, output, and hidden vertex sets are nonempty, and every boundary edge has one endpoint in $\V_\bou$ and the other in $\V_\hidd$.
For $v\in\V_\out$, denote its unique incoming edge by $e_v^{\mathrm{out}}$.
\end{nota}

\begin{defi}\label{defn Arch}\ \\[-1.3em]
  \begin{enumerate}
  \item[(1)]
	A tuple $\IA = (\V,\E,\Psi)$ consisting of
	\begin{itemize} \item the \emph{forward graph}, a standard graph $(\V,\E)$,
		\item the \emph{forward activation functions}, a collection of real functions $\Psi=(\Psi^{(e)})_{e\in \E\setminus \E_\out(\V_\In)}$ such that, for every $e=(v_1,v_2)\in \E\setminus \E_\out(\V_\In)$, one has $\Psi^{(e)} \in C^1(\R^{\E_\In(v_1)})$.
	\end{itemize}
	is called an \emph{architecture}.
\item[(2)] For an architecture $\IA$
	 the sets
	\bas{\label{ggdfsgsdfg}
		\cX := \R^{\V_\In}\text{ \ \ \ and \ \ \ } \cY := \R^{\V_\out}.
	}
	are called the \emph{input and output spaces} of  $\IA$.
	
\item[(3)]
	For an architecture $\IA$ we call a mapping
	$\cD:\V\to\N$ \emph{sequence of widths} if it satisfies the following:
	\begin{itemize}\item
		      there exists $d_\final\in\N$ such that for all  $(v_1,v_2)\in \E_\In(\V_\out)$ one has $\cD(v_1)=d_\final$ and
		\item for all $v\in\V_\In\cup\V_\out$ one has $\cD(v)=1$.
	\end{itemize}
\end{enumerate}	
\end{defi}

In the definition of an architecture, activation functions are specified for all edges except those leaving input vertices. For edges leaving input vertices, we use the following convention.

\begin{convention}\label{conv_init}
For an architecture $\IA$ and every $e=(v_1,v_2)\in \E_\out(\V_\In)$, we denote by $\Psi^{(e)}: \cX\to \R$ the projection onto the source input vertex $v_1$, that is,
\bas{
\Psi^{(e)}(x)=x_{v_1}.
} 
\end{convention}

\subsection{Forward evaluations}
An architecture together with a sequence of widths determines the dimensions of all weight matrices. We now define the corresponding parameter space and the forward propagation of a finite network. The construction proceeds edge by edge and defines the post-activation and pre-activation associated with each edge.

\begin{defi}\label{forward construction} Let $\IA$ be an architecture and $\cD$ a sequence of widths.
	\begin{enumerate}
		\setlength\itemsep{1.5em}
		\item[(i)] 
		      We call the set
		      \bas{
			      \Theta = \prod_{(v_1,v_2)\in \E}\R^{\cD(v_2)\times \cD(v_1)}
		      }
		      the
		      \emph{parameter space of the architecture $\IA$ with widths $\cD$} and 
		      denote its elements in the form
		      \bas{
			      \theta=(W^{(e)})_{e\in\E}\in\Theta\label{eq:8534675}
		      }
		      with $W^{(e)}\in \R^{\cD(v_2)\times \cD(v_1)}$ for all $e=(v_1,v_2)\in\E$. We call $W^{(e)}$ the \emph{weight matrix} of the edge $e$.
		\item[(ii)] For every $\theta\in\Theta$, define recursively the family of mappings
		      \bas{
			      A^{(e,\theta)}:\cX\longrightarrow \R^{\cD(v_1)}\qquad \text{ and }\qquad G^{(e,\theta)}:\cX\longrightarrow \R^{\cD(v_2)} 
		      }
		     indexed by the edges  $e=(v_1,v_2)\in\E$ by following the following rules. For every edge $e=(v_1,v_2)\in \E$, $i=1,\dots,\cD(v_1)$ and $j=1,\dots,\cD(v_2)$, let 
		    		      		      \bas{\label{forward post activation}
			      A^{(e,\theta)}_i(x) = \left\{\begin{array}{ll}
				      x_{v_1},                                                               & \text{if } v_1\in\V_\In ,\\
				      \Psi^{(e)}\bigl([G_i^{(e',\theta)}(x)]_{e'\in \E_\In(v_1)}\bigr), & \text{otherwise},        \\\end{array}\right.
		      }
		      and

		      \bas{\label{forward pre activation}
		      G^{(e,\theta)}_j( x)=(W^{(e)}
		      A^{(e,\theta)}(x))_j,
		      }

		      For each edge $e\in\E$, we call $A^{(e,\theta)}$ the \emph{post-activation flowing into $e$ at parameter $\theta$} and $G^{(e,\theta)}$ the \emph{forward pre-activation of $e$ at parameter $\theta$}.
		\item[(iii)] We call
		      \bas{
			      G^{(\theta)}:\cX\longrightarrow\cY,
		      \qquad
			      x\longmapsto G^{(\theta)}(x):=(G^{(e_\out(v),\theta)}(x))_{v\in\V_\out},
		      }
		      where $e_\out(v)$ is  the unique edge in $\E_\In(v)$, 		      
		      \emph{realization function for the parameter $\theta$}.
	\end{enumerate}
\end{defi}
\begin{rem}
The above formalism includes bias terms only in an implicit way: Biases at hidden vertices can be incorporated by adding an input vertex $v_{\mathrm{bias}}$ whose input value is fixed to $1$. To add a bias contribution at a hidden vertex $v$, one adds an edge from $v_{\mathrm{bias}}$ to $v$ and adapts the corresponding activation functions accordingly.

We do not include output biases in order to avoid additional case distinctions. Extending the formalism to include them is straightforward: one adds one scalar bias parameter for each output vertex. These parameters may be assumed to be initialized at zero, since any deterministic initial output bias can be absorbed into a translation of the corresponding loss functions. Their training dynamics are then modified by the corresponding bias updates.
\end{rem}

\begin{convention}\label{conv:parameter_coordinates}
	Let $\IA$ be an architecture equipped with a sequence of widths $\cD$. The dimension of $\Theta$ is \bas{
		\dim(\Theta):=\sum_{(v_1,v_2)\in \E}\cD(v_2)\cD(v_1).
	}
	After fixing an enumeration of the entries of the matrices $(W^{(e)})_{e\in\E}$, we may represent $\theta\in\Theta$ as a vector
	\bas{ \theta=(\theta_i)_{i=1,\dots,\dim(\Theta)}\in \R^{\dim(\Theta)}.
	}
	The particular choice of the enumeration will have no relevance in our considerations. It is only important to use one enumeration consistently.
	Moreover, when taking the gradient $\nabla _\theta$ of $\theta$-dependent functions, we view these as functions on $\R^{\dim(\Theta)}$.
	Whenever a derivative with respect to a weight matrix entry is used, we view the function as a function on the product space $\Theta$ and keep all other entries fixed. Thus, for $e\in\E$ and matrix indices $i,j$, the symbol $\partial_{W^{(e)}_{i,j}}$ denotes the corresponding coordinate derivative on $\Theta$.
\end{convention}

\subsection{Backward pass}\label{sec:compact-op-backward-pass}

At a fixed network parameter $\theta$, the backward pass uses the forward pre-activations at input $x$ and a backward signal $z\in\cY$.
For an architecture $\IA=(\V,\E,\Psi)$, we call $(\V,\bar\E)$ its \emph{extended graph}, where $\bar\E=\E\cup\backvec\E$ as in Notation~\ref{nota:graph1}.

\begin{defi}[Backward activation functions]\label{defin backward activation}
Let $\IA=(\V,\E,\Psi)$ be an architecture.
For every $e=(u,v)\in\E\setminus\E_\In(\V_\out)$, define
\begin{equation}\label{eq:compact-op-backward-function}
 \Psi^{(\backvec e)}:\R^{\E_\In(v)}\times\R^{\E_\out(v)}\longrightarrow\R;\quad
 \Psi^{(\backvec e)}(x,z)=
 \sum_{\mathfrak e\in\E_\out(v)}\partial_{x_e}\Psi^{(\mathfrak e)}(x)\,z_{\mathfrak e}.
\end{equation}
The first argument is indexed by the forward edges entering $v$, and the second by the forward edges leaving $v$.
For every $e=(u,v)\in\E_\In(\V_\out)$, put $\Psi^{(\backvec e)}(z)=z_v$ for all $z\in\cY$.
These are the \emph{backward activation functions}; together with the forward activation functions they form the \emph{extended family of activation functions}.
\end{defi}

\begin{nota}[Backward weights and activations]\label{nota:backward_weights_and_activations}
Let $\IA$ be an architecture, $\cD$ a sequence of widths, and $\theta=(W^{(e)})_{e\in\E}\in\Theta$ a network parameter.
For every $e=(u,v)\in\E$, define the \emph{rescaled transpose matrix}
\begin{equation}\label{def W backward}
 W^{(\backvec e,\theta)}
 =\begin{cases}
 d_\final(W^{(e)})^\dagger,&v\in\V_\out,\\
 \sqrt{\cD(u)/\cD(v)}\,(W^{(e)})^\dagger,&v\notin\V_\out.
 \end{cases}
\end{equation}
For every $e=(u,v)\in\E$, define
$A^{(\backvec e,\theta)}:\cX\times\cY\to\R^{\cD(v)}$ and
$G^{(\backvec e,\theta)}:\cX\times\cY\to\R^{\cD(u)}$ in reverse topological order, for all $(x,z)\in\cX\times\cY$ and $i\in[\cD(v)]$, by
\begin{equation}\label{eq:compact-op-finite-backward}
 \begin{aligned}
 A_i^{(\backvec e,\theta)}(x,z)
 &=\begin{cases}
 z_v,&v\in\V_\out,\\
 \Psi^{(\backvec e)}\!\left(
 [G_i^{(\mathfrak e,\theta)}(x)]_{\mathfrak e\in\E_\In(v)},
 [G_i^{(\backvec{\mathfrak e},\theta)}(x,z)]_{\mathfrak e\in\E_\out(v)}
 \right),&v\in\V_\hidd,
 \end{cases}\\
 G^{(\backvec e,\theta)}(x,z)&=W^{(\backvec e,\theta)}A^{(\backvec e,\theta)}(x,z).
 \end{aligned}
\end{equation}
For every $e\in\E$, these are the \emph{backward post-activation} and \emph{backward pre-activation} of $\backvec e$ with parameter $\theta$.
For fixed $x$, both are linear in $z$; write $A^{(\backvec e,\theta)}(x)$ and $G^{(\backvec e,\theta)}(x)$ for the corresponding operators on $\cY$.
\end{nota}

\subsection{Maximal-update training}

We now specify the initialization and update rule for training under the maximal-update parametrization ($\mu P$) introduced in \cite{yang2021tensorprogramsiv}.

\begin{defi}\label{def:mup_init}
	Let $\IA$ be an architecture and let $\cD$ be a sequence of widths. We call a $\Theta$-valued random parameter
	\bas{
		\theta(0) = (W^{(e)}(0))_{e\in\E}
	}
	\emph{$\mu P$-initialization} if all entries of the matrices are independent and, for each $e=(v_1,v_2)\in\E$
	\begin{itemize}
		\item the entries of $W^{(e)}(0)$ are $\cN(0,\frac{1}{\cD(v_1)})$-distributed for $v_2\notin\V_\out$,
		\item the entries of $W^{(e)}(0)$ are $\cN(0, \frac1{\cD(v_1)^2})$-distributed for $v_2\in \V_\out$.
	\end{itemize}
\end{defi}
\begin{rem}
	Under \emph{standard fan-in initialization}, the entries of each matrix $W^{(e)}(0)$ would be i.i.d.\ $\cN(0,\frac{1}{\cD(v_1)})$-distributed.
\end{rem}

The preceding definition specifies the initial weight matrices in the parameterization used by the optimization algorithm. To define the dynamical system describing the training we fix a training setup: 

\begin{defi}\label{training setup}
	Let $\IA=(\V,\E,\Psi)$ be an architecture, let $\cX,\cY$ be its input and output spaces, and let $\mathfrak b,T\in\N$.
	A \emph{training setup for $\IA$ with time horizon~$T$ and batch size $\mathfrak b$} is a tuple
	\bas{
		\IM =\bigl(\underbrace{ (\varphi^{(e,t)})_{t\in[T],e\in\E},   r}_{\text{algorithm specifications}} ;\underbrace{(\mathbf x^{(t)})_{t\in[T]}, (\cL_k^{(t)})_{t\in[T],k\in[\mathfrak b]}}_{\text{training batches and losses}} \bigr)
	}
	consisting of
	\begin{itemize}
		\item functions $\varphi^{(e,t)}\in C(\R^{t\times \mathfrak b})$ $(t\in[T], e\in\E)$, the \emph{optimizers},
		\item $r\in \R$, the \emph{weight-decay rate},
		\item training batches $\mathbf x^{(t)}=(x_k^{(t)})_{k\in[\mathfrak b]}\in \cX^{\mathfrak b}$ for every $t\in[T]$, and
		\item $C^1$-functions $\cL_k^{(t)}:\cY\to\R$, $t\in[T]$, $k\in[\mathfrak b]$, the \emph{training losses}.
	\end{itemize}
\end{defi}

\begin{rem}
	The optimizers in a training setup may depend on both the edge and the time step. This includes learning-rate schedules, since a time-dependent learning rate can be absorbed into the optimizer $\varphi^{(e,t)}$. The weight-decay rate is kept common to all edges here, although the same formalism could be extended to edge-dependent weight-decay rates.
\end{rem}
We now combine an architecture, a training setup, and a sequence of widths to define the finite training dynamics.

The update uses two edge-dependent scaling factors. The factor $\beta^{(e)}$ rescales the coordinate derivatives to a non-degenerate order-one scale before they are passed to the optimizer. Without this normalization, the optimizer inputs may converge to zero or diverge as the widths tend to infinity. In the former case, the local behavior of the optimizer near zero, typically its linearization, becomes predominant; in the latter case, the asymptotic behavior of the optimizer at large arguments becomes predominant and may fail to yield a finite, well-defined limit. The factor $\gamma^{(e)}$ subsequently rescales the optimizer output so that the aggregate effect of the matrix update remains well defined in the limit.

\begin{defi}\label{def:finite_training_dynamics}
Let $\IA$ be an architecture equipped with a sequence of widths $\cD$ and let $\IM$ be a training setup for $\IA$ as in Definition~\ref{training setup}. We call the $\Theta$-valued stochastic process $(\theta(t))_{t=0,\dots,T}$ \emph{an $[\IA,\IM,\cD]$-training} if $\theta(0)$ is a $\mu P$-initialization as in Definition~\ref{def:mup_init} and if, for every $t\in[T]$, every edge $e=(v_1,v_2)\in\E$, and all $i\in[\cD(v_2)]$, $j\in[\cD(v_1)]$,
\bas{\label{gdsfsgds}
    W^{(e)}_{i,j}(t)=W^{(e)}_{i,j}(t-1)-\gamma^{(e)}\,\varphi^{(e,t)}\Big(\Big[\beta^{(e)}\,\partial_{W^{(e)}_{i,j}}\cL_k^{(s)}(G^{(\theta(s-1))}(x_k^{(s)}))\Big]_{\substack{s\in[t]\\ k\in[\mathfrak b]}}\Big)-r\,W^{(e)}_{i,j}(t-1),
}
where for every edge $e=(v_1,v_2)\in\E$ 
\bas{
    \gamma^{(e)}:=\cD(v_1)^{-1},
    \qquad
    \beta^{(e)}:=\begin{cases}
        1, & \text{if }e\in\E_\In(\V_\out),\\
        \sqrt{\cD(v_2)d_\final}, & \text{otherwise.}
    \end{cases}
}
\end{defi}

At training step $s$, both passes are evaluated at $\theta(s-1)$, with the loss gradient as the backward signal. The following lemma, recalled from~\cite{altrock:hal-05765241}, expresses the update in terms of the forward and backward post-activations.

\begin{lemma}[Training update in terms of post-activations]\label{lem:compact-op-finite-training-update}
Let $(\theta(t))_{t=0}^T$ be an $[\IA,\IM,\cD]$-training. For every $s\in[T]$ and $k\in[\mathfrak b]$, put
\[
 z_k^{(s)}:=\nabla\cL_k^{(s)}\bigl(G^{(\theta(s-1))}(x_k^{(s)})\bigr).
\]
Then almost surely, for every $t\in[T]$, $e=(u,v)\in\E$, $i\in[\cD(v)]$, and $j\in[\cD(u)]$,
\begin{equation}\label{eq:compact-op-activation-training-update}
 \begin{aligned}
 W_{ij}^{(e)}(t)
 &= (1-r)W_{ij}^{(e)}(t-1)-\gamma^{(e)}\varphi^{(e,t)}\!\left(
   \bigl[q_{ij,k}^{(e,s)}\bigr]_{\substack{s\in[t]\\ k\in[\mathfrak b]}}
 \right),\\
 q_{ij,k}^{(e,s)}
 &:=A_i^{(\backvec e,\theta(s-1))}(x_k^{(s)},z_k^{(s)})\,
 A_j^{(e,\theta(s-1))}(x_k^{(s)}).
 \end{aligned}
\end{equation}
\end{lemma}

\section{Main results}
\label{sec:compact-op-main}

We begin with the operator representation of the mean-field dynamics: bounded operators between fixed $L^2$ spaces replace the weight matrices, and the initial operators are built from isonormal Gaussian maps and their adjoints. Theorem~\ref{thm:compact-op-full-law} shows that this representation determines a unique joint law for the forward and backward activations at each hidden vertex. The forward paths are $C^1$ on all of $\cX$. The backward paths are continuous on $\cX$ with values in $\cY^*$, so they give a linear functional of the backward signal at each input. These paths can be restricted to any input set without constructing a new law.

Theorem~\ref{thm:compact-op-uniform} couples the finite network with one independent copy of the corresponding joint activation paths per hidden neuron. For any fixed compact input set and error tolerance, the same coupling controls the normalized activation errors at every input in the set and every training step. It also bounds the output error relative to the deterministic mean-field response. The failure probability is stretched-exponentially small in the minimum hidden width.

\subsection{Operator representation of the mean-field dynamics}

We begin by defining the mean-field operator representation. For bounded linear maps $L:E_1\to E_2$ and $B:E_2\to E_3$, we write $BL$ for their composition $B\circ L$.

\begin{defi}[Mean-field operator representation]
\label{def:operator-mean-field-dynamics}
Let $\IA=(\V,\E,\Psi)$ be an architecture with input and output spaces $\cX,\cY$, let $T,\mathfrak b\in\N$, and 
\[\IM=\bigl((\varphi^{(e,t)})_{e\in\E,\,t\in[T]},r; ((x_k^{(t)})_{k\in[\mathfrak b]})_{t\in[T]},(\cL_k^{(t)})_{t\in[T],\,k\in[\mathfrak b]}\bigr)\]
be a training setup for $\IA$ with time horizon $T$ and batch size $\mathfrak b$.
Let $(\mathfrak r^{(e)})_{e\in\E_\hidd}$ be strictly positive constants, and put $\mathfrak r^{(\backvec e)}:=(\mathfrak r^{(e)})^{-1}$ for $e\in\E_\hidd$. Let $r$ be the weight-decay rate of $\IM$.
A \emph{mean-field operator representation induced by $[\IA,\IM,(\mathfrak r^{(e)})_{e\in\E_\hidd}]$} consists of the spaces, operators, and fields specified below.

\begin{enumerate}
\setlength\itemsep{1em}
\item \label{item:operator-mf-spaces}\emph{Probability spaces and initial operators.}
For each $v\in\V_\hidd$, choose a probability space
$(\Omega_v,\mathcal F_v,\P_v)$ and put $H_v:=L^2(\Omega_v,\P_v;\R)$.
For each $v\in\V_\bou$, put $H_v:=\R$.
For $v\in\V_\hidd$, write $\E_v$ for integration over $\Omega_v$.\footnote{The spaces $H_v$ carry their standard inner products: $\langle a,b\rangle_{H_v}=\E_v[ab]$ for $v\in\V_\hidd$ and $\langle a,b\rangle_{H_v}=ab$ for $v\in\V_\bou$.}

For every $e=(v_1,v_2)\in\bar\E_{\to\hidd}$, choose an isonormal Gaussian process on $H_{v_1}$, viewed as a linear isometry
\begin{equation}\label{eq:operator-mf-gaussian-map}
 \mathsf Z^{(e)}:H_{v_1}\longrightarrow H_{v_2},
\end{equation}
so that their images $\mathfrak G^{(e)}:=\operatorname{ran}\mathsf Z^{(e)}$ are mutually independent (when the images lie in the same $H_v$).
In particular the isometry property gives
\[
 \E_{v_2}\bigl[(\mathsf Z^{(e)}a)(\mathsf Z^{(e)}b)\bigr]
 =\langle a,b\rangle_{H_{v_1}}
 \qquad \forall a,b\in H_{v_1}.
\]
At each hidden vertex $v$, require
\[
 \mathcal F_v=\bigvee_{\mathfrak e=(u,v)\in\bar\E_\In(v)}
 \sigma\bigl(\mathsf Z^{(\mathfrak e)}a:\ a\in H_u\bigr).
\]
The Hilbert-space adjoint satisfies
\[
 (\mathsf Z^{(e)})^*:H_{v_2}\longrightarrow H_{v_1},
 \qquad
 (\mathsf Z^{(e)})^*=(\mathsf Z^{(e)})^{-1}P_{\mathfrak G^{(e)}},
\]
where the inverse is taken on $\mathfrak G^{(e)}$ and $P_{\mathfrak G^{(e)}}$ denotes orthogonal projection in $H_{v_2}$.
For every $e=(v_1,v_2)\in\bar\E$, define 
\begin{equation}\label{eq:operator-mf-initial}
  \mathsf T^{(e)}:H_{v_1}\to H_{v_2};\ a\mapsto
 \begin{cases}
 \mathsf Z^{(e)}a+\mathfrak r^{(e)}(\mathsf Z^{(\backvec e)})^*a,
       &e\in\bar\E_\hidd,\\[0.3em]
 \mathsf Z^{(e)}a,&e\in\bar\E_\out(\V_\bou),\\[0.3em]
 (\mathsf Z^{(\backvec e)})^*a,&e\in\bar\E_\In(\V_\bou).
 \end{cases}
\end{equation}
\item \label{item:operator-mf-activation-rules}\emph{Pre- and post-activation rules.}
For every forward edge $e=(v_1,v_2)\in\E$, the activation maps have domains and codomains
\[
  \begin{aligned}\label{nhtdgsdg}
 \cA^{(e)}&:[T]\times\cX\longrightarrow H_{v_1},
 &\mathcal G^{(e)}&:[T]\times\cX\longrightarrow H_{v_2},\\
 \cA^{(\backvec e)}&:[T]\times\cX\longrightarrow\mathcal L(\cY,H_{v_2}),
 &\mathcal G^{(\backvec e)}&:[T]\times\cX\longrightarrow\mathcal L(\cY,H_{v_1}).
 \end{aligned}
\]
We call $(\cA^{(e)})_{e\in\bar\E}$ the \emph{mean-field post-activations} and $(\mathcal G^{(e)})_{e\in\bar\E}$  \emph{mean-field pre-activations}.

For every $t\in[T]$, $x\in\cX$, and $e=(u,v)\in\bar\E$, set $\cA^{(e)}(t,x):=x_u$ if $e\in\E$ and $u\in\V_\In$, and $\cA^{(e)}(t,x):z\mapsto z_u$ if $e\in\backvec\E$ and $u\in\V_\out$. For all $e\in\bar\E$, the pre-activation rule is
\begin{equation}\label{eq:operator-mf-preactivation}
 \boxed{\mathcal G^{(e)}(t,x)
 =\bigl((1-r)^{t-1}\mathsf T^{(e)}+\mathcal K^{(e,t)}\bigr)\cA^{(e)}(t,x).}
\end{equation}
For $\backvec e\in\bar\E_{\to\hidd}$, the post-activation rule is
\begin{equation}\label{eq:operator-mf-postactivation}
 \boxed{\cA^{(e)}(t,x)=\begin{cases}
 \Psi^{(e)}\bigl([\mathcal G^{(e')}(t,x)]_{e'\in\E_\In(u)}\bigr),
 &\text{if }e\in\E,\\[0.3em]
 \displaystyle\sum_{\mathfrak e\in\E_\out(u)}
    \partial_{g_{\backvec e}}\Psi^{(\mathfrak e)}\bigl([\mathcal G^{(e')}(t,x)]_{e'\in\E_\In(u)}\bigr)\,
    \mathcal G^{(\backvec{\mathfrak e})}(t,x),
 &\text{if }e\in\backvec\E.
 \end{cases}}
\end{equation}

\item \emph{Operators $\mathcal K^{(e,t)}$ and updates.}
For every forward edge $e=(u,v)\in\E$ and $t\in[T+1]$, let
\[
 \kappa^{(e,t)}:\R^{1\times(t-1)\mathfrak b}\longrightarrow H_u
\]
be the Borel measurable map given, for $\eta=(\eta_{\tau,\ell})_{\tau\in[t-1],\,\ell\in[\mathfrak b]}$, by
\begin{equation}\label{eq:operator-mf-kernel-update}
 \boxed{\kappa^{(e,t)}(\eta)
 :=-\sum_{s=1}^{t-1}(1-r)^{t-1-s}\,
 \varphi^{(e,s)}\!\left(
 \left[\eta_{\tau,\ell}\,\cA^{(e)}(\tau,x_\ell^{(\tau)})\right]_{\substack{\tau\in[s]\\ \ell\in[\mathfrak b]}}
 \right).}
\end{equation}
For $t=1$, the empty sum gives $\kappa^{(e,1)}=0$.
For $t\in[T+1]$, the bounded linear operator $\mathcal K^{(e,t)}:H_u\to H_v$ is given, for every $a\in H_u$, by
\begin{equation}\label{eq:operator-mf-operator-update}
 \boxed{\mathcal K^{(e,t)}a
 =\left\langle
 \kappa^{(e,t)}\!\left(
 \left[\cA^{(\backvec e)}(s,x_\ell^{(s)})\,\mathfrak z_\ell^{(s)}\right]_{\substack{s\in[t-1]\\ \ell\in[\mathfrak b]}}
 \right),a\right\rangle_{H_u}.}
\end{equation}
Here $\mathfrak z_\ell^{(s)}$ is the training error signal defined in item~4. For $v\in\V_\hidd$, we evaluate $\kappa^{(e,t)}$ and take the inner product in $H_u$ pointwise in $\omega_v\in\Omega_v$.
For the reverse edge, set
\begin{equation}\label{eq:operator-mf-reverse-operator}
 \mathcal K^{(\backvec e,t)}:=
 \begin{cases}
 \mathfrak r^{(\backvec e)}(\mathcal K^{(e,t)})^*,&e\in\E_\hidd,\\[0.3em]
 (\mathcal K^{(e,t)})^*,&e\in\E_\bou.
 \end{cases}
\end{equation}

\item \emph{Mean-field response and error signals.}
For each $v\in\V_\out$, let $e_v^{\mathrm{out}}$ denote its unique incoming forward edge. Define the deterministic \emph{mean-field response}
\begin{equation}\label{eq:operator-mf-realization}
 \mathcal G:[T]\times\cX\longrightarrow\cY,
 \qquad
 \mathcal G(t,x)
 :=\bigl(\mathcal G^{(e_v^{\mathrm{out}})}(t,x)\bigr)_{v\in\V_\out}.
\end{equation}
For $t\in[T]$ and $\ell\in[\mathfrak b]$, define the \emph{mean-field training error signals} by
\begin{equation}\label{eq:operator-mf-training-error}
 \mathfrak z_\ell^{(t)}
 :=\nabla\cL_\ell^{(t)}\!\left(\mathcal G(t,x_\ell^{(t)})\right).
\end{equation}
These signals are deterministic.

\end{enumerate}
\end{defi}

\subsection{Assumptions and full-domain laws}

Throughout this section, we assume the following setting.

\begin{setting}[Architecture, training, and width ratios]
\label{setting:compact-op}
\leavevmode
\begin{enumerate}
\setlength\itemsep{0.5em}
\item \emph{Architecture and activation functions.}
Let $\IA=(\V,\E,\Psi)$ be an architecture with input and output spaces $\cX,\cY$.
Every forward activation function is globally Lipschitz.
For every $e=(u,v)\in\E\setminus\E_\out(\V_\In)$ and $\mathfrak e\in\E_\In(u)$, the first partial derivative
$\partial_{g_{\mathfrak e}}\Psi^{(e)}:\R^{\E_\In(u)}\to\R$ is pseudo-Lipschitz (cf.\ Definition~\ref{def:compact-op-pseudo-lipschitz}).

\item \emph{Training setup.}
Let $T,\mathfrak b\in\N$, and let
\[
 \IM=\bigl((\varphi^{(e,t)})_{e\in\E,\,t\in[T]},r; ((x_k^{(t)})_{k\in[\mathfrak b]})_{t\in[T]},(\cL_k^{(t)})_{t\in[T],\,k\in[\mathfrak b]}\bigr)
\]
be a training setup for $\IA$ with time horizon $T$ and batch size $\mathfrak b$.
For every $t\in[T]$ and $e\in\E$, the optimizer $\varphi^{(e,t)}:\R^{[t]\times[\mathfrak b]}\to\R$ is pseudo-Lipschitz.
For every $t\in[T]$ and $k\in[\mathfrak b]$, the loss-gradient map $\nabla\cL_k^{(t)}:\cY\to\cY$ is pseudo-Lipschitz.

\item \emph{Limiting width ratios.}
Let $(\mathfrak r^{(e)})_{e\in\E_\hidd}$ be strictly positive constants and put
$\mathfrak r^{(\backvec e)}:=(\mathfrak r^{(e)})^{-1}$ for $e\in\E_\hidd$.
\end{enumerate}
\end{setting}

Our first theorem establishes the existence of the operator representation on the full domain and uniqueness in law of its activation fields. On finite sets this is another representation of the law recalled in Appendix~\ref{sec:compact-op-finite-mf}: for finite $X\subseteq\cX$ containing the training inputs and finite $Z\subseteq\cY$, Proposition~\ref{prop:compact-op-identification} identifies the product of the vertex laws $\mu_{X,Z}^{(v)}$ with the finite-sample law $\nu_{X,Z}$. Moreover, these laws can be realized with $C^1$ forward paths and continuous backward paths.

\begin{theorem}[Full-domain mean-field operator representation]
\label{thm:compact-op-full-law}
Under Setting~\ref{setting:compact-op}, there exists a mean-field operator representation in the sense of Definition~\ref{def:operator-mean-field-dynamics}. The law of the activations and the deterministic response $\cG:[T]\times\cX\to\cY$ defined in \eqref{eq:operator-mf-realization} are unique. In particular, neither depends on the choice of operator representation.

For each hidden vertex $v$, consider the pre-activations on edges terminating at $v$ and the post-activations on edges starting at $v$. At each time, these activations admit modifications with paths in $C^1(\cX;\R)$ on forward edges and in $C(\cX;\cY^*)$ on reverse edges. Their joint law can therefore be realized on
\[
 \begin{aligned}
 S_v:={}&C^1(\cX;\R)^{[T]\times(\E_\In(v)\sqcup\E_\out(v))}\\
        &\times C(\cX;\cY^*)^{[T]\times(\backvec\E_\In(v)\sqcup\backvec\E_\out(v))},
 \end{aligned}
\]
and we denote this law by $\mu_{\cX,\cY}^{(v)}$.
\end{theorem}

\subsection{Compact-domain convergence}

We now couple the finite network with one copy of the joint mean-field activation paths per hidden neuron, independently across neurons. At each hidden vertex $v$, the coupled copies retain the law $\mu_{\cX,\cY}^{(v)}$ on $S_v$ from Theorem~\ref{thm:compact-op-full-law}, with $C^1$ forward paths and continuous backward paths. Under this coupling, the normalized forward and backward activation errors are small uniformly on any fixed compact input set, with the backward estimate holding simultaneously for all signals in the output unit ball.

\begin{theorem}[Uniform coupling with the operator mean-field dynamics]
\label{thm:compact-op-uniform}
Under Setting~\ref{setting:compact-op}, let $X\subseteq\cX$ be compact and let $\varepsilon>0$. There are
$C_\varepsilon,c_\varepsilon,a_\varepsilon>0$ such that for every sequence
of widths $\cD$ for $\IA$ with
\begin{equation}\label{eq:compact-op-ratios}
 \left|\sqrt{\frac{\cD(u)}{\cD(v)}}-\mathfrak r^{(e)}\right|
 \le d_{\min}^{-1/2},\qquad \forall e=(u,v)\in\bar\E_\hidd,
 \qquad d_{\min}:=\min_{v\in\V_\hidd}\cD(v),
\end{equation}
and every $[\IA,\IM,\cD]$-training $\theta$ on a probability space
$(\Omega,\mathcal F,\P)$, the following holds.
There exist an extension $(\hat\Omega,\hat{\mathcal F},\hat\P)$
of $(\Omega,\mathcal F,\P)$ and, for $e=(u,v)\in\E$ and $t\in[T]$,
random fields with paths
\[
 \begin{aligned}
 \text{if }u\in\V_\hidd:\quad
 &\widehat{\cA}^{(e)}(t,\cdot)\in C^1(\cX;\R^{\cD(u)}),\\
 &\widehat{\cG}^{(\backvec e)}(t,\cdot)\in C\bigl(\cX;\mathcal L(\cY,\R^{\cD(u)})\bigr),\\[0.3em]
 \text{if }v\in\V_\hidd:\quad
 &\widehat{\cG}^{(e)}(t,\cdot)\in C^1(\cX;\R^{\cD(v)}),\\
 &\widehat{\cA}^{(\backvec e)}(t,\cdot)\in C\bigl(\cX;\mathcal L(\cY,\R^{\cD(v)})\bigr).
 \end{aligned}
\]
The processes $\widehat{\cN}^{(v)}_i$ are mutually independent for
$v\in\V_\hidd$ and $i\in[\cD(v)]$ and have path laws
\[
 \widehat{\cN}^{(v)}_i\sim\mu_{\cX,\cY}^{(v)},\qquad\text{with}\quad
 \widehat{\cN}^{(v)}_i
 :=\Bigl(
 (\widehat{\cG}^{(e)}_i(t,\cdot))_{e\in\bar\E_\In(v),\,t\in[T]},
 (\widehat{\cA}^{(e)}_i(t,\cdot))_{e\in\bar\E_\out(v),\,t\in[T]}
 \Bigr).
\]
There is an event $\Omega_\varepsilon\in\hat{\mathcal F}$ with
\begin{equation}\label{eq:compact-op-uniform-probability}
 \hat\P(\Omega_\varepsilon^c)\le C_\varepsilon\exp(-c_\varepsilon d_{\min}^{a_\varepsilon}).
\end{equation}
On $\Omega_\varepsilon$, uniformly for $t\in[T]$ and $x\in X$,
\begin{align}
 \frac{\|G^{(e,\theta(t-1))}(x)-\widehat{\cG}^{(e)}(t,x)\|}{\sqrt{\cD(v)}}
 &\le\varepsilon, &&\forall e=(u,v)\in\bar\E_{\to\hidd},\label{eq:compact-op-uniform-G}\\
 \frac{\|A^{(e,\theta(t-1))}(x)-\widehat{\cA}^{(e)}(t,x)\|}{\sqrt{\cD(u)}}
 &\le\varepsilon, &&\forall e=(u,v)\in\bar\E_\out(\V_\hidd).\label{eq:compact-op-uniform-A}
\end{align}
In both bounds, $\|\cdot\|$ denotes the Frobenius norm, which coincides with the Euclidean norm on vectors.
On the same event, the response $\cG$ from Theorem~\ref{thm:compact-op-full-law} satisfies
\begin{equation}\label{eq:compact-op-uniform-output}
 \sup_{x\in X}\|G^{(\theta(t-1))}(x)-\cG(t,x)\|_2\le\varepsilon,
 \qquad \forall t\in[T].
\end{equation}

The coupled forward fields are pathwise locally Lipschitz on $\cX$. Moreover both the coupled forward and backward fields are locally Lipschitz on $\cX$ as maps into $L^2(\hat\P)$, using the Euclidean norm for forward fields and the Frobenius norm for backward fields.
\end{theorem}

\section{Proofs of the main results}
\label{sec:compact-op-proofs}

Throughout this section, write
\[
 X_{\mathrm{tr}}:=\{x_k^{(t)}:t\in[T],\ k\in[\mathfrak b]\}.
\]
To prove Theorem~\ref{thm:compact-op-full-law}, we first construct the activations on finite sets $X\supseteq X_{\mathrm{tr}}$, one edge and one time step at a time. We use Gaussian regression to compare the operator recursion with the finite-sample recursion of Theorem~\ref{thm:compact-op-finite-mf-law}. The operators $\cK^{(e,t)}$ are determined by the recursion on $X_{\mathrm{tr}}$ alone and can then be applied at every $x\in\cX$.

To realize these laws on $S_v$, we next construct $C^1$ forward and continuous backward modifications. The additional difficulty for backward continuity comes from the Gaussian adjoint term. On a forward hidden edge, this term lies in a fixed span of training post-activations. On a backward hidden edge, the linear combination can also include the post-activation at the same input and training step. Its coefficients need not be continuous in the input, but they are bounded on compact sets. Since the forward post-activations are continuous both pathwise and in $L^2$, and the linear combination is continuous in $L^2$, Lemma~\ref{lem:compact-op-memory-continuity} gives a continuous modification of the backward adjoint term.

To prove Theorem~\ref{thm:compact-op-uniform}, we apply Theorem~\ref{thm:compact-op-finite-mf-coupling} to a finite input set containing a net of the compact set. Theorem~\ref{thm:compact-op-full-law} realizes the mean-field laws on the Polish path spaces $S_v$. This allows us to apply Theorem~\ref{prop:compact-op-extension} to extend the coupling to full paths with the prescribed product law, without changing the evaluations already coupled on the finite set. To obtain the error bounds, we control the normalized increments of both the finite-network activations and the coupled mean-field paths. For the finite network, we prove H\"older bounds in the input around the net points. For the coupled paths, we show that the moduli of continuity are arbitrarily small with high probability if the $\varepsilon$-net is sufficiently fine. A standard $\varepsilon$-net argument combines these increment bounds with the finite-set coupling estimates on the net to give the uniform error bound on the compact set.

\subsection{Auxiliary definitions and notation}

\subsubsection{Auxiliary definitions}

We use \emph{exploration instances} to organize inductive arguments for both the mean-field representation and the finite neural network. An exploration instance records, for each edge, the number of time steps for which its activations have been computed.

The \emph{first property} that we introduce for this purpose is that for forward edges $e$ starting at a hidden vertex, the forward edges terminating at this same vertex need to be iterated before the edge $e$.

The \emph{second property} ensures that all output pre-activations at a given time are computed before the backward pass begins.

The \emph{third property} ensures that the time indices of any two edges differ by at most one. Lemma~\ref{lem:always next IT} shows that any two comparable exploration instances can be joined by a finite chain of exploration instances in which each step increases the time index of exactly one edge by one.

We collect these properties in the following definition on the extended graph $(\V,\bar\E)$ from Section~\ref{sec:compact-op-backward-pass}.

\begin{defi}[Exploration instances]\label{def:exploration_instance}
Let $\IA$ be an architecture. An element $\IT\in\N_0^{\bar\E}$ is an \emph{exploration instance of $\IA$} if the following conditions hold.
\begin{enumerate}
\item The \emph{local chronology constraints} hold: for all $e=(v_1,v_2)\in\bar\E\setminus\bar\E_\out(\V_\bou)$ and $\mathfrak e\in\bar\E_\In(v_1)$,
\begin{equation}\label{eq:compact-op-local-chronology}
 \begin{aligned}
 \IT^{(e)}-\mathbf1_{\{\mathfrak e\in\backvec\E\}}
 &\le\IT^{(\mathfrak e)},
 &&\text{if }e\in\E,\\
 \IT^{(e)}&\le\IT^{(\mathfrak e)},
 &&\text{if }e\in\backvec\E.
 \end{aligned}
\end{equation}
\item The \emph{output chronology condition} holds:
\begin{equation}\label{eq:compact-op-output-chronology}
 \IT^{(e)}\le\IT^{(\mathfrak e)},
 \qquad \forall e\in\backvec{\E_\In(\V_\out)},\quad
 \forall\mathfrak e\in\E_\In(\V_\out).
\end{equation}
\item The \emph{global one-step balance condition} holds:
\begin{equation}\label{eq:compact-op-one-step-balance}
 \max_{e\in\bar\E}\IT^{(e)}\le1+\min_{e\in\bar\E}\IT^{(e)}.
\end{equation}
\end{enumerate}
Denote the set of exploration instances by $\II_\IA$.
For an exploration instance~$\IT$, an edge~$e$ is \emph{explored through time~$t\in\N_0$} if~$t\le\IT^{(e)}$.
\end{defi}

As further notational shorthand we allow evaluating functions on input sets via the following notation. We will also use this for random variables where this notation is to be understood path wise.

\begin{nota}[Finite evaluations and restrictions]\label{nota:compact-op-finite-evaluations}
Let $F:D\to\R^d$ be a function and let $I=(p_i)_{i=1}^m$ be a finite family in $D$. We stack its evaluations as columns:
\[
 F(I):=\begin{bmatrix}F(p_1)&\cdots&F(p_m)\end{bmatrix}\in\R^{d\times m}.
\]
In particular, for $d=1$, $F(I)\in\R^{1\times I}$. 

Now let $K:D\times D\to\R$ be a real-valued kernel and let $J=(q_j)_{j=1}^n$ be a finite family in $D$. Put
\[
 K(I,J):=\bigl(K(p_i,q_j)\bigr)_{i,j}\in\R^{m\times n}.
\]
In particular, $K(I,J):\R^J\to\R^I$. For $I=\varnothing$, we take $F(I)\in\R^{d\times 0}$ and $K(I,J)\in\R^{0\times n}$, and similarly for $J=\varnothing$. 
\end{nota}

We first prove that we can choose the isometries and the probability spaces as in item~\ref{item:operator-mf-spaces} of Definition~\ref{def:operator-mean-field-dynamics}.  

\begin{prop}[Existence of the spaces and Gaussian isometries]\label{prop:compact-op-gaussian-isometries}
Under Setting~\ref{setting:compact-op}, there exist probability spaces, Gaussian isometries, and initial operators satisfying item~\ref{item:operator-mf-spaces} of Definition~\ref{def:operator-mean-field-dynamics}.
\end{prop}
\begin{proof}
Set $J_v=\{1\}$ for boundary vertices $v\in\V_\bou$ and $J_v=\N$ for hidden vertices $v\in\V_\hidd$. For each hidden vertex $v$, take the product over its incoming edges:
\[
 (\Omega_v,\mathcal F_v,\P_v):=
 \prod_{e=(u,v)\in\bar\E_\In(v)}
 \bigl(\R^{J_u},\mathcal B(\R^{J_u}),\cN(0,1)^{\otimes J_u}\bigr).
\]
Let $(g^{(e)}_j)_{\substack{e=(u,v)\in\bar\E_\In(v)\\ j\in J_u}}$ denote the coordinate projections on $\Omega_v$. Put $H_v:=\R$ at boundary vertices $v$. At hidden vertices $v$, the space $H_v:=L^2(\Omega_v,\P_v;\R)$ is separable and infinite-dimensional, since the product has countably many coordinates and at least one Gaussian coordinate.

For every vertex $u$, choose an orthonormal basis $(b_{u,j})_{j\in J_u}$ of $H_u$. For each $e=(u,v)\in\bar\E_{\to\hidd}$ define
\[
 \mathsf Z^{(e)}:H_u\longrightarrow H_v,\qquad
 \mathsf Z^{(e)}a:=\sum_{j\in J_u}\langle a,b_{u,j}\rangle_{H_u}\,g^{(e)}_j.
\]
The sum converges in $H_v$ by Parseval's identity and has centered normal law with variance $\sum_{j\in J_u}|\langle a,b_{u,j}\rangle_{H_u}|^2=\|a\|_{H_u}^2$. Thus $\mathsf Z^{(e)}$ is a linear Gaussian isometry. Moreover the images are independent for distinct edges entering $v$. Since $\mathsf Z^{(e)}b_{u,j}=g_j^{(e)}$, the images generate $\mathcal F_v$. Define the initial operators $\mathsf T^{(e)}$ by the rule in item~\ref{item:operator-mf-spaces} of Definition~\ref{def:operator-mean-field-dynamics}.
\end{proof}

\subsubsection{Notation and fields}
\label{sec:compact-op-notation}

For the remainder of this section, we assume Setting~\ref{setting:compact-op} and we fix an arbitrary choice of probability spaces, Gaussian isometries, and initial operators satisfying item~\ref{item:operator-mf-spaces} of Definition~\ref{def:operator-mean-field-dynamics}. On this basis we then give a full mean-field operator representation induced by $[\IA,\IM,(\mathfrak r^{(e)})_{e\in\E_\hidd}]$ as defined in the remainder of definition without yet claiming the well definedness of the processes. This will be shown in Proposition \ref{prop:compact-op-identification}. Given these choices we introduce the following notations.

For boundary vertices $v$, we identify $H_v=\R$ with $L^2$ on a one-point probability space, so that $\E_v$ acts as the identity.

For $e\in\bar\E$, define the covariance (Gram) kernel on the corresponding argument domain by
\begin{equation}\label{eq:compact-op-finite-mf-covariance}
 \begin{aligned}
 \Sigma^{(e)}\bigl((t,x),(s,x')\bigr)
 &:=\E\bigl[\cA^{(e)}(t,x)\cA^{(e)}(s,x')\bigr],
 &&\text{if }e\in\E,\\
 \Sigma^{(e)}\bigl((t,x,z),(s,x',z')\bigr)
 &:=\E\bigl[\cA^{(e)}(t,x,z)\cA^{(e)}(s,x',z')\bigr],
 &&\text{if }e\in\backvec\E.
 \end{aligned}
\end{equation}

For $e\in\bar\E_{\to\hidd}$ and $t\in[T]$, once $\cA^{(e)}(t,x)$ has been constructed, write
\begin{equation}\label{eq:compact-op-aux}
 \Xi^{(e)}(t,x):=\mathsf Z^{(e)}\cA^{(e)}(t,x)
\end{equation}
for its \emph{Gaussian evaluation} on $e$. We abbreviate the edge-indexed families of post-activations, pre-activations, and Gaussian evaluations by
\[
 \cA:=(\cA^{(e)})_{e\in\bar\E},\qquad
 \cG:=(\cG^{(e)})_{e\in\bar\E},\qquad
 \Xi:=(\Xi^{(e)})_{e\in\bar\E_{\to\hidd}}.
\]
The notation $\cG(t,x)$ without an edge superscript denotes the response defined in~\eqref{eq:operator-mf-realization}.
For backward edges in the respective index sets, the fields take values in spaces of linear maps with domain $\cY$. For $z\in\cY$, we write
\[
 \cA^{(e)}(t,x,z):=\cA^{(e)}(t,x)z,\qquad
 \cG^{(e)}(t,x,z):=\cG^{(e)}(t,x)z,\qquad
 \Xi^{(e)}(t,x,z):=\Xi^{(e)}(t,x)z.
\]

Throughout this section, we fix the mean-field error signals $(\mathfrak z_k^{(t)})_{t\in[T],\,k\in[\mathfrak b]}$ of Theorem~\ref{thm:compact-op-finite-mf-law}.
For $e\in\bar\E$ and $t\in[T]$, define the family of training arguments on edge $e$ through time $t$ by
\begin{equation}\label{eq:compact-op-training-sets}
 \mathcal T^{(e,t)}:=
 \begin{cases}
 \bigl((\tau,x_k^{(\tau)})\bigr)_{\tau\in[t],\,k\in[\mathfrak b]},&e\in\E,\\
 \bigl((\tau,x_k^{(\tau)},\mathfrak z_k^{(\tau)})\bigr)_{\tau\in[t],\,k\in[\mathfrak b]},&e\in\backvec\E,
 \end{cases}
 \qquad \mathcal T^{(e,0)}:=\varnothing.
\end{equation}
We also allow adjoining extra points to the training sets above. For $t\in[T]$, $x\in\cX$, and $z\in\cY$, define
\[
 \mathcal T_{(t,x)}^{(e,t)}:=\mathcal T^{(e,t)}\sqcup\{(t,x)\}
 \quad\text{if }e\in\E,\qquad
 \mathcal T_{(t,x,z)}^{(e,t)}:=\mathcal T^{(e,t)}\sqcup\{(t,x,z)\}
 \quad\text{if }e\in\backvec\E.
\]
The notation $\sqcup$ appends the tuple under a new label, even if it already occurs in $\mathcal T^{(e,t)}$, thus allowing repetitions of inputs. 

Finally a very natural definition is the following. Because the forward evaluations only need to consider the past training, we do not augment the index set, but in the backward case the reuse of Gaussian noise requires to also consider the adjoined point that was present in the forward pass.
For $e\in\bar\E$, $t\in[T]$, and $x\in\cX$, set
\[
 \mathcal S^{(e,t)}(x):=
 \begin{cases}
 \mathcal T^{(\backvec e,t-1)}, & e\in\E,\\
 \mathcal T_{(t,x)}^{(\backvec e,t)}, & e\in\backvec\E.
 \end{cases}
\]

The finite-evaluation convention gives, for $e\in\bar\E$ and $s,t\in\{0,\ldots,T\}$,
\begin{equation}\label{eq:compact-op-finite-mf-restrictions}
 \Sigma^{(e)}(\mathcal T^{(e,t)},\mathcal T^{(e,s)})
 =\E\bigl[\cA^{(e)}(\mathcal T^{(e,t)})^\dagger\cA^{(e)}(\mathcal T^{(e,s)})\bigr].
\end{equation}

\subsection{Proof of Theorem~\ref{thm:compact-op-full-law}}

\subsubsection{Finite-sample identification}
\label{sec:compact-op-identification}

On finite input sets we identify the law of the operator representation in Definition~\ref{def:operator-mean-field-dynamics} with the law in Theorem~\ref{thm:compact-op-finite-mf-law}.

\begin{prop}[Identification with the finite-sample mean-field dynamics]
\label{prop:compact-op-identification}
Let $X_{\mathrm{tr}}\subseteq X\subseteq\cX$ with $X$ finite. The mean-field operator representation is well-defined on $[T]\times X$. For any $\mathfrak Z\subseteq\cY$ and $F\in\{\cG,\cA\}$, write
\[
 F_{X\times \mathfrak  Z}^{(e)}(t,\cdot):=
 \begin{cases}
  X\ni x\mapsto F^{(e)}(t,x), & \text{if }e\in\E,\\
  X\times\mathfrak Z\ni(x,z)\mapsto F^{(e)}(t,x,z), & \text{if }e\in\backvec\E.
 \end{cases}
\]
For each hidden vertex $v$, set
\[
 \begin{aligned}
 \cN_{X\times \mathfrak Z}^{(v)}
 &:=\Bigl(
   \bigl(\cG_{X\times\mathfrak Z}^{(e)}(t,\cdot)\bigr)_{e\in\bar\E_\In(v),\,t\in[T]},
   \bigl(\cA_{X\times\mathfrak Z}^{(e)}(t,\cdot)\bigr)_{e\in\bar\E_\out(v),\,t\in[T]}
 \Bigr),\\
 \mu_{X,\mathfrak Z}^{(v)}&:=\Law_{\P_v}\!\left(\cN_{X\times\mathfrak Z}^{(v)}\right).
 \end{aligned}
\]
Then $\mu_{X,\cY}^{(v)}$ is unique and for every finite $Z\subseteq\cY$ 
\[
 \bigotimes_{v\in\V_\hidd}\mu_{X,Z}^{(v)}=\nu_{X,Z},
\]
where $\nu_{X,Z}$ is the extended finite mean-field activation law induced by $[\IA,\IM,(\mathfrak r^{(e)})_{e\in\E_\hidd}]$ (Theorem~\ref{thm:compact-op-finite-mf-law}). For every $t\in[T]$ and $x\in X$, the deterministic response $\cG(t,x)$ of the operator representation equals the finite-sample response $\cG_{X,Z}(t,x)$. In particular, the operator representation determines a unique family of training error signals, equal to the finite-sample training error signals $(\mathfrak z_k^{(t)})_{t\in[T],\,k\in[\mathfrak b]}$.
\end{prop}

\begin{proof}

\smallskip\noindent\emph{Step 1: The two operator identities.}
For $t\in[T]$, fix $\zeta=x\in X\cup\{x_k^{(t)}:k\in[\mathfrak b]\}$ on forward edges and $\zeta=(x,z)\in(X\times Z)\cup\{(x_k^{(t)},\mathfrak z_k^{(t)}):k\in[\mathfrak b]\}$ on backward edges.

The boundary values and post-activation maps in Definition~\ref{def:operator-mean-field-dynamics} and Theorem~\ref{thm:compact-op-finite-mf-law} coincide. For $t\in[T]$ and $e\in\bar\E\setminus\backvec{\E_\out(\V_\In)}$, the two pre-activation rules, evaluated with the training loss gradients $\mathfrak z_k^{(s)}$ for $s<t$ and $k\in[\mathfrak b]$, are
\[
 \begin{aligned}
 \text{Operator:}\quad \cG^{(e)}(t,\zeta)
 &=(1-r)^{t-1}\mathsf T^{(e)}\cA^{(e)}(t,\zeta)
   +\cK^{(e,t)}\cA^{(e)}(t,\zeta),\\
 \text{Finite-sample:}\quad \cG^{(e)}(t,\zeta)
 &=(1-r)^{t-1}\mathcal M^{(e)}(t,\zeta)
   +\Delta\cG^{(e)}\bigl(t,\zeta;\cA^{(\backvec e)}(\mathcal T^{(\backvec e,t-1)})\bigr).
 \end{aligned}
\]
Here $\mathcal M^{(e)}$ and $\Delta\cG^{(e)}$ denote the measurement and the accumulated update defined in items~3 and~4, respectively, of Theorem~\ref{thm:compact-op-finite-mf-law} in Appendix~\ref{sec:compact-op-finite-mf}. We compare the two terms in this order, taking $\Xi^{(e)}(t,\zeta)=\mathsf Z^{(e)}\cA^{(e)}(t,\zeta)$ for $e\in\bar\E_{\to\hidd}$.

For finite $Z\subseteq\cY$, the family of arguments in item~3 of Theorem~\ref{thm:compact-op-finite-mf-law} evaluated with these training loss gradients is
\[
 \mathcal S_{X,Z}^{(e,t)}:=
 \begin{cases}
 \mathcal T^{(\backvec e,t-1)}\sqcup\bigl((s,x',z')\bigr)_{s\in[t-1],\,x'\in X,\,z'\in Z}, & e\in\E,\\
 \mathcal T^{(\backvec e,t)}\sqcup\bigl((s,x')\bigr)_{s\in[t],\,x'\in X}, & e\in\backvec\E.
 \end{cases}
\]
At time $t$ on edge $e=(u,v)$, assume $\cA^{(e)}(t,\zeta)\in H_u$ and that every entry of $\cA^{(e)}(\mathcal T^{(e,t-1)})$ and $\cA^{(\backvec e)}(\mathcal T^{(\backvec e,t-1)})$ has moments of all orders. For $e\in\bar\E_\hidd\cup\E_\In(\V_\out)$, assume also that $\cA^{(e)}(t,\zeta)$ is measurable with respect to
\begin{equation}\label{eq:compact-op-adjoint-sigma-algebra}
 \sigma\!\left(\Xi^{(\backvec e)}(\mathcal S_{X,Z}^{(e,t)})\right)
 \;\vee\!\bigvee_{d\in\bar\E_\In(u)\setminus\{\backvec e\}}\sigma(\mathfrak G^{(d)}).
\end{equation}

\emph{Gaussian adjoint.} For $e\in\bar\E_\hidd\cup\E_\In(\V_\out)$, each entry of $\Xi^{(\backvec e)}(\mathcal S_{X,Z}^{(e,t)})$ is in $L^2$, so its product with $\cA^{(e)}(t,\zeta)$ is integrable. By independence of the incoming images, Lemma~\ref{lem:compact-op-regression} gives
\begin{equation}\label{eq:compact-op-training-memory}
 \begin{aligned}
 (\mathsf Z^{(\backvec e)})^*\cA^{(e)}(t,\zeta)
 &=\cA^{(\backvec e)}\bigl(\mathcal S_{X,Z}^{(e,t)}\bigr)\mu_{X,Z}^{(e,t)}(\zeta),\\
 \mu_{X,Z}^{(e,t)}(\zeta)
 &=\bigl[\Sigma^{(\backvec e)}\bigl(\mathcal S_{X,Z}^{(e,t)},\mathcal S_{X,Z}^{(e,t)}\bigr)\bigr]^+
   \E_u\!\left[\Xi^{(\backvec e)}\bigl(\mathcal S_{X,Z}^{(e,t)}\bigr)^\dagger\cA^{(e)}(t,\zeta)\right].
 \end{aligned}
\end{equation}
On $\bar\E_\hidd$, the adjoint term enters with coefficient $\mathfrak r^{(e)}$; on $\E_\In(\V_\out)$ it is the entire measurement. Substituting the adjoint identity gives
\[
 \mathsf T^{(e)}\cA^{(e)}(t,\zeta)=
 \begin{cases}
 \mathfrak r^{(e)}\cA^{(\backvec e)}\bigl(\mathcal S_{X,Z}^{(e,t)}\bigr)\mu_{X,Z}^{(e,t)}(\zeta)+\Xi^{(e)}(t,\zeta),
   & e\in\bar\E_\hidd,\\
 \cA^{(\backvec e)}\bigl(\mathcal S_{X,Z}^{(e,t)}\bigr)\mu_{X,Z}^{(e,t)}(\zeta),
   & e\in\E_\In(\V_\out),\\
 \Xi^{(e)}(t,\zeta), & e\in\bar\E_\out(\V_\bou).
 \end{cases}
\]
This is precisely the measurement $\mathcal M^{(e)}(t,\zeta)$ in item~3 of Theorem~\ref{thm:compact-op-finite-mf-law}.

\emph{Accumulated update.} Let $e=(u,v)\in\E$. By polynomial growth of the optimizers, the sum defining $\kappa^{(e,t)}$ in Definition~\ref{def:operator-mean-field-dynamics} satisfies, for some $C,p>0$ and all $\eta\in\R^{1\times(t-1)\mathfrak b}$,
\[
 |\kappa^{(e,t)}(\eta)|
 \le C(1+\|\eta\|_2^p)\bigl(1+\|\cA^{(e)}(\mathcal T^{(e,t-1)})\|_2^p\bigr).
\]
The assumed training moments and dominated convergence give continuity of $\kappa^{(e,t)}$ into $H_u$. By Cauchy--Schwarz and the same bound,
\[
 \|\cK^{(e,t)}a\|_{H_v}^2
 \le \underbrace{\E_v\!\left[\bigl\|\kappa^{(e,t)}\bigl(\cA^{(\backvec e)}(\mathcal T^{(\backvec e,t-1)})\bigr)\bigr\|_{H_u}^2\right]}_{<\infty}\|a\|_{H_u}^2.
\]
Thus the forward operator and its adjoint are bounded. For $a\in H_u$ and $b\in H_v$, expanding the inner product in the definition of $\cK^{(e,t)}$ gives
\begin{equation}\label{eq:compact-op-accumulated-operator-update}
 \begin{aligned}
 &\langle\cK^{(e,t)}a,b\rangle_{H_v}\\
 &\quad=-\sum_{s=1}^{t-1}(1-r)^{t-1-s}\,
 \E_v\E_u\!\left[a b\,\varphi^{(e,s)}\!\left(
 \cA^{(e)}(\mathcal T^{(e,s)})\odot\cA^{(\backvec e)}(\mathcal T^{(\backvec e,s)})
 \right)\right],
 \end{aligned}
\end{equation}
where $\odot$ denotes entrywise multiplication. Each optimizer value is square-integrable on the product space by the training moments, as is $a b$, so Fubini's theorem permits either order of integration.

For the reverse edge, Definition~\ref{def:operator-mean-field-dynamics} gives
\[
 \langle\cK^{(\backvec e,t)}b,a\rangle_{H_u}
 =\begin{cases}
 \mathfrak r^{(\backvec e)}\langle\cK^{(e,t)}a,b\rangle_{H_v},&e\in\E_\hidd,\\
 \langle\cK^{(e,t)}a,b\rangle_{H_v},&e\in\E_\bou.
 \end{cases}
\]
Set $\varphi^{(\backvec{\mathfrak e},s)}=\varphi^{(\mathfrak e,s)}$ for $\mathfrak e\in\E$. For either orientation $e=(u,v)\in\bar\E\setminus\backvec{\E_\out(\V_\In)}$, the two bilinear identities give, by Fubini's theorem and duality in $H_v$,
\[
 \begin{aligned}
 \cK^{(e,t)}\cA^{(e)}(t,\zeta)
 &=-\sum_{s=1}^{t-1}(1-r)^{t-1-s}\\
 &\quad{}\cdot\left.\E_u\!\left[\varphi^{(e,s)}\!\left(
 \eta|_{[s]\times[\mathfrak b]}\odot\cA^{(e)}(\mathcal T^{(e,s)})
 \right)\cA^{(e)}(t,\zeta)\right]\right|_{\eta=\cA^{(\backvec e)}(\mathcal T^{(\backvec e,t-1)})}\\
 &\quad{}\times\begin{cases}
 \mathfrak r^{(e)}, & e\in\backvec{\E_\hidd},\\
 1, & e\in\E\cup\backvec{\E_\In(\V_\out)}.
 \end{cases}
 \end{aligned}
\]
This is precisely the expression defining $\Delta\cG^{(e)}(t,\zeta;\eta)$ in item~4 of Theorem~\ref{thm:compact-op-finite-mf-law}, with $\eta$ replaced by the reverse training post-activations after integration.

Thus, under the hypotheses of Step~1, the operator and finite-sample computation rules agree algebraically for both pre- and post-activations: the measurement and update formulas agree term by term, and the post-activation maps are identical.

\smallskip\noindent\emph{Step 2: Agreement of the recursions.}
So far we have shown that the pre- and post-activation rules agree algebraically provided that, at $\II_\IA\ni\IT\equiv T$, the following hold for every $e=(u,v)\in\bar\E$ and $1\le t\le\IT^{(e)}$:
\begin{enumerate}
  \item \textbf{Measurability.} For $e\in\bar\E_\hidd\cup\E_\In(\V_\out)$, $\cA^{(e)}(t,\zeta)$ is measurable with respect to the $\sigma$-algebra in~\eqref{eq:compact-op-adjoint-sigma-algebra}, even with $\mathcal S^{(e,t)}(x)$ in place of $\mathcal S_{X,Z}^{(e,t)}$.
  \item \textbf{Training moments.} $\cA^{(\mathfrak e)}(\mathcal T^{(\mathfrak e,t-1)})$ has moments of all orders for $\mathfrak e\in\{e,\backvec e\}$.
  \item \textbf{Square integrability.} $\cA^{(e)}(t,\zeta)\in H_u$.
\end{enumerate}
We verify these conditions by induction over $\IT$ for all finite $X\subseteq\cX$ and $Z\subseteq\cY$ at the arguments of Theorem~\ref{thm:compact-op-finite-mf-law}. The training arguments are always included. At $\IT=0$ there is nothing to check.

Suppose the conditions hold for $\IT\le T$, $\IT\not\equiv T$. For $\mathfrak e\in\bar\E_{\to\hidd}$ and any finite family $I$ of arguments on $\mathfrak e$ with times in $[\IT^{(\mathfrak e)}]$, the Gaussian isometry gives
\[
 \Xi^{(\mathfrak e)}(I)^\dagger\sim\cN\bigl(0,\Sigma^{(\mathfrak e)}(I,I)\bigr).
\]
On the product of the vertex probability spaces these Gaussian families are independent across distinct edges. Thus the covariance rule and the activation rules of Step~1 agree with those of the finite-sample recursion extended to $X$ and $Z$ through $\IT$. In particular, the two recursions give the same joint law for the pre- and post-activations at hidden vertices and the same deterministic output pre-activations through $\IT$. By Lemma~\ref{lem:always next IT}, there is an edge $e=(u,v)$ such that
\[
 \hat\IT=\IT+\mathbf1_e\in\II_\IA,\qquad \hat\IT\le T.
\]
Put $t=\hat\IT^{(e)}$. By one-step balance at $\hat\IT$, all edges have been explored through time $t-1$ at $\IT$. When $e$ is backward, local and output chronology ensure that every forward output edge has also been explored through time $t$. The operators at each step depend only on earlier training evaluations, so with the initial operators fixed the training outputs do not depend on $X,Z$. Hence for $k\in[\mathfrak b]$ and $s<t$, and also for $s=t$ on a backward step,
\[
 \mathfrak z_{k,X,Z}^{(s)}=\nabla\cL_k^{(s)}\bigl(\cG_{X,Z}(s,x_k^{(s)})\bigr)
 =\nabla\cL_k^{(s)}\bigl(\cG(s,x_k^{(s)})\bigr)=\mathfrak z_k^{(s)}.
\]

\smallskip\noindent\textbf{Measurability.} For $e\in\bar\E_\hidd\cup\E_\In(\V_\out)$, local chronology at $\hat\IT$ gives $\IT^{(\mathfrak e)}\ge t$ for every edge $\mathfrak e$ whose pre-activation occurs in the rule for $\cA^{(e)}(t,\zeta)$. For each previously computed adjoint term on edge $\mathfrak e$ at time $s$ and input $y$, the induction hypothesis allows us to apply Lemma~\ref{lem:compact-op-regression} with $\mathcal S^{(\mathfrak e,s)}(y)$. Expanding the resulting pre-activation formulas, every argument of $\Xi^{(\backvec e)}$ that occurs belongs to $\mathcal T^{(\backvec e,t-1)}$ on a forward step and to $\mathcal T_{(t,x)}^{(\backvec e,t)}$ on a backward step. In either case the arguments lie in $\mathcal S^{(e,t)}(x)$ and hence in $\mathcal S_{X,Z}^{(e,t)}$.

\smallskip\noindent\textbf{Training moments.} One-step balance at $\hat\IT$ \eqref{eq:compact-op-one-step-balance} ensures that both $e$ and $\backvec e$ have been explored through $t-1$ at $\IT$. For $\mathfrak e\in\{e,\backvec e\}$, the entries of $\cA^{(\mathfrak e)}(\mathcal T^{(\mathfrak e,t-1)})$ therefore have the same law as in the finite-sample recursion. They are sub-Weibull by Theorem~\ref{thm:compact-op-finite-mf-subweibull}, hence have moments of all orders.

\smallskip\noindent\textbf{Square integrability.} The boundary post-activations are deterministic. At a hidden source $u\in\V_\hidd$, the incoming pre-activations used in the post-activation rule already belong to $H_u$. The forward activation is globally Lipschitz, and the backward activation is a finite sum of incoming backward pre-activations multiplied by bounded first derivatives. Thus $\cA^{(e)}(t,\zeta)\in H_u$.

The three conditions now hold through $\hat\IT$, completing the induction.

At $\IT\equiv T$, the same moment argument applies to $\cA^{(\mathfrak e)}(\mathcal T^{(\mathfrak e,T)})$ for all $\mathfrak e\in\bar\E$. The bounds in Step~1 therefore give continuity of $\kappa^{(e,T+1)}$ and boundedness of $\cK^{(e,T+1)}$ and $\cK^{(\backvec e,T+1)}$ for every $e\in\E$.

For $e\in\E$ and $t\in[T]$, the two operators at time $t+1$ depend only on $\cA^{(e)}(\mathcal T^{(e,t)})$ and $\cA^{(\backvec e)}(\mathcal T^{(\backvec e,t)})$. With the operators fixed, the forward and backward recursions at $x$ do not use activations at any other input. Thus for any finite $Z\subseteq\cY$ we can carry out the comparison jointly for the tuples $\cN_{X\times Z}^{(v)}$, $v\in\V_\hidd$, using the same Gaussian isometries for all $x\in X$ and $z\in Z$. The operator response gives the training loss gradients verified above, so the operator activations solve the recursion with $X$ and $Z$ adjoined. By uniqueness in Theorem~\ref{thm:compact-op-finite-mf-law}, the deterministic responses agree on $[T]\times X$ and
\[
 \bigotimes_{v\in\V_\hidd}\mu_{X,Z}^{(v)}=\nu_{X,Z}.
\]
Since the backward evaluations are linear in $z$, taking $Z$ to be a basis of $\cY$ determines $\mu_{X,\cY}^{(v)}$.
\end{proof}

For each $x\in\cX$, we henceforth use the activations constructed on $X_{\mathrm{tr}}\cup\{x\}$ with the fixed initial operators.

\begin{cor}[Activation moments and Gram kernels]\label{cor:compact-op-activation-moments}
Let $x\in\cX$ and $z\in\cY$. For every $t\in[T]$, $e\in\E$, and $F\in\{\cA,\cG\}$, both $F^{(e)}(t,x)$ and $F^{(\backvec e)}(t,x,z)$ have moments of all orders. In particular, the Gram kernels~\eqref{eq:compact-op-finite-mf-covariance} are finite.
\end{cor}
\begin{proof}
Take $X=X_{\mathrm{tr}}\cup\{x\}$ and $Z=\{z\}$. By Proposition~\ref{prop:compact-op-identification}, each of the stated evaluations at a hidden vertex has the corresponding marginal of $\nu_{X,Z}$, which is sub-Weibull by Theorem~\ref{thm:compact-op-finite-mf-subweibull}. Evaluations at boundary vertices are deterministic. Finiteness of the Gram kernels follows by Cauchy--Schwarz.
\end{proof}

\begin{cor}[Gaussian adjoint identity]\label{cor:compact-op-gaussian-adjoint}
In the construction of Proposition~\ref{prop:compact-op-identification}, let $e=(u,v)\in\bar\E_\hidd\cup\E_\In(\V_\out)$ and $t\in[T]$. For $x\in X$ and $z\in\cY$, write $\zeta=x$ on forward edges and $\zeta=(x,z)$ on backward edges. Then
\begin{equation}\label{eq:compact-op-gaussian-adjoint}
 \begin{aligned}
 (\mathsf Z^{(\backvec e)})^*\cA^{(e)}(t,\zeta)
 &=\cA^{(\backvec e)}\bigl(\mathcal S^{(e,t)}(x)\bigr)\mu^{(e,t)}(\zeta)\quad\text{in }H_v,\\
 \mu^{(e,t)}(\zeta)
 &=\bigl[\Sigma^{(\backvec e)}\bigl(\mathcal S^{(e,t)}(x),\mathcal S^{(e,t)}(x)\bigr)\bigr]^+
   \E_u\!\left[\Xi^{(\backvec e)}\bigl(\mathcal S^{(e,t)}(x)\bigr)^\dagger\cA^{(e)}(t,\zeta)\right].
 \end{aligned}
\end{equation}
\end{cor}

We next bound the pseudo-Lipschitz norms of the  kernels $\kappa^{(e,t)}$ and derive sub-Weibull bounds for the operators $\cK^{(e,t)}$ .

\begin{defi}[Uniform pseudo-Lipschitzness]
Let $(E_1,\|\cdot\|_{E_1})$ and $(E_2,\|\cdot\|_{E_2})$ be normed spaces. For $m\ge0$ and $F:E_1\to E_2$, define the pseudo-Lipschitz norm of exponent $m$ by
\[
 \|F\|_{\operatorname{PLip}_m}
 :=\|F(0)\|_{E_2}
 +\sup_{\substack{a,b\in E_1\\a\ne b}}
 \frac{\|F(a)-F(b)\|_{E_2}}
 {(1+\|a\|_{E_1}^m+\|b\|_{E_1}^m)\|a-b\|_{E_1}}.
\]
For $m=0$ the weight in parentheses is $3$, and the supremum over distinct pairs is taken to be zero if $E_1=\{0\}$. A family $(F_\lambda:E_1\to E_2)_{\lambda\in\Lambda}$ is \emph{pseudo-Lipschitz uniformly in $\lambda$} if $\sup_{\lambda\in\Lambda}\|F_\lambda\|_{\operatorname{PLip}_m}<\infty$ for some $m\ge0$.
\end{defi}

\begin{cor}[Pseudo-Lipschitz bounds for $\kappa$ and sub-Weibull bounds for $\cK$]\label{cor:compact-op-learned-kernel}
There exist $C>0$, $m\ge0$, and $\alpha>0$, depending only on the data in Setting~\ref{setting:compact-op}, such that the kernels in Definition~\ref{def:operator-mean-field-dynamics} satisfy
\begin{equation}\label{eq:compact-op-kernel-representation}
 \|\kappa^{(e,t)}\|_{\operatorname{PLip}_m}\le C,
 \qquad \forall e\in\E,\quad \forall t\in[T+1].
\end{equation}
For every $e=(u,v)\in\bar\E$ and $t\in[T+1]$, representatives of $\cK^{(e,t)}a$ can be chosen simultaneously for all $a\in H_u$ such that
\begin{equation}\label{eq:compact-op-kernel-envelope}
 \left\|\sup_{\|a\|_{H_u}\le1}|\cK^{(e,t)}a|\right\|_{\psi_\alpha}\le C,
 \qquad \|\cK^{(e,t)}a\|_{\psi_\alpha}\le C\|a\|_{H_u}.
\end{equation}
\end{cor}
\begin{proof}
For $t\in[T+1]$ and $\eta\in\R^{1\times(t-1)\mathfrak b}$, denote by $\eta|_{[s]\times[\mathfrak b]}$ the restriction of $\eta$ to the first $s$ training steps ($1\le s<t$). For a forward edge $e=(u,v)$ and any $a\in H_u$, Definition~\ref{def:operator-mean-field-dynamics} gives
\[
 \begin{aligned}
 \cK^{(e,t)}a
 &=\bigl\langle\kappa^{(e,t)}\bigl(\cA^{(\backvec e)}(\mathcal T^{(\backvec e,t-1)})\bigr),a\bigr\rangle_{H_u},\\
 \kappa^{(e,t)}(\eta)
 &=-\sum_{s=1}^{t-1}(1-r)^{t-1-s}
 \varphi^{(e,s)}\!\left(\eta|_{[s]\times[\mathfrak b]}\odot\cA^{(e)}(\mathcal T^{(e,s)})\right).
 \end{aligned}
\]
 The optimizers are pseudo-Lipschitz with a common exponent $m$, so for each $s<t$,
\[
 \begin{aligned}
 &\Bigl|\varphi^{(e,s)}\!\left(\eta|_{[s]\times[\mathfrak b]}\odot\cA^{(e)}(\mathcal T^{(e,s)})\right)
 -\varphi^{(e,s)}\!\left(\eta'|_{[s]\times[\mathfrak b]}\odot\cA^{(e)}(\mathcal T^{(e,s)})\right)\Bigr|\\
 &\qquad\le C(1+\|\eta\|_2^m+\|\eta'\|_2^m)\|\eta-\eta'\|_2
 \left(1+\underbrace{\|\cA^{(e)}(\mathcal T^{(e,s)})\|_2^{m+1}}_{<\infty}\right),
 \end{aligned}
\]
where the last factor has finite $H_u$-norm by Corollary~\ref{cor:compact-op-activation-moments}. Taking $H_u$-norms and summing with weights $|1-r|^{t-1-s}$ proves~\eqref{eq:compact-op-kernel-representation}.

 The supremum in \eqref{eq:compact-op-kernel-envelope} equals $\|\kappa^{(e,t)}(\cA^{(\backvec e)}(\mathcal T^{(\backvec e,t-1)}))\|_{H_u}$, which is sub-Weibull by polynomial growth of $\kappa^{(e,t)}$ and the componentwise sub-Weibull bound on $\cA^{(\backvec e)}(\mathcal T^{(\backvec e,t-1)})$.

 The reverse operator $\cK^{(\backvec e,t)}$ is the adjoint of $\cK^{(e,t)}$, multiplied by the deterministic factor $\mathfrak r^{(\backvec e)}$ if $e\in\E_\hidd$ (\eqref{eq:operator-mf-reverse-operator}). Interchanging the order of integration in~\eqref{eq:compact-op-accumulated-operator-update} exchanges the two families of training post-activations, so the same argument gives~\eqref{eq:compact-op-kernel-envelope} for the reverse edge.
\end{proof}

\subsubsection{Operator bounds and regularity of the mean-field fields}
\label{sec:compact-op-regularity}

We now seek versions of the mean-field pre- and post-activations with $C^1$ paths in $x$ on forward edges and continuous paths in $x$ on backward edges. For this we first prove regularity of forward activations. We use this regularity to modify the forward activations to obtain a path-wise continuous version afterwards. To extend pathwise continuity to the backward fields, we use Proposition~\ref{prop:compact-op-uniform-local} to express the backward adjoint terms as finite linear combinations of forward post-activations, then apply Lemma~\ref{lem:compact-op-memory-continuity} to those combinations to obtain continuous modifications of the backward activations. 

\begin{prop}[Forward Hilbert-space Lipschitz bounds]\label{prop:compact-op-forward-lipschitz}
There is $C<\infty$, depending only on $\IA$, $\IM$, and $(\mathfrak r^{(e)})_{e\in\E_\hidd}$, such that, for every $e=(u,v)\in\E$ and $t\in[T]$, the maps $\cA^{(e)}(t,\cdot):\cX\to H_u$ and $\cG^{(e)}(t,\cdot):\cX\to H_v$ are Lipschitz with constant $C$.
\end{prop}
\begin{proof}
The initial operators~$\mathsf T^{(e)}$ have uniformly bounded operator norms by~\eqref{eq:operator-mf-initial}. By Corollary~\ref{cor:compact-op-learned-kernel}, there are~$C,\alpha>0$ such that~$\|\cK^{(e,t)}a\|_{\psi_\alpha}\le C\|a\|_{H_u}$ for all~$e=(u,v)\in\E$, $t\in[T]$, and~$a\in H_u$. Since~$L^{\psi_\alpha}$ embeds continuously into~$H_v$ (with a deterministic value when~$v\in\V_\out$), the operators~$(1-r)^{t-1}\mathsf T^{(e)}+\cK^{(e,t)}$ have uniformly bounded~$H_u\to H_v$ norms. Forward induction using the globally Lipschitz activation functions proves the claim.
\end{proof}

\begin{prop}[Fixed training span for the forward adjoint]\label{prop:compact-op-forward-adjoint}
For a forward hidden edge $e=(u,v)$, let $P_e$ be the orthogonal projection in $H_v$ onto the span of the entries of $\cA^{(\backvec e)}(\mathcal T^{(\backvec e,T)})$. The finite-rank contraction $\mathsf B^{(e)}:=P_e(\mathsf Z^{(\backvec e)})^*:H_u\to H_v$ satisfies
\[
 \mathsf B^{(e)}\cA^{(e)}(t,x)=(\mathsf Z^{(\backvec e)})^*\cA^{(e)}(t,x)
 \qquad\text{in }H_v\text{ for all }t\in[T]\text{ and }x\in\cX.
\]
There are $C<\infty$ and $\alpha>0$ such that, uniformly over forward hidden edges $e=(u,v)$,
\begin{equation}\label{eq:compact-op-forward-adjoint-bound}
 \|\mathsf B^{(e)}\|_{H_u\to L^{\psi_\alpha}}\le C.
\end{equation}
\end{prop}
\begin{proof}
For every $t\in[T]$ and $x\in\cX$, Corollary~\ref{cor:compact-op-gaussian-adjoint} puts $(\mathsf Z^{(\backvec e)})^*\cA^{(e)}(t,x)$ in the span of the entries of $\cA^{(\backvec e)}(\mathcal T^{(\backvec e,t-1)})$, hence in the range of $P_e$ so the first identity follows.
Write $n:=T\mathfrak b$ and $A:=\cA^{(\backvec e)}(\mathcal T^{(\backvec e,T)}):\ell_2^n\to H_v$. Its Moore--Penrose inverse $A^+:H_v\to\ell_2^n$ is bounded because $A$ has finite rank. Since $P_e=AA^+$,
\[
 \begin{aligned}
 \|\mathsf B^{(e)}\|_{H_u\to L^{\psi_\alpha}}
 &=\|AA^+(\mathsf Z^{(\backvec e)})^*\|_{H_u\to L^{\psi_\alpha}}\\
 &\le \|A\|_{\ell_2^n\to L^{\psi_\alpha}}\,\|A^+\|_{H_v\to\ell_2^n}
 \,\underbrace{\|(\mathsf Z^{(\backvec e)})^*\|_{H_u\to H_v}}_{=\,\|\mathsf Z^{(\backvec e)}\|_{H_v\to H_u}=1}.
 \end{aligned}
\]
For $s\in[T]$ and $k\in[\mathfrak b]$, the post-activations $\cA^{(\backvec e)}(s,x_k^{(s)},\mathfrak z_k^{(s)})$ have the finite-sample law identified in Proposition~\ref{prop:compact-op-identification} and are therefore sub-Weibull by Theorem~\ref{thm:compact-op-finite-mf-subweibull}. Thus the product is finite for a common $\alpha>0$ over the finitely many forward hidden edges.
\end{proof}

\begin{cor}[Forward pre-activation operator bound]\label{cor:compact-op-forward-operator-bound}
There are $C<\infty$ and $\alpha>0$ such that for every forward edge $e=(u,v)$ and $t\in[T]$ there exists a bounded linear operator $\mathsf L^{(e,t)}:H_u\to L^{\psi_\alpha}$ with
\begin{equation}\label{eq:compact-op-forward-operator-bound}
 \|\mathsf L^{(e,t)}\|_{H_u\to L^{\psi_\alpha}}\le C,
 \qquad
 \cG^{(e)}(t,x)=\mathsf L^{(e,t)}\cA^{(e)}(t,x),\quad \forall x\in\cX.
\end{equation}
\end{cor}
\begin{proof}
Recall that for every $e\in\bar\E$ the pre-activation is
\begin{equation}\label{eq:compact-op-preactivation-terms}
 \cG^{(e)}(t,\cdot)
 =\bigl(\cK^{(e,t)}+(1-r)^{t-1}\mathsf T^{(e)}\bigr)\cA^{(e)}(t,\cdot),
 \qquad
 \mathsf T^{(e)}=\begin{cases}
 \mathsf Z^{(e)}, & e\in\bar\E_\out(\V_\bou),\\
 \mathsf Z^{(e)}+\mathfrak r^{(e)}(\mathsf Z^{(\backvec e)})^*, & e\in\bar\E_\hidd,\\
 (\mathsf Z^{(\backvec e)})^*, & e\in\bar\E_\In(\V_\bou).
 \end{cases}
\end{equation}

For a forward edge $e$, set
\[
 \mathsf L^{(e,t)}=\cK^{(e,t)}+(1-r)^{t-1}\begin{cases}
 \mathsf Z^{(e)}+\mathfrak r^{(e)}\mathsf B^{(e)}, & e\in\E_\hidd,\\
 \mathsf T^{(e)}, & e\in\E_\bou.
 \end{cases}
\]
The adjoint identity in Proposition~\ref{prop:compact-op-forward-adjoint} gives $\cG^{(e)}(t,x)=\mathsf L^{(e,t)}\cA^{(e)}(t,x)$. For any $e=(u,v)\in\bar\E_{\to\hidd}$, Gaussianity and the isometry property give
\begin{equation}\label{eq:compact-op-gaussian-operator-bound}
 \|\mathsf Z^{(e)}\|_{H_u\to L^{\psi_2}}
 :=\sup_{\substack{h\in H_u\\\|h\|_{H_u}\le1}}\|\mathsf Z^{(e)}h\|_{\psi_2}
 \le C.
\end{equation}
By Corollary~\ref{cor:compact-op-learned-kernel} there are~$C_K,\alpha_K>0$ such that~$\|\cK^{(e,t)}a\|_{\psi_{\alpha_K}}\le C_K\|a\|_{H_u}$ for every~$a\in H_u$, uniformly over edges and times. By Proposition~\ref{prop:compact-op-forward-adjoint} there are~$C_B,\alpha_B>0$ such that~$\|\mathsf B^{(e)}a\|_{\psi_{\alpha_B}}\le C_B\|a\|_{H_u}$ on all forward hidden edges. Take~$\alpha=\min\{2,\alpha_K,\alpha_B\}$ and combine these estimates with~\eqref{eq:compact-op-gaussian-operator-bound} and the boundedness of~$\mathsf T^{(e)}:H_u\to\R$ on output edges.
\end{proof}

\begin{prop}[Uniform $L^2$ and Gaussian variance bounds]\label{prop:compact-op-uniform-l2}
Let $X\subseteq\cX$ and $Z\subseteq\cY$ be compact. There is $C_{X,Z}<\infty$ such that for every $e=(u,v)\in\bar\E$ and $t\in[T]$ the following bounds hold for all $\zeta=x\in X$ on forward edges and all $\zeta=(x,z)\in X\times Z$ on backward edges:
\[
 \|\cA^{(e)}(t,\zeta)\|_{H_u}+\|\cG^{(e)}(t,\zeta)\|_{H_v}\le C_{X,Z}.
\]
For $e=(u,v)\in\bar\E_{\to\hidd}$, we also have
\begin{equation}\label{eq:compact-op-local-gaussian-variance}
 \E_v\bigl[\Xi^{(e)}(t,\zeta)^2\bigr]
 =\|\cA^{(e)}(t,\zeta)\|_{H_u}^2\le C_{X,Z}.
\end{equation}
\end{prop}
\begin{proof}
The maps $\mathsf Z^{(e)}$ are isometries and their adjoints are contractions, so $\mathsf T^{(e)}$ is bounded by its definition \eqref{eq:operator-mf-initial}. By Corollary~\ref{cor:compact-op-learned-kernel} there are~$C,\alpha>0$ such that~$\|\cK^{(e,t)}a\|_{\psi_\alpha}\le C\|a\|_{H_u}$ for all~$e=(u,v)\in\bar\E$, $t\in[T]$, and~$a\in H_u$. The embedding into~$H_v$ gives a uniform~$H_u\to H_v$ bound for~$(1-r)^{t-1}\mathsf T^{(e)}+\cK^{(e,t)}$. The boundary values are bounded on $X$ and $Z$. The forward activation functions are globally Lipschitz, and the backward activation rule \eqref{eq:compact-op-backward-function} uses bounded first derivatives. The forward and backward recursions give the uniform $L^2$ bounds. The Gaussian isometry gives \eqref{eq:compact-op-local-gaussian-variance}, after increasing $C_{X,Z}$ if necessary.
\end{proof}

For $e\in\E_\hidd$, Proposition~\ref{prop:compact-op-forward-adjoint} uses the fact that $(\mathsf Z^{(\backvec e)})^*\cA^{(e)}(t,x)$ lies in the fixed span of the backward post-activations $\cA^{(\backvec e)}(\mathcal T^{(\backvec e,T)})$ for every $t$ and $x$. On $\backvec e$, the span of the forward post-activations at the training arguments need not suffice. Indeed, the adjoint identity of Corollary~\ref{cor:compact-op-gaussian-adjoint} on $\backvec e$ involves the forward post-activations
\[
 \cA^{(e)}(\mathcal T_{(t,x)}^{(e,t)})
 =\bigl[\cA^{(e)}(\mathcal T^{(e,t)})\quad\cA^{(e)}(t,x)\bigr].
\]
Their Gram matrix can change rank with $x$, depending on whether $\cA^{(e)}(t,x)$ lies in the span of the post-activations $\cA^{(e)}(s,x_k^{(s)})$, $s\in[t]$, $k\in[\mathfrak b]$. We bound $\mu^{(\backvec e,t)}(x,z)$ directly, without a uniform bound on the pseudoinverse of this matrix.

\begin{prop}[Uniform local Gaussian representations]\label{prop:compact-op-uniform-local}
Let $X\subseteq\cX$ and $Z\subseteq\cY$ be compact. For $x\in X$, $z\in Z$, $t\in[T]$, and $v\in\V_\hidd$, set
\[
 \begin{aligned}
 Y_v(t,x)&:=\left(
   (\Xi^{(e)}(\mathcal T_{(t,x)}^{(e,t)}))_{e\in\E_\In(v)},
   (\Xi^{(e)}(\mathcal T^{(e,t)}))_{e\in\backvec\E_\In(v)}\right),\\
 \backvec{Y}_v(t,x,z)&:=\left(
   (\Xi^{(e)}(\mathcal T_{(t,x)}^{(e,t)}))_{e\in\E_\In(v)},
   (\Xi^{(e)}(\mathcal T_{(t,x,z)}^{(e,t)}))_{e\in\backvec\E_\In(v)}\right).
 \end{aligned}
\]
Each member of $(\cG^{(e)})_{e\in\bar\E_\In(v)}$ and $(\cA^{(e)})_{e\in\bar\E_\out(v)}$, evaluated at $(t,x)$ on a forward edge or at $(t,x,z)$ on a backward edge, admits a deterministic representation as a function of $Y_v(t,x)$ or $\backvec{Y}_v(t,x,z)$, respectively, so that the representing maps are pseudo-Lipschitz uniformly in $x\in X$ on forward edges and in $(x,z)\in X\times Z$ on backward edges.

There is $C_{X,Z}<\infty$ such that for every $e=(u,v)\in\E_\hidd$ and $t\in[T]$ the coefficients $\mu^{(\backvec e,t)}(x,z)\in\R^{t\mathfrak b+1}$ of Corollary~\ref{cor:compact-op-gaussian-adjoint} satisfy
\begin{equation}\label{eq:compact-op-query-adjoint}
 \begin{aligned}
 (\mathsf Z^{(e)})^*\cA^{(\backvec e)}(t,x,z)
 &=\cA^{(e)}(\mathcal T_{(t,x)}^{(e,t)})\mu^{(\backvec e,t)}(x,z),\qquad \forall (x,z)\in X\times Z,\\
 \sup_{(x,z)\in X\times Z}\|\mu^{(\backvec e,t)}(x,z)\|_2&\le C_{X,Z}.
 \end{aligned}
\end{equation}
\end{prop}
\begin{proof}
Enlarging the compact sets by finitely many points, we may assume that $X_{\mathrm{tr}}\subseteq X$ and $\mathfrak z_k^{(s)}\in Z$ for all $s\in[T]$ and $k\in[\mathfrak b]$. Write $\zeta=x$ on forward edges and $\zeta=(x,z)$ on backward edges. The constants $C_{X,Z}$ are uniform in $e,t,x,z$.

At a hidden vertex $u$, the post-activation rules read
\[
\begin{aligned}
 \cA^{(e)}(t,x)&=\Psi^{(e)}\!\left([\cG^{(e')}(t,x)]_{e'\in\E_\In(u)}\right), &&\forall e\in\E_\out(u),\\
 \cA^{(e)}(t,x,z)&=\Psi^{(e)}\!\left([\cG^{(e')}(t,x)]_{e'\in\E_\In(u)},
 [\cG^{(\backvec{e'})}(t,x,z)]_{e'\in\E_\out(u)}\right), &&\forall e\in\backvec{\E_\In(u)}.
\end{aligned}
\]
For every $e=(u,v)\in\bar\E_{\to\hidd}$, the pre-activation decomposes as
\[
 \begin{aligned}
 \cG^{(e)}(t,\zeta)
 &=(1-r)^{t-1}\Xi^{(e)}(t,\zeta)+\cK^{(e,t)}\cA^{(e)}(t,\zeta)\\
 &\quad+(1-r)^{t-1}\begin{cases}
 \mathfrak r^{(e)}(\mathsf Z^{(\backvec e)})^*\cA^{(e)}(t,\zeta),&\text{if }u\in\V_\hidd,\\
 0,&\text{if }u\in\V_\bou.
 \end{cases}
 \end{aligned}
\]

\emph{Induction statement.} We prove the representations separately for the post-activation and each term of the pre-activation. More precisely, at each exploration instance $\IT\le T$, for every $\mathfrak e=(a,b)\in\bar\E$ and $s\in[\IT^{(\mathfrak e)}]$, we claim that each of the following quantities is a pseudo-Lipschitz function of $Y_w(s,x)$ uniformly in $x\in X$ on forward edges, or of $\backvec Y_w(s,x,z)$ uniformly in $(x,z)\in X\times Z$ on backward edges, with $w$ as indicated:
\begin{enumerate}
\item[(i)] $\cA^{(\mathfrak e)}(s,\zeta)$, $w=a$, if $a\in\V_\hidd$,
\item[(ii)] $\Xi^{(\mathfrak e)}(s,\zeta)$, $w=b$, if $b\in\V_\hidd$,
\item[(iii)] $\cK^{(\mathfrak e,s)}\cA^{(\mathfrak e)}(s,\zeta)$, $w=b$, if $b\in\V_\hidd$,
\item[(iv)] For $\mathfrak e\in\bar\E_\hidd$, put $S:=\mathcal S^{(\mathfrak e,s)}(x)$. The adjoint term satisfies
\[
 \begin{aligned}
 (\mathsf Z^{(\backvec{\mathfrak e})})^*\cA^{(\mathfrak e)}(s,\zeta)
 &=\cA^{(\backvec{\mathfrak e})}(S)\mu^{(\mathfrak e,s)}(\zeta)\quad\text{in }H_b,\\
 \mu^{(\mathfrak e,s)}(\zeta)
 &:=\bigl[\Sigma^{(\backvec{\mathfrak e})}(S,S)\bigr]^+
 \E_a\!\left[\Xi^{(\backvec{\mathfrak e})}(S)^\dagger\cA^{(\mathfrak e)}(s,\zeta)\right],
 \end{aligned}
\]
with the uniform bounds
\[
 \begin{aligned}
 \sup_{x\in X}\|\mu^{(\mathfrak e,s)}(x)\|_2&\le C_{X,Z}, &&\text{if }\mathfrak e\in\E_\hidd,\\
 \sup_{(x,z)\in X\times Z}\|\mu^{(\mathfrak e,s)}(x,z)\|_2&\le C_{X,Z}, &&\text{if }\mathfrak e\in\backvec{\E_\hidd}.
 \end{aligned}
\]
In particular, the adjoint term has the stated pseudo-Lipschitz representation with $w=b$.
\end{enumerate}
At $\IT=0$, the range of $s$ is empty. Consider a step $\IT'=\IT+\mathbf1_e$ with $e=(u,v)\in\bar\E$ and set $t=\IT^{(e)}+1$.

\emph{(i) Post-activation.} If $u\in\V_\hidd$, local chronology at $\IT'$ gives $\IT^{(\mathfrak e)}\ge t$ for every incoming edge $\mathfrak e$ used in the post-activation rule for $e$. Substituting the representations from~(ii)--(iv) into the decomposition above gives the required representations of the incoming pre-activations. Composition with $\Psi^{(e)}$ gives~(i), since $Y_u(t,x)$ is a coordinate projection of $\backvec Y_u(t,x,z)$.

If $v\in\V_\bou$, this completes the step. 

\emph{(ii) Gaussian evaluation.} $\Xi^{(e)}(t,\zeta)$ is a coordinate projection of $Y_v(t,x)$ on forward edges and of $\backvec Y_v(t,x,z)$ on backward edges.

\emph{(iii) Kernel term.} By one-step balance, $\IT^{(\backvec e)}\ge t-1$. At training arguments the adjoined Gaussian evaluations duplicate entries of the training rows. Thus~(i) for $\backvec e$ through time $t-1$ gives $\cA^{(\backvec e)}(\mathcal T^{(\backvec e,t-1)})$ as a pseudo-Lipschitz function of
\[
 \bigl(\Xi^{(\mathfrak e)}(\mathcal T^{(\mathfrak e,t-1)})\bigr)_{\mathfrak e\in\bar\E_\In(v)},
\]
which is a coordinate projection of both $Y_v(t,x)$ and $\backvec Y_v(t,x,z)$ for every $x\in X$ and $z\in Z$.

Put $a=\cA^{(e)}(t,\zeta)$. For $e\in\E$, Corollary~\ref{cor:compact-op-learned-kernel} bounds the pseudo-Lipschitz norm of $\kappa^{(e,t)}$, and Proposition~\ref{prop:compact-op-uniform-l2} bounds $\|a\|_{H_u}$ uniformly. Hence
\[
 \begin{aligned}
 \cK^{(e,t)}a
 &=\bigl\langle\kappa^{(e,t)}\bigl(\cA^{(\backvec e)}(\mathcal T^{(\backvec e,t-1)})\bigr),a\bigr\rangle_{H_u},\\
 \bigl\|\eta\mapsto\langle\kappa^{(e,t)}(\eta),a\rangle_{H_u}\bigr\|_{\operatorname{PLip}_m}
 &\le \|\kappa^{(e,t)}\|_{\operatorname{PLip}_m}\|a\|_{H_u}\le C_{X,Z}.
 \end{aligned}
\]
For $e\in\backvec\E$, the same estimate for the dependence on $\cA^{(\backvec e)}(\mathcal T^{(\backvec e,t-1)})$ follows by interchanging the training post-activation families in the proof of Corollary~\ref{cor:compact-op-learned-kernel} and absorbing the deterministic adjoint factor into $C_{X,Z}$. In either case, composition gives the asserted pseudo-Lipschitz representation of $\cK^{(e,t)}a$.

\emph{(iv) Adjoint term and memory coefficients.} Suppose $e\in\bar\E_\hidd$. In each direction we first bound the coefficients and then use the bound to represent the adjoint term. For each $x\in X$, Corollary~\ref{cor:compact-op-gaussian-adjoint} applied on $X_{\mathrm{tr}}\cup\{x\}$ gives the adjoint identity in~(iv).

\emph{Forward adjoint.} If $e\in\E_\hidd$, then $\mathcal S^{(e,t)}(x)=\mathcal T^{(\backvec e,t-1)}$ does not depend on $x$. By Cauchy--Schwarz in the formula for $\mu^{(e,t)}(x)$ in~(iv),
\[
 \begin{aligned}
 \|\mu^{(e,t)}(x)\|_2
 &\le \bigl\|[\Sigma^{(\backvec e)}(\mathcal T^{(\backvec e,t-1)},\mathcal T^{(\backvec e,t-1)})]^+\bigr\|_{\op}\\
 &\quad\cdot\bigl(\E_u\|\Xi^{(\backvec e)}(\mathcal T^{(\backvec e,t-1)})\|_2^2\bigr)^{1/2}\|\cA^{(e)}(t,x)\|_{H_u}.
 \end{aligned}
\]
The first two factors do not depend on $x$, and the third is uniformly bounded on $X$ by Proposition~\ref{prop:compact-op-uniform-l2}. The representation of $\cA^{(\backvec e)}(\mathcal T^{(\backvec e,t-1)})$ in~(iii) and the uniform bound on $\mu^{(e,t)}(x)$ now give the required pseudo-Lipschitz bound for their product.

\emph{Backward adjoint.} If $e\in\backvec{\E_\hidd}$, the Gram matrix in~(iv) can depend on $x$. Let $H$ be the column vector of the coordinates of $\backvec Y_u(t,x,z)$ from edges other than $\backvec e$. The remaining coordinates form $\Xi^{(\backvec e)}(\mathcal T_{(t,x)}^{(\backvec e,t)})^\dagger$. These two vectors are centered independent Gaussians, and by~(i) at the current step, $\cA^{(e)}(t,x,z)$ is a uniformly pseudo-Lipschitz function of them. By Lemma~\ref{lem:compact-op-coefficient} there are $C<\infty$ and $q\ge0$ independent of $(x,z)$ such that
\[
 \|\mu^{(e,t)}(x,z)\|_2
 \le C\bigl(1+\E_u\|\Xi^{(\backvec e)}(\mathcal T_{(t,x)}^{(\backvec e,t)})\|_2^q+\E_u\|H\|_2^q\bigr)\le C_{X,Z}.
\]
For the last inequality, Proposition~\ref{prop:compact-op-uniform-l2} gives a uniform upper bound on the variances of all coordinates of both Gaussian vectors, hence on their moments of order~$q$. Unlike the forward estimate, this argument needs no uniform bound on the Gram pseudoinverse: the regression lemma applies even when the covariance is singular or its rank varies with~$x$. Local chronology gives $\IT^{(\backvec e)}\ge t$ because the forward edge $\backvec e$ enters $u$. Thus~(i) for $\backvec e$ through time $t$ represents both $\cA^{(\backvec e)}(\mathcal T^{(\backvec e,t)})$ and $\cA^{(\backvec e)}(t,x)$ as uniformly pseudo-Lipschitz functions of $Y_v(t,x)$. Since $Y_v(t,x)$ is a coordinate projection of $\backvec Y_v(t,x,z)$ and the coefficients $\mu^{(e,t)}(x,z)$ are uniformly bounded, the product $\cA^{(\backvec e)}(\mathcal T_{(t,x)}^{(\backvec e,t)})\mu^{(e,t)}(x,z)$ has the required representation. This proves \eqref{eq:compact-op-query-adjoint} for the forward edge $\backvec e$.

This completes the step. By Lemma~\ref{lem:always next IT}, the induction reaches $\IT\equiv T$. Combining the representations in~(ii)--(iv) in the pre-activation rule gives the asserted representations of the pre-activations, while~(i) gives those of the post-activations.

\end{proof}

\begin{cor}[Uniform pointwise sub-Weibull bounds]\label{cor:compact-op-uniform-pointwise}
For compact $X\subseteq\cX$ and $Z\subseteq\cY$, there are $C,\gamma>0$ such that every forward pre- or post-activation $F$ at a fixed time satisfies $\sup_{x\in X}\|F(x)\|_{\psi_\gamma}\le C$, and every backward one satisfies $\sup_{(x,z)\in X\times Z}\|F(x,z)\|_{\psi_\gamma}\le C$.
\end{cor}
\begin{proof}
Enlarge $X$ to contain $X_{\mathrm{tr}}$ and $Z$ to contain all $\mathfrak z_k^{(s)}$, $s\in[T]$, $k\in[\mathfrak b]$. Proposition~\ref{prop:compact-op-uniform-l2} bounds the coordinate variances of the Gaussian inputs $Y_v(t,x)$ and $\backvec Y_v(t,x,z)$ uniformly. The uniformly pseudo-Lipschitz maps of Proposition~\ref{prop:compact-op-uniform-local} have a common polynomial growth bound, so the hidden pre- and post-activations are uniformly sub-Weibull. At boundary vertices the fields are deterministic, so Proposition~\ref{prop:compact-op-uniform-l2} gives the bound.
\end{proof}

\begin{prop}[Hilbert-space regularity of the mean-field fields]\label{prop:compact-op-hilbert-regularity}
Let $Q\subset\cX$ be a closed cube. For $e\in\E$ and $t\in[T]$, let $F$ denote either $\cA^{(e)}(t,\cdot)$ or $\cG^{(e)}(t,\cdot)$ in the forward case, and either $\cA^{(\backvec e)}(t,\cdot)$ or $\cG^{(\backvec e)}(t,\cdot)$ in the backward case. For backward $F$, write $F(x,z):=F(x)z$.
\begin{enumerate}
\item\label{itm:compact-op-hilbert-forward}\emph{Forward derivatives.}
There are $C_Q,\gamma_{\mathrm f}>0$ such that each forward $F$ is $C^1$ into $L^{\psi_{\gamma_{\mathrm f}}}$ in the interior of $Q$ and its gradient extends to $Q$ with
\[
 \bigl\|\|\nabla F(x)-\nabla F(y)\|_2\bigr\|_{\psi_{\gamma_{\mathrm f}}}\le C_Q\|x-y\|_2,\qquad \forall x,y\in Q.
\]
\item\label{itm:compact-op-hilbert-backward-increments}\emph{Backward bounds.}
There are $C_Q,\gamma_{\mathrm b}>0$ such that each backward $F$ satisfies, for all $x,y\in Q$ and $z\in\cY$,
\[
 \|F(x,z)\|_{\psi_{\gamma_{\mathrm b}}}\le C_Q\|z\|_2,
 \qquad
 \|F(x,z)-F(y,z)\|_{L^2}\le C_Q\|z\|_2\|x-y\|_2.
\]
\end{enumerate}
\end{prop}
\begin{proof}
\emph{Estimates used in both induction cases.} Choose a common pseudo-Lipschitz exponent $m$ and constant $C_\Psi$ for the finitely many derivatives $D\Psi^{(\mathfrak e)}$ with $\mathfrak e\in\E_\out(\V_\hidd)$. Throughout the proof, $C_Q$ may increase between estimates and depends only on $Q$ and the data in Setting~\ref{setting:compact-op}.

For every $v\in\V_\hidd$ and $t\in[T]$, put $g_v(t,x):=[\cG^{(\mathfrak e)}(t,x)]_{\mathfrak e\in\E_\In(v)}$. By Corollary~\ref{cor:compact-op-forward-operator-bound}, there are $C_{\mathrm L},\alpha>0$ such that for every forward edge $\mathfrak e=(a,b)$ and time $t\in[T]$ there is a bounded linear operator $\mathsf L^{(\mathfrak e,t)}$ satisfying, for all $x\in\cX$ and $h\in H_a$,
\[
 \cG^{(\mathfrak e)}(t,x)=\mathsf L^{(\mathfrak e,t)}\cA^{(\mathfrak e)}(t,x),\qquad
 \|\mathsf L^{(\mathfrak e,t)}h\|_{\psi_\alpha}\le C_{\mathrm L}\|h\|_{H_a}.
\]
Propositions~\ref{prop:compact-op-uniform-l2} and~\ref{prop:compact-op-forward-lipschitz} bound $\|\cA^{(\mathfrak e)}(t,x)\|_{H_a}$ uniformly on $Q$ and $\|\cA^{(\mathfrak e)}(t,x)-\cA^{(\mathfrak e)}(t,y)\|_{H_a}$ by a constant times $\|x-y\|_2$. Applying the operator bound to each component gives
\begin{equation}\label{eq:compact-op-forward-norm-moments}
 \sup_{x\in Q}\bigl\|\|g_v(t,x)\|_2\bigr\|_{\psi_\alpha}\le C_Q,
 \qquad
 \bigl\|\|g_v(t,x)-g_v(t,y)\|_2\bigr\|_{\psi_\alpha}\le C_Q\|x-y\|_2,
 \qquad \forall x,y\in Q.
\end{equation}
Set
\[
 \beta:=\frac{\alpha}{m+1},\qquad \gamma_{\mathrm f}:=\frac{\alpha}{m+2},\qquad
 \frac1{\gamma_{\mathrm f}}=\frac1\beta+\frac1\alpha.
\]
For $\mathfrak e\in\E_\out(v)$, set $J^{(\mathfrak e)}(t,x):=D\Psi^{(\mathfrak e)}(g_v(t,x))$. Then
\[
 \begin{aligned}
 \|J^{(\mathfrak e)}(t,x)-J^{(\mathfrak e)}(t,y)\|_2
 &\le C_\Psi\bigl(1+\|g_v(t,x)\|_2^m+\|g_v(t,y)\|_2^m\bigr)
 \|g_v(t,x)-g_v(t,y)\|_2.
 \end{aligned}
\]
The first bound in~\eqref{eq:compact-op-forward-norm-moments} bounds the factor in parentheses in $L^{\psi_{\alpha/m}}$ for $m>0$ and in $L^\infty$ for $m=0$. Combining this with the increment bound by weighted AM--GM and H\"older's inequality in the exponential moments gives
\begin{equation}\label{eq:compact-op-activation-derivative-increments}
 \bigl\|\|J^{(\mathfrak e)}(t,x)-J^{(\mathfrak e)}(t,y)\|_2\bigr\|_{\psi_\beta}\le C_Q\|x-y\|_2,
 \qquad \forall x,y\in Q.
\end{equation}

By Corollary~\ref{cor:compact-op-uniform-pointwise} applied to $Q$ and the closed unit ball of $\cY$, there exist $C_Q,\gamma_{\mathrm b}>0$ such that every backward $F$ satisfies $\|F(x,z)\|_{\psi_{\gamma_{\mathrm b}}}\le C_Q$ for $x\in Q$ and $\|z\|_2\le1$. By linearity in $z$,
\[
 \|F(x,z)\|_{\psi_{\gamma_{\mathrm b}}}\le C_Q\|z\|_2,\qquad x\in Q,\quad z\in\cY.
\]

\emph{Induction.} Let $\IT\le T$ be an exploration instance. For every $e\in\E$ and every $t\in[\IT^{(e)}]$, we claim that $\cA^{(e)}(t,\cdot)$ and $\cG^{(e)}(t,\cdot)$ have the $C^1$ regularity and gradient extension with the bound stated in item~\ref{itm:compact-op-hilbert-forward}.  Moreover for every $e\in\backvec\E$ and every $t\in[\IT^{(e)}]$, we claim that $\cA^{(e)}(t,\cdot)$ and $\cG^{(e)}(t,\cdot)$ satisfy the two bounds stated in item~\ref{itm:compact-op-hilbert-backward-increments}.

The claim is vacuous at $\IT\equiv0$. Suppose it holds at $\IT$ and $\IT\not\equiv T$. By Lemma~\ref{lem:always next IT}, there is an edge $e_\ast\in\bar\E$ such that $\IT':=\IT+\mathbf1_{e_\ast}$ is an exploration instance with $\IT'\le T$. We only need to prove the induction claim for $e=e_\ast$ and $t=(\IT')^{(e_\ast)}$.

\emph{Forward derivatives.} Suppose $e_\ast=(u,v)\in\E$. If $u\in\V_\In$, then $\cA^{(e_\ast)}(t,x)=x_u$ has constant gradient. If $u\in\V_\hidd$, set $g:=g_u(t,\cdot)$. For every $\mathfrak e\in\E_\In(u)$, local chronology at $\IT'$ gives $(\IT')^{(\mathfrak e)}\ge t$. Since $\mathfrak e\ne e_\ast$, the time index $\IT^{(\mathfrak e)}=(\IT')^{(\mathfrak e)}$ is also at least $t$, so the induction hypothesis applies to $\cA^{(\mathfrak e)}(t,\cdot)$. In particular, it is $C^1$ into $L^2$ in the interior of $Q$, with bounded, Lipschitz $L^2$ gradient on $Q$. Applying $\mathsf L^{(\mathfrak e,t)}$ to the derivative in $L^2$ gives, for every $\mathfrak e\in\E_\In(u)$ and $j\in\V_\In$,
\[
 \partial_{x_j}\cG^{(\mathfrak e)}(t,x)
 =\mathsf L^{(\mathfrak e,t)}\partial_{x_j}\cA^{(\mathfrak e)}(t,x).
\] Thus $g$ is $C^1$ into $L^{\psi_\alpha}$ in the interior of $Q$, with
\[
 \sup_{x\in Q}\bigl\|\|Dg(x)\|_{\mathrm F}\bigr\|_{\psi_\alpha}\le C_Q,
 \qquad
 \bigl\|\|Dg(x)-Dg(y)\|_{\mathrm F}\bigr\|_{\psi_\alpha}\le C_Q\|x-y\|_2,
 \qquad \forall x,y\in Q.
\]
To differentiate $\cA^{(e_\ast)}(t,x)=\Psi^{(e_\ast)}(g(x))$ in $L^{\psi_{\gamma_{\mathrm f}}}$, integrate along the segment from $a$ to $b$ and use the pseudo-Lipschitz bound on $D\Psi^{(e_\ast)}$:
\[
 |\Psi^{(e_\ast)}(b)-\Psi^{(e_\ast)}(a)-D\Psi^{(e_\ast)}(a)(b-a)|
 \le C_\Psi(1+\|a\|_2^m+\|b\|_2^m)\|b-a\|_2^2.
\]
For~$a=g(x)$ and~$b=g(y)$, the weight is uniformly bounded in~$L^{\psi_{\alpha/m}}$ (in~$L^\infty$ if~$m=0$). The square of~$\|g(y)-g(x)\|_2$ has~$\psi_{\alpha/2}$ norm at most~$C_Q\|y-x\|_2^2$ by~\eqref{eq:compact-op-forward-norm-moments}. Since $m/\alpha+2/\alpha=1/\gamma_{\mathrm f}$, closure of sub-Weibull variables under products gives
\[
 \bigl\|\Psi^{(e_\ast)}(b)-\Psi^{(e_\ast)}(a)-D\Psi^{(e_\ast)}(a)(b-a)\bigr\|_{\psi_{\gamma_{\mathrm f}}}
 \le C_Q\|y-x\|_2^2.
\]
Fix $x$ in the interior of $Q$ and put $h=y-x$ and $R_g=g(y)-g(x)-Dg(x)h$. Since $D\Psi^{(e_\ast)}$ is bounded and $L^{\psi_\alpha}$ embeds continuously into $L^{\psi_{\gamma_{\mathrm f}}}$,
\[
 \begin{aligned}
 &\bigl\|\Psi^{(e_\ast)}(g(y))-\Psi^{(e_\ast)}(g(x))-D\Psi^{(e_\ast)}(g(x))Dg(x)h\bigr\|_{\psi_{\gamma_{\mathrm f}}}\\
 &\qquad\le C_Q\|h\|_2^2+C_Q\bigl\|\|R_g\|_2\bigr\|_{\psi_\alpha}.
 \end{aligned}
\]
Differentiability of $g$ at $x$ gives $\bigl\|\|R_g\|_2\bigr\|_{\psi_\alpha}=o(\|h\|_2)$ as $h\to0$, so the left-hand side is $o(\|h\|_2)$.

Since $\|\cdot\|_{\psi_{\gamma_{\mathrm f}}}$ may be only a quasi-norm, we use the equivalent norm on the right-hand side of the moment characterization~\eqref{eq:compact-op-sub-weibull-moments} with $\alpha=\gamma_{\mathrm f}$ to define Fr\'echet differentiability into $L^{\psi_{\gamma_{\mathrm f}}}$. The $o(\|h\|_2)$ bound therefore holds in that norm as well. Thus $x\mapsto\cA^{(e_\ast)}(t,x)$ has Fr\'echet derivative
\[
 D_x\cA^{(e_\ast)}(t,x)=D\Psi^{(e_\ast)}(g(x))Dg(x)\colon\cX\to L^{\psi_{\gamma_{\mathrm f}}}.
\]
Extend this derivative to $Q$ by the same formula and write $J:=J^{(e_\ast)}(t,\cdot)$. Split the derivative increment into~$J(x)(Dg(x)-Dg(y))$ and~$(J(x)-J(y))Dg(y)$. In the first term use boundedness of~$J$; in the second use the product bound with~$1/\gamma_{\mathrm f}=1/\beta+1/\alpha$. Thus for all~$x,y\in Q$,
\begin{equation}\label{eq:compact-op-post-gradient-increments}
 \begin{aligned}
 &\bigl\|\|\nabla_{\cX}\cA^{(e_\ast)}(t,x)-\nabla_{\cX}\cA^{(e_\ast)}(t,y)\|_2\bigr\|_{\psi_{\gamma_{\mathrm f}}}\\
 &\quad\le C_Q\bigl\|\|Dg(x)-Dg(y)\|_{\mathrm F}\bigr\|_{\psi_\alpha}
 +C_Q\bigl\|\|J(x)-J(y)\|_2\bigr\|_{\psi_\beta}\bigl\|\|Dg(y)\|_{\mathrm F}\bigr\|_{\psi_\alpha}\\
 &\quad\le C_Q\|x-y\|_2.
 \end{aligned}
\end{equation}
Thus in both cases $\cA^{(e_\ast)}(t,\cdot)$ is $C^1$ into $L^{\psi_{\gamma_{\mathrm f}}}$ in the interior of $Q$, with a Lipschitz gradient extending to $Q$. Since $L^{\psi_{\gamma_{\mathrm f}}}$ embeds continuously into $L^2$, the composition $\mathsf L^{(e_\ast,t)}\cA^{(e_\ast)}(t,\cdot)$ is $C^1$ into $L^{\psi_\alpha}$ in the interior and its gradient has the same extension and Lipschitz properties in $L^{\psi_\alpha}$. Since $\gamma_{\mathrm f}\le\alpha$, this proves the forward claim for $\cG^{(e_\ast)}(t,\cdot)$ as well.

\emph{Backward bounds.} Suppose $e_\ast=\backvec e$ for a forward edge $e=(u,v)$. The $\psi_{\gamma_{\mathrm b}}$ bound was proved before the induction. It remains to bound the $L^2$ increments. If $v\in\V_\out$, then $\cA^{(\backvec e)}(t,x,z)=z_v$ is independent of $x$. Applying the operator defining $\cG^{(\backvec e)}(t,x,z)$ leaves it independent of $x$ as well. If $v\in\V_\hidd$, then
\[
 \cA^{(\backvec e)}(t,x,z)=\sum_{\mathfrak e\in\E_\out(v)}
 \partial_{g_e}\Psi^{(\mathfrak e)}(g_v(t,x))\,\cG^{(\backvec{\mathfrak e})}(t,x,z).
\]
For each term let $c(x):=\partial_{g_e}\Psi^{(\mathfrak e)}(g_v(t,x))$ and $B(x,z):=\cG^{(\backvec{\mathfrak e})}(t,x,z)$. Local chronology at $\IT'$ gives $(\IT')^{(\backvec{\mathfrak e})}\ge t$. Since $\backvec{\mathfrak e}$ enters $v$ and $e_\ast$ leaves $v$, the time index $\IT^{(\backvec{\mathfrak e})}=(\IT')^{(\backvec{\mathfrak e})}$ is also at least $t$. The induction hypothesis on $\backvec{\mathfrak e}$ gives
\[
 \|B(y,z)\|_{L^4}\le C_Q\|z\|_2,
 \qquad \|B(x,z)-B(y,z)\|_{L^2}\le C_Q\|z\|_2\|x-y\|_2,
\]
where the first estimate uses the embedding of $L^{\psi_{\gamma_{\mathrm b}}}$ into $L^4$. Taking a coordinate of the derivative increment in~\eqref{eq:compact-op-activation-derivative-increments} and using the embedding of $L^{\psi_\beta}$ into $L^4$ gives $\|c(x)-c(y)\|_{L^4}\le C_Q\|x-y\|_2$. Since $c$ is bounded, H\"older's inequality gives
\[
 \begin{aligned}
 &\|c(x)B(x,z)-c(y)B(y,z)\|_{L^2}\\
 &\quad\le \|c(x)\|_{L^\infty}\|B(x,z)-B(y,z)\|_{L^2}
 +\|c(x)-c(y)\|_{L^4}\|B(y,z)\|_{L^4}\\
 &\quad\le C_Q\|z\|_2\|x-y\|_2.
 \end{aligned}
\]
Summing over $\mathfrak e\in\E_\out(v)$ proves the increment bound for $\cA^{(\backvec e)}$. Applying $(1-r)^{t-1}\mathsf T^{(\backvec e)}+\cK^{(\backvec e,t)}:H_v\to H_u$, which is bounded, gives the bound for $\cG^{(\backvec e)}$.

This proves the claim at $\IT'$. At the last instance $\IT\equiv T$ it holds for all edges and times, with the fixed exponents $\gamma_{\mathrm f}$ and $\gamma_{\mathrm b}$. Taking the maximum of the finitely many constants gives a common $C_Q$.
\end{proof}

\begin{rem}[Backward activations as operators]\label{rem:compact-op-backward-dual-paths}
At fixed $t,x$, backward activations are linear in $z\in\cY$. We regard them as random operators in the $\dim\cY$-dimensional space $\mathcal L(\cY,\R)=\cY^*$. We write $\|\cdot\|$ for the operator norm on backward activations and for the absolute value on scalar forward activations.
\end{rem}

\begin{lemma}[Regularity of the mean-field fields]\label{lem:compact-op-regularity}
The activations $\cA$ and $\cG$ admit modifications with the following properties. Below, $F$ denotes the chosen modification of either $\cA^{(e)}(t,\cdot)$ or $\cG^{(e)}(t,\cdot)$ for $e\in\bar\E$ and $t\in[T]$, forward if $e\in\E$ and backward if $e\in\backvec\E$. For a real- or vector-valued map $f$, write $\Lip_X(f):=\sup_{x,y\in X,\,x\ne y}\|f(x)-f(y)\|_2/\|x-y\|_2$, with value zero if $|X|\le1$.
\begin{enumerate}
\item\label{itm:compact-op-forward-regularity} Every forward modification has $C^1$ paths on $\cX$.
For each compact $X\subset\cX$ there are $C,\alpha>0$ such that every forward modification $F$ satisfies
\begin{equation}\label{eq:compact-op-forward-regularity}
 \left\|\sup_{x\in X}|F(x)|\right\|_{\psi_\alpha}\le C,
 \qquad \|\Lip_X(F)\|_{\psi_\alpha}\le C.
\end{equation}
\item\label{itm:compact-op-backward-regularity} Every backward modification has continuous paths in $\cY^*$.
For each compact $X\subset\cX$ there are $C,\alpha>0$ such that every backward modification $F$ satisfies
\begin{equation}\label{eq:compact-op-backward-regularity}
 \begin{aligned}
 \left\|\sup_{x\in X}\|F(x)\|_{\cY^*}\right\|_{\psi_\alpha}&\le C,\\
 \bigl\|\|F(x)-F(y)\|_{\cY^*}\bigr\|_{L^2}&\le C\|x-y\|_2,
 \qquad \forall x,y\in X.
 \end{aligned}
\end{equation}
\end{enumerate}
\end{lemma}
\begin{proof}
Let $X\subset\cX$ be compact. Choose a closed cube $Q$ whose interior contains $X\cup X_{\mathrm{tr}}$. Fix $t\in[T]$.

\emph{Forward fields.}
Choose a closed cube $Q'$ with $Q\subset\operatorname{int}Q'$. By Proposition~\ref{prop:compact-op-hilbert-regularity} applied on $Q'$, there is $\gamma>0$ such that each forward activation at time $t$ is $C^1$ into $L^{\psi_\gamma}$ on $\operatorname{int}Q'$ and its gradient is Lipschitz into $L^{\psi_\gamma}$ on $Q$. Since $\operatorname{int}Q'$ is a neighborhood of $Q$, Lemma~\ref{lem:compact-op-cube-modification} gives a continuous modification $F$ of each such activation on $Q$, $C^1$ in its interior, with $\sup_Q|F|+\sup_Q\|\nabla F\|_2\in L^{\psi_\gamma}$. The segments between points of $X$ lie in $\operatorname{int}Q$, so
\[
 \sup_X|F|\le\sup_Q|F|,\qquad \Lip_X(F)\le\sup_Q\|\nabla F\|_2.
\]
These give the two bounds in \eqref{eq:compact-op-forward-regularity}.

\emph{Backward pre-activations.}
Fix an orthonormal basis $(b_j)_{j=1}^{\dim\cY}$ of $\cY$. For a basis signal $z=b_j$ and a forward edge $e=(u,v)\in\E$, put $f(x)=\cA^{(\backvec e)}(t,x,z)$. By Proposition~\ref{prop:compact-op-hilbert-regularity}, $f:Q\to H_v$ is Lipschitz. If $u\in\V_\In$, the same proposition gives a deterministic Lipschitz pre-activation. For $u\in\V_\hidd$, the pre-activation rule and the definition of $\mathsf T^{(\backvec e)}$ give
\[
 \begin{aligned}
 S&:=(1-r)^{t-1}\mathsf Z^{(\backvec e)}+\cK^{(\backvec e,t)},\\
 \cG^{(\backvec e)}(t,x,z)&=Sf(x)+\begin{cases}
 (1-r)^{t-1}\mathfrak r^{(\backvec e)}(\mathsf Z^{(e)})^*f(x),&e\in\E_\hidd,\\
 0,&v\in\V_\out.
 \end{cases}
 \end{aligned}
\]
For~$a\in H_v$, Gaussianity and the isometry give~$\|\mathsf Z^{(\backvec e)}a\|_{\psi_2}\le C\|a\|_{H_v}$. By Corollary~\ref{cor:compact-op-learned-kernel} there are~$C_K,\alpha_K>0$ such that~$\|\cK^{(\backvec e,t)}a\|_{\psi_{\alpha_K}}\le C_K\|a\|_{H_v}$ for every~$a\in H_v$. Hence~$\|Sa\|_{\psi_\alpha}\le C\|a\|_{H_v}$ with~$\alpha=\min\{2,\alpha_K\}$. Since $f$ is Lipschitz into $H_v$, for all $x,y\in Q$,
\[
 \|Sf(x)-Sf(y)\|_{\psi_\alpha}
 =\|S(f(x)-f(y))\|_{\psi_\alpha}
 \le C\|f(x)-f(y)\|_{H_v}
 \le C'\|x-y\|_2.
\]
The bound on $S$ also gives $Sf(x)\in L^{\psi_\alpha}$ for each $x\in Q$. By Lemma~\ref{lem:compact-op-cube-modification}, $Sf$ has a continuous modification on $Q$ whose supremum in absolute value belongs to $L^{\psi_\alpha}$.

For $e\in\E_\hidd$, Proposition~\ref{prop:compact-op-uniform-local} applied to $Q$ and $\{z\}$ gives
\[
 \begin{aligned}
 (\mathsf Z^{(e)})^*f(x)&=\cA^{(e)}(\mathcal T_{(t,x)}^{(e,t)})\mu^{(\backvec e,t)}(x,z)\quad\text{in }H_u,\qquad \forall x\in Q,\\
 \sup_{x\in Q}\|\mu^{(\backvec e,t)}(x,z)\|_2&<\infty.
 \end{aligned}
\]
Of the forward post-activations in this linear combination, only $\cA^{(e)}(t,x)$ varies with $x$. It is Lipschitz in $L^2$ by Proposition~\ref{prop:compact-op-forward-lipschitz}. The chosen forward modifications have continuous paths and sub-Weibull suprema on $Q$. The linear combination is Lipschitz in $L^2$ because $f$ is Lipschitz and $(\mathsf Z^{(e)})^*$ is a contraction. Hence Lemma~\ref{lem:compact-op-memory-continuity} gives a continuous modification of $(\mathsf Z^{(e)})^*f$ with sub-Weibull supremum. Adding the two modified terms with the displayed coefficient gives the required modification of $\cG^{(\backvec e)}(t,\cdot,z)$ on hidden edges.

\emph{Backward post-activations and dual-valued modifications.}
For each basis signal, use the forward and backward pre-activation modifications in the backward activation rule. At a hidden vertex the activation derivatives are continuous and bounded by global Lipschitzness, so the resulting sum is continuous with sub-Weibull supremum. At an output vertex the post-activation is constant in $x$.

For $F=\cA^{(\backvec e)}(t,\cdot)$ or $F=\cG^{(\backvec e)}(t,\cdot)$, let $F_j$ be the continuous modification of $x\mapsto F(x)b_j$ constructed above. Define
\[
 \widetilde F(x)[z]:=\sum_{j=1}^{\dim\cY}\langle z,b_j\rangle F_j(x),\qquad
 \sup_{x\in Q}\|\widetilde F(x)\|_{\cY^*}\le\sum_{j=1}^{\dim\cY}\sup_{x\in Q}|F_j(x)|.
\]
Then $\widetilde F$ has continuous paths in $\cY^*$ and agrees with $F$ in $L^2$ at each $x$ by linearity in $z$. Moreover, Proposition~\ref{prop:compact-op-hilbert-regularity} gives
\[
 \E\|\widetilde F(x)-\widetilde F(y)\|_{\cY^*}^2
 =\sum_{j=1}^{\dim\cY}\E\bigl|F_j(x)-F_j(y)\bigr|^2
 \le C\|x-y\|_2^2,
 \qquad \forall x,y\in Q.
\]

Exhaust~$\cX$ by closed cubes, each contained in the interior of the next. The modifications on each overlap agree almost surely on a countable dense set and hence everywhere on the overlap by continuity. Intersect these events over the cubes, edges, and times at each vertex to define paths on~$\cX$, taking the zero path off this event. Every compact set lies in the interior of one of the cubes, so the bounds hold for these same modifications on every compact set.
\end{proof}

\begin{proof}[Proof of Theorem~\ref{thm:compact-op-full-law}]
\emph{Construction on $\cX$.} By Proposition~\ref{prop:compact-op-identification}, the recursion on the training input set $X_{\mathrm{tr}}$ defines the bounded operators $\cK^{(e,t)}$ for $e\in\bar\E$ and $t\in[T+1]$. For a forward edge $e=(u,v)$, $t\in[T]$, $\eta\in\R^{1\times t\mathfrak b}$ and $a\in H_u$, the update is
\[
 \begin{aligned}
 \kappa^{(e,t+1)}(\eta)
 &=-\sum_{s=1}^t(1-r)^{t-s}\varphi^{(e,s)}\!\left(
 \left[\eta_{\tau,k}\,\cA^{(e)}(\tau,x_k^{(\tau)})\right]_{\tau\in[s],\,k\in[\mathfrak b]}\right),\\
 \cK^{(e,t+1)}a
 &=\bigl\langle\kappa^{(e,t+1)}\!\left(
 \left[\cA^{(\backvec e)}(s,x_k^{(s)},\mathfrak z_k^{(s)})\right]_{s\in[t],\,k\in[\mathfrak b]}\right),a\bigr\rangle_{H_u}.
 \end{aligned}
\]
Only training evaluations enter the kernel $\kappa^{(e,t+1)}$ and its argument in the formula for $\cK^{(e,t+1)}$. The operators on backward edges are fixed multiples of the adjoints of the forward operators. Hence, with the initial operators fixed, the same operators give the pre-activations on every finite $X\supseteq X_{\mathrm{tr}}$:
\[
 \cG^{(e)}(t,x)=\bigl((1-r)^{t-1}\mathsf T^{(e)}+\cK^{(e,t)}\bigr)\cA^{(e)}(t,x),
 \qquad e\in\bar\E,\quad t\in[T],\quad x\in X.
\]
The finite-set constructions therefore agree on overlaps and define a representation on $\cX$.

\emph{Uniqueness.} For every finite $X\supseteq X_{\mathrm{tr}}$, Proposition~\ref{prop:compact-op-identification} determines the laws $\mu_{X,\cY}^{(v)}$ at all hidden vertices and the response on $[T]\times X$. The boundary post-activations are prescribed, and the output pre-activations are the coordinates of the response.

Fix an input edge $e=(u,v)$, $t\in[T]$, $x\in\cX$ and $z\in\cY$. For any $y\in\cX$, we have $\cA^{(e)}(t,y)=y_u$, so adjointness on $e$ and $\backvec e$ gives
\[
 \begin{aligned}
 y_u\,\cG^{(\backvec e)}(t,x,z)
 &=\bigl\langle\bigl((1-r)^{t-1}\mathsf T^{(e)}+\cK^{(e,t)}\bigr)y_u,\cA^{(\backvec e)}(t,x,z)\bigr\rangle_{H_v}\\
 &=\E_v\bigl[\cG^{(e)}(t,y)\cA^{(\backvec e)}(t,x,z)\bigr].
 \end{aligned}
\]
Choosing $y$ with $y_u=1$, we see that $\mu_{X_{\mathrm{tr}}\cup\{x,y\},\cY}^{(v)}$ determines $\cG^{(\backvec e)}(t,x,z)$ for arbitrary $x$. This proves uniqueness of the activation law on the $\sigma$-algebra generated by the evaluations.

By Lemma~\ref{lem:compact-op-regularity}, the activations at each hidden vertex $v$ admit a joint modification with paths in $S_v$. With the topology of locally uniform convergence of the paths and, on the $C^1$ factors, of their first derivatives, $S_v$ is Polish. Evaluations on a countable dense subset of $\cX$, using a basis of $\cY$ for the backward factors, are continuous and separate points, hence generate the Borel $\sigma$-algebra of $S_v$. Thus the modification is measurable and its law $\mu_{\cX,\cY}^{(v)}$ is uniquely determined by the finite-dimensional laws.
\end{proof}

\subsection{Proof of Theorem~\ref{thm:compact-op-uniform}}

We first construct a coupling on all of $\cX$ that retains the estimates on a prescribed finite input set $F\supseteq X_{\mathrm{tr}}$. Theorem~\ref{thm:compact-op-finite-mf-coupling} supplies coupled mean-field evaluations on $F$, using a basis of $\cY$ for the backward evaluations, this extends to arbitrary error-signals $z\in\cY$. By Proposition~\ref{prop:compact-op-identification}, their joint law is the image of the product of $\mu_{\cX,\cY}^{(v)}$ under these evaluations. Since the spaces $S_v$ are Polish, Theorem~\ref{prop:compact-op-extension} gives an extension carrying paths with that product law whose evaluations agree almost surely with those already coupled.

To obtain uniform estimates on the compact input set $X$, we then use an $\varepsilon$-net argument to extend the bounds from the net to the compact domain. For this we note that, on a high-probability event, the ANN satisfies width-independent Lipschitz bounds for the normalized forward activations and H\"older bounds for the normalized backward increments when one endpoint is a net point. The coupled forward paths have sub-Weibull Lipschitz constants. The coupled backward paths are continuous, and a sub-Weibull envelope for their moduli of continuity lets us control the normalized backward increments at a prescribed tolerance.

\subsubsection{Coupling on the full domain}

\label{sec:compact-op-full-coupling}

We begin by proving the existence of the extended probability space with the extended coupling in this subsection. 
For the rest of the proof, fix widths $\cD$ satisfying the width-ratio condition \eqref{eq:compact-op-ratios} and an arbitrary $[\IA,\IM,\cD]$-training $\theta$ on $(\Omega,\mathcal F,\P)$, \emph{the ANN probability space}. For each $e\in\bar\E$ and $t\in[T]$, the random ANN post- and pre-activation fields before update $t$ are
\[
 \bigl(A^{(e,\theta(t-1))},G^{(e,\theta(t-1))}\bigr)
 \]
as in Definition~\ref{forward construction} and Notation~\ref{nota:backward_weights_and_activations}. The realization function is denoted
\[
 G^{(\theta(t-1))}(x)
 =\bigl(G^{(e_v^{\mathrm{out}},\theta(t-1))}(x)\bigr)_{v\in\V_\out}.
\]
Evaluating the activations on finite families as in Notation~\ref{nota:compact-op-finite-evaluations}, we use the following shorthands for the training error signals and the training post-activations 
\begin{equation}\label{eq:compact-op-finite-batches}
 \begin{aligned}
 z_k^{(t)}&:=\nabla\cL_k^{(t)}\bigl(G^{(\theta(t-1))}(x_k^{(t)})\bigr),\qquad \forall k\in[\mathfrak b],\\
 A^{(e,t)}&:=A^{(e,\theta(t-1))}(\mathbf x^{(t)}),\\
 A^{(\backvec e,t)}&:=A^{(\backvec e,\theta(t-1))}\bigl((x_k^{(t)},z_k^{(t)})_{k\in[\mathfrak b]}\bigr).
 \end{aligned}
\end{equation}

For $D\in\R^n$ or $D\in\mathcal L(\cY,\R^n)$, let $\|D_i\|$ denote the absolute value or the dual norm of its $i$th coordinate, respectively. For all $p\ge1$, put
\[
 \|D\|_{p,n}:=\left(\frac1n\sum_{i=1}^n\|D_i\|^p\right)^{1/p},\qquad
 \|D\|_{\mathrm F}=\sqrt n\,\|D\|_{2,n}.
\]
Thus $\|D\|_{\mathrm F}$ is the Euclidean norm for vectors and the Frobenius norm for operators.

\begin{prop}[Full-domain coupling with estimates on finite input sets]
\label{prop:compact-op-full-coupling}
Let $F\subseteq\cX$ be finite with $X_{\mathrm{tr}}\subseteq F$. There is an extension $(\widehat\Omega,\widehat{\mathcal F},\widehat\P)$ of the ANN probability space carrying, for each $e=(u,v)\in\E$ and $t\in[T]$, random pre- and post-activation fields with paths in
\[
  \begin{array}{rll}
 \widehat{\cA}^{(e)}(t,\cdot)\in C^1(\cX;\R^{\cD(u)}),
 &\widehat{\cG}^{(\backvec e)}(t,\cdot)\in C(\cX;\mathcal L(\cY,\R^{\cD(u)})),
 &\text{if }u\in\V_\hidd,\\
 \widehat{\cG}^{(e)}(t,\cdot)\in C^1(\cX;\R^{\cD(v)}),
 &\widehat{\cA}^{(\backvec e)}(t,\cdot)\in C(\cX;\mathcal L(\cY,\R^{\cD(v)})),
 &\text{if }v\in\V_\hidd.
 \end{array}
\]
For a backward field $H$ at a fixed time, write $H(x,z):=H(x)z$. For $v\in\V_\hidd$ and $i\in[\cD(v)]$ set
\[
 \widehat{\cN}^{(v)}_i
 :=\Bigl(
 (\widehat{\cG}^{(e)}_i(t,\cdot))_{e\in\bar\E_\In(v),\,t\in[T]},
 (\widehat{\cA}^{(e)}_i(t,\cdot))_{e\in\bar\E_\out(v),\,t\in[T]}
 \Bigr).
\]
The processes $\widehat{\cN}^{(v)}_i$ are mutually independent over all pairs $(v,i)$ and have path laws $\widehat{\cN}^{(v)}_i\sim\mu_{\cX,\cY}^{(v)}$.

The extension and the processes $\widehat{\cN}^{(v)}_i$ can be chosen so that there are $C,c,\alpha,\beta>0$, depending only on the data in Setting~\ref{setting:compact-op} and on $F$, and an event $\Omega_0$ with $\widehat\P(\Omega_0^c)\le C\exp(-c d_{\min}^{\alpha})$ such that for every $t\in[T]$,
\begin{equation}\label{eq:compact-op-full-coupling-errors}
 \begin{aligned}
 \Bigl\|\mathbf1_{\Omega_0}\max_{x\in F}\bigl\|G^{(e,\theta(t-1))}(x)-\widehat{\cG}^{(e)}(t,x)\bigr\|_{\mathrm F}\Bigr\|_{\psi_\alpha}
 &\le C(\log d_{\min})^\beta &&\forall e\in\bar\E_{\to\hidd},\\
 \Bigl\|\mathbf1_{\Omega_0}\max_{x\in F}\bigl\|A^{(e,\theta(t-1))}(x)-\widehat{\cA}^{(e)}(t,x)\bigr\|_{\mathrm F}\Bigr\|_{\psi_\alpha}
 &\le C(\log d_{\min})^\beta &&\forall e\in\bar\E_\out(\V_\hidd).
 \end{aligned}
\end{equation}
For the same event $\Omega_0$,
\[
 \Bigl\|\mathbf1_{\Omega_0}\max_{x\in F,\,t\in[T]}
 \|G^{(\theta(t-1))}(x)-\cG(t,x)\|_2\Bigr\|_{\psi_\alpha}
 \le C d_\final^{-1/2}(\log d_{\min})^\beta.
\]
\end{prop}
\begin{proof}
\emph{Coupling on $F$.} Let $B$ be the standard orthonormal basis of $\cY$ and put $q:=\dim\cY$. Suppose first that
\[
 d_{\min}\ge\max\{2,T(\mathfrak b+|F|q)\}.
\]

Since $|B|=q$, Theorem~\ref{thm:compact-op-finite-mf-coupling} applies with $X=F$ and $Z=B$. It gives an extension of the ANN probability space carrying mutually independent tuples
\[
 Y_i^{(v)}\sim\nu_{F,B}^{(v)},\qquad v\in\V_\hidd,\quad i\in[\cD(v)],
\]
and an event $\Omega_0$ with complement of probability at most $C\exp(-c d_{\min}^\alpha)$. For each pre- or post-activation at a hidden vertex, the Euclidean norm of the error at each $x\in F$ on forward edges and each $(x,b)\in F\times B$ on backward edges, multiplied by $\mathbf1_{\Omega_0}$, has $\psi_\alpha$ norm at most $C(\log d_{\min})^\beta$.

\emph{Extension to paths on $\cX$.} We now realize $Y:=(Y_i^{(v)})_{v,i}$ as the evaluations of independent paths with the prescribed laws. On the Polish space
\[
 S:=\prod_{v\in\V_\hidd}S_v^{\cD(v)}
 \quad\text{put}\quad
 \lambda:=\bigotimes_{v\in\V_\hidd}\bigl(\mu_{\cX,\cY}^{(v)}\bigr)^{\otimes\cD(v)}.
\]
Let $\pi$ be the continuous map on $S$ that evaluates each forward path $f$ at $x\in F$ and each backward path $g$ as $g(x)[b]$ at $(x,b)\in F\times B$. The modifications in Theorem~\ref{thm:compact-op-full-law} preserve these finite-dimensional laws. Taking vertex marginals in Proposition~\ref{prop:compact-op-identification} and using independence, we obtain
\[
 \lambda\circ\pi^{-1}
 =\bigotimes_{v\in\V_\hidd}\bigl(\nu_{F,B}^{(v)}\bigr)^{\otimes\cD(v)}
 =\Law(Y).
\]
By Theorem~\ref{prop:compact-op-extension}, there exists a further extension carrying an $S$-valued tuple $\widehat{\cN}:=(\widehat{\cN}^{(v)}_i)_{v,i}$ such that
\[
 \Law(\widehat{\cN})=\lambda,\qquad \pi(\widehat{\cN})=Y\quad\text{almost surely}.
\]
Thus the paths have the required joint law and their errors on $F$ and $F\times B$ agree almost surely with the errors already bounded above.

Since $F$ and $B$ are finite and, for every $D\in\mathcal L(\cY,\R^n)$,
\[
 \|D\|_{\mathrm F}^2=\sum_{b\in B}\|Db\|_2^2,
\]
the pointwise error estimates imply~\eqref{eq:compact-op-full-coupling-errors} by monotonicity and the quasi-triangle inequality for $\|\cdot\|_{\psi_\alpha}$, after enlarging $C$.

By Proposition~\ref{prop:compact-op-identification}, $\cG(t,x)$ agrees with the finite-sample response for $x\in F$ and $t\in[T]$. For each $v\in\V_\out$, Theorem~\ref{thm:compact-op-finite-mf-coupling} gives, for the same $\Omega_0$,
\[
 \Bigl\|\mathbf1_{\Omega_0}\bigl|G^{(e_v^{\mathrm{out}},\theta(t-1))}(x)-\cG^{(e_v^{\mathrm{out}})}(t,x)\bigr|\Bigr\|_{\psi_\alpha}
 \le C d_\final^{-1/2}(\log d_{\min})^\beta.
\]
Bounding the maximum of the Euclidean errors by the sum of the absolute coordinate errors over $F$, $[T]$ and $\V_\out$ gives the response bound by the quasi-triangle inequality.

For smaller $d_{\min}$, take the product of the ANN probability space with $(S,\mathcal B(S),\lambda)$ and set $\Omega_0=\varnothing$. Both norm bounds then hold with zero left-hand sides, and we can enlarge $C$ so that $C\exp(-c d_{\min}^\alpha)\ge1$ throughout this range.
\end{proof}

On an extension with projection $\rho:\widehat\Omega\to\Omega$, we identify each ANN event $A\in\mathcal F$ with $\rho^{-1}(A)$, so that $\widehat\P(\rho^{-1}(A))=\P(A)$.

\begin{cor}[Activation and response errors on finite sets]
\label{cor:compact-op-ann-output-finite}
Let $F\subseteq\cX$ be finite with $X_{\mathrm{tr}}\subseteq F$ and let $\eta>0$. Set
\[
 R_F:=\max_{y\in F,\,t\in[T]}\|G^{(\theta(t-1))}(y)-\cG(t,y)\|_2.
\]
For any coupling as in Proposition~\ref{prop:compact-op-full-coupling}, put
\[
 \begin{aligned}
 E_F:=\max\Bigl\{&\max_{\substack{t\in[T],\ y\in F,\ v\in\V_\hidd\\ e\in\bar\E_\In(v)}}
 \|G^{(e,\theta(t-1))}(y)-\widehat{\cG}^{(e)}(t,y)\|_{2,\cD(v)},\\
 &\max_{\substack{t\in[T],\ y\in F,\ v\in\V_\hidd\\ e\in\bar\E_\out(v)}}
 \|A^{(e,\theta(t-1))}(y)-\widehat{\cA}^{(e)}(t,y)\|_{2,\cD(v)}\Bigr\}.
 \end{aligned}
\]
Then there exist $C,c,a>0$, depending only on the data in Setting~\ref{setting:compact-op}, $F$ and $\eta$, such that
\[
 \widehat\P\bigl(\max\{E_F,R_F\}>\eta\bigr)\le C\exp(-c d_{\min}^a).
\]
\end{cor}
\begin{proof}
For the given coupling, the error estimates in Proposition~\ref{prop:compact-op-full-coupling} hold with constants $C,c,\alpha,\beta>0$ depending only on $F$ and the data in Setting~\ref{setting:compact-op} and an event $\Omega_0$ with $\widehat\P(\Omega_0^c)\le C\exp(-c d_{\min}^\alpha)$. Since $\|D\|_{2,n}=n^{-1/2}\|D\|_{\mathrm F}$ and $\cD(v),d_\final\ge d_{\min}$ for $v\in\V_\hidd$, bounding the maximum over edges and times by the sum and applying the quasi-triangle inequality gives
\[
 \bigl\|\mathbf1_{\Omega_0}\max\{E_F,R_F\}\bigr\|_{\psi_\alpha}
 \le C'd_{\min}^{-1/2}(\log d_{\min})^\beta\le C''d_{\min}^{-1/4}.
\]
Thus Markov's inequality applied to the exponential moment yields
\[
 \begin{aligned}
 \widehat\P\bigl(\max\{E_F,R_F\}>\eta\bigr)
 &\le\widehat\P(\Omega_0^c)+\widehat\P\bigl(\mathbf1_{\Omega_0}\max\{E_F,R_F\}>\eta\bigr)\\
 &\le C\exp(-c d_{\min}^\alpha)+2\exp\!\left[-(\eta/C'')^\alpha d_{\min}^{\alpha/4}\right].
 \end{aligned}
\]
\end{proof}

\subsubsection{Regularity of the finite ANN}
\label{sec:compact-op-ann-regularity}

In the normalized norms $\|\cdot\|_{2,n}$ we prove width-independent Lipschitz bounds for the forward activations and $1/2$-H\"older bounds for the backward increments when one input belongs to a prescribed finite set $F$. The output error on $X_{\mathrm{tr}}$ controls the training signals $z_k^{(t)}$. We use empirical $p$-norms of the training post-activations to bound the weight updates, and those of the pre-activations on $F$ to bound the backward increments.

\begin{lemma}[Empirical moments at hidden vertices]\label{lem:compact-op-ann-empirical-moments}
Let $X\subseteq\cX$ be compact and $p\ge2$. There is $C_{X,p}<\infty$, depending only on $X,p$ and the data in Setting~\ref{setting:compact-op}, with the following property. For each finite $F\subseteq X$, let $\Omega_p(X,F)$ be the event that for every $x\in F$, $t\in[T]$ and $e=(u,v)\in\bar\E$,
\[
 \begin{aligned}
 \|A^{(e,\theta(t-1))}(x)\|_{p,\cD(u)}&\le C_{X,p}, &&\text{if }u\in\V_\hidd,\\
 \|G^{(e,\theta(t-1))}(x)\|_{p,\cD(v)}&\le C_{X,p}, &&\text{if }v\in\V_\hidd.
 \end{aligned}
\]
\setlength{\emergencystretch}{2em}%
There are $C,c,a>0$, depending only on $X,p,F$ and the data in Setting~\ref{setting:compact-op}, such that $\P(\Omega_p(X,F)^c)\le C\exp(-c d_{\min}^a)$.
\end{lemma}
\begin{proof}
By adjoining $X_{\mathrm{tr}}$ to both $X$ and $F$, we may assume $X_{\mathrm{tr}}\subseteq F\subseteq X$. The enlarged $X$ is compact and determined by the original $X$ and the training data.

By Proposition~\ref{prop:compact-op-full-coupling} with this $F$, there exist a coupling with probability measure $\widehat\P$, constants $C,c,\alpha,\beta>0$ and an event $\Omega_0$ such that $\widehat\P(\Omega_0^c)\le C\exp(-c d_{\min}^\alpha)$ and~\eqref{eq:compact-op-full-coupling-errors} holds. Let $(B,\widehat B,n)$ be an arbitrary triple from either of the families
\[
 \begin{aligned}
 &\Bigl(\bigl(A^{(e,\theta(t-1))}(x),\widehat{\cA}^{(e)}(t,x),\cD(u)\bigr)\Bigr)_{\substack{x\in F,\ t\in[T]\\ e=(u,v)\in\bar\E_\out(\V_\hidd)}},\\
 &\Bigl(\bigl(G^{(e',\theta(t-1))}(x),\widehat{\cG}^{(e')}(t,x),\cD(v')\bigr)\Bigr)_{\substack{x\in F,\ t\in[T]\\ e'=(u',v')\in\bar\E_{\to\hidd}}}.
 \end{aligned}
\]
Since $p\ge2$, the unnormalized $\ell^p$ norm of the row norms is bounded by their $\ell^2$ norm. Hence
\[
 \|B\|_{p,n}\le\|\widehat B\|_{p,n}+\|B-\widehat B\|_{p,n}
 \le\|\widehat B\|_{p,n}+n^{-1/p}\|B-\widehat B\|_{\mathrm F}.
\]
As $n\ge d_{\min}$, the last term is at most one if $\|B-\widehat B\|_{\mathrm F}\le d_{\min}^{1/p}$. We therefore consider the events
\[
 E_1:=\left\{\|\widehat B\|_{p,n}^p\le\E_{\widehat\P}\|\widehat B_1\|^p+1\right\},\qquad
 E_2:=\left\{\|B-\widehat B\|_{\mathrm F}\le d_{\min}^{1/p}\right\}.
\]
The coordinates $(\widehat B_i)_{i\in[n]}$ are independent copies of $\cA^{(e)}(t,x)$ for a triple indexed by $(x,t,e)$ in the first family, and of $\cG^{(e')}(t,x)$ for a triple indexed by $(x,t,e')$ in the second family. On backward edges these copies take values in $\cY^*$. By the supremum bounds in Lemma~\ref{lem:compact-op-regularity}, there are $\gamma,K>0$, depending only on $X,p$ and the data in Setting~\ref{setting:compact-op}, such that $\bigl\|\|\widehat B_i\|^p\bigr\|_{\psi_\gamma}\le K$ for every $i\in[n]$. Consequently, $\E_{\widehat\P}\|\widehat B_1\|^p\le M_{X,p}$ for some $M_{X,p}<\infty$ depending only on $X,p$ and the data in Setting~\ref{setting:compact-op}. Sub-Weibull concentration  (Lemma~\ref{lem:compact-op-average-concentration}) gives $\widehat\P(E_1^c)\le C_1\exp(-c_1 n^{1\wedge\gamma})$ for some $C_1,c_1>0$ depending only on $K$ and $\gamma$.

For $E_2$, the coupling satisfies $\bigl\|\mathbf1_{\Omega_0}\|B-\widehat B\|_{\mathrm F}\bigr\|_{\psi_\alpha}\le C(\log d_{\min})^\beta$. For $d_{\min}\ge2$, Markov's inequality in the exponential moment gives
\[
 \widehat\P(E_2^c)\le\widehat\P(\Omega_0^c)+2\exp\!\left[-\left(\frac{d_{\min}^{1/p}}{C(\log d_{\min})^\beta}\right)^\alpha\right]
 \le C'\exp(-c' d_{\min}^{\alpha/(2p)}).
\]
Enlarge $C'$ to include $d_{\min}=1$. On $E_1\cap E_2$ we obtain
\[
 \|B\|_{p,n}\le (M_{X,p}+1)^{1/p}+1=:C_{X,p}.
\]
A union bound over the finitely many triples gives the claimed estimate for $\P(\Omega_p(X,F)^c)=\widehat\P(\Omega_p(X,F)^c)$.
\end{proof}

\begin{cor}[Empirical moments of the training post-activations]
\label{cor:compact-op-training-postactivations}
For each $p\ge2$ there are $C,c,a>0$, depending only on $p$ and the data in Setting~\ref{setting:compact-op}, such that on an event of the ANN probability space with complement of probability at most $C\exp(-c d_{\min}^a)$, for all $e=(u,v)\in\E$, $\tau\in[T]$, and $k\in[\mathfrak b]$,
\[
 \|A_{\bullet,k}^{(e,\tau)}\|_{p,\cD(u)}\le C,
 \qquad
 \|A_{\bullet,k}^{(\backvec e,\tau)}\|_{p,\cD(v)}\le C.
\]
\end{cor}
\begin{proof}
By Lemma~\ref{lem:compact-op-ann-empirical-moments} with $X=F=X_{\mathrm{tr}}$ and Corollary~\ref{cor:compact-op-ann-output-finite} with $F=X_{\mathrm{tr}}$ and $\eta=1$, there exist $C,c,a>0$ and an event $\Omega_{\mathrm{tr},p}$ with $\P(\Omega_{\mathrm{tr},p}^c)\le C\exp(-c d_{\min}^a)$ such that on $\Omega_{\mathrm{tr},p}$, for every $t\in[T]$, $k\in[\mathfrak b]$ and $e=(u,v)\in\E$,
\[
 \begin{aligned}
 \|A_{\bullet,k}^{(e,t)}\|_{p,\cD(u)}&\le C, &&u\in\V_\hidd,\\
 \|A^{(\backvec e,\theta(t-1))}(x_k^{(t)})\|_{p,\cD(v)}&\le C, &&v\in\V_\hidd,\\
 \|G^{(\theta(t-1))}(x_k^{(t)})-\cG(t,x_k^{(t)})\|_2&\le1.
 \end{aligned}
\]
The last inequality and continuity of the loss gradients give
\[
 \max_{t\in[T],\,k\in[\mathfrak b]}\|z_k^{(t)}\|_2
 \le \max_{t\in[T],\,k\in[\mathfrak b]}
 \sup_{\substack{y\in\cY\\\|y-\cG(t,x_k^{(t)})\|_2\le1}}\|\nabla\cL_k^{(t)}(y)\|_2<\infty.
\]
Thus on $\Omega_{\mathrm{tr},p}$, for every $t\in[T]$, $k\in[\mathfrak b]$ and $e=(u,v)\in\E$ with $v\in\V_\hidd$,
\[
 \|A_{\bullet,k}^{(\backvec e,t)}\|_{p,\cD(v)}
 \le \|z_k^{(t)}\|_2\|A^{(\backvec e,\theta(t-1))}(x_k^{(t)})\|_{p,\cD(v)}
 \le C.
\]
At the boundary, $A_{\bullet,k}^{(e,t)}=(x_k^{(t)})_u$ for $u\in\V_\In$ and $A_{\bullet,k}^{(\backvec e,t)}=(z_k^{(t)})_v$ for $v\in\V_\out$, so both bounds hold there as well.
\end{proof}

For $e=(u,v)\in\E$, the optimizer inputs in Lemma~\ref{lem:compact-op-finite-training-update} are $q_{ij,k}^{(e,\tau)}=A_{i,k}^{(\backvec e,\tau)}A_{j,k}^{(e,\tau)}$. Iterating the weight update with $\gamma^{(e)}=1/\cD(u)$ gives, almost surely,
\begin{equation}\label{eq:compact-op-finite-weight-decomposition}
 W^{(e)}(t-1)=(1-r)^{t-1}W^{(e)}(0)+K^{(e,t)},\qquad t\in[T+1],
\end{equation}
where $K^{(e,1)}=0$ and the accumulated updates form the matrix $K^{(e,t)}\in\R^{\cD(v)\times\cD(u)}$ with entries
\begin{equation}\label{eq:compact-op-finite-kernel}
 K_{ij}^{(e,t)}=-\frac1{\cD(u)}\sum_{s=1}^{t-1}(1-r)^{t-1-s}\varphi^{(e,s)}\!\left(
 [A_{i,k}^{(\backvec e,\tau)}A_{j,k}^{(e,\tau)}]_{\tau\in[s],\,k\in[\mathfrak b]}
 \right).
\end{equation}
To see why $K^{(e,t)}$ is the finite-network analogue of $\cK^{(e,t)}$, compare its action on $b\in\R^{\cD(u)}$ with the action of $\cK^{(e,t)}$ on $a\in H_u$, expanding the kernel in Definition~\ref{def:operator-mean-field-dynamics}:
\[
 \begin{aligned}
 (K^{(e,t)}b)_i
 &=-\sum_{s=1}^{t-1}(1-r)^{t-1-s}\frac1{\cD(u)}\sum_{j=1}^{\cD(u)}
 \varphi^{(e,s)}\!\left([q_{ij,k}^{(e,\tau)}]_{\tau\in[s],\,k\in[\mathfrak b]}\right)b_j,\\
 \cK^{(e,t)}a
 &=-\sum_{s=1}^{t-1}(1-r)^{t-1-s}
 \left.\bigl\langle\varphi^{(e,s)}\!\left(\eta\odot\cA^{(e)}(\mathcal T^{(e,s)})\right),a\bigr\rangle_{H_u}\right|_{\eta=\cA^{(\backvec e)}(\mathcal T^{(\backvec e,s)})}.
 \end{aligned}
\]
In each update, the average over the source coordinates $j$ plays the role of the inner product in $H_u$.

\begin{cor}[Frobenius norm bound for the accumulated weight updates]
\label{cor:compact-op-finite-kernel}
\setlength{\emergencystretch}{2em}%
There are $C,c,a>0$, depending only on the data in Setting~\ref{setting:compact-op}, such that on an event $\Omega_{\mathrm K}$ on the ANN probability space with $\P(\Omega_{\mathrm K}^c)\le C\exp(-c d_{\min}^a)$,
\[
 \max_{e=(u,v)\in\E,\,t\in[T+1]}
 \sqrt{\frac{\cD(u)}{\cD(v)}}\|K^{(e,t)}\|_{\mathrm F}\le C.
\]
\end{cor}
\begin{proof}
Choose $p\ge2$ so that $|\varphi^{(e,s)}(h)|^2\le C(1+\|h\|_2^p)$ for all $e,s$. By Corollary~\ref{cor:compact-op-training-postactivations}, there exist~$C,c,a>0$ and an event~$\Omega_{\mathrm K}$ with~$\P(\Omega_{\mathrm K}^c)\le C\exp(-c d_{\min}^a)$ on which both empirical~$p$-norms~$\|A_{\bullet,k}^{(\backvec e,\tau)}\|_{p,\cD(v)}$ and~$\|A_{\bullet,k}^{(e,\tau)}\|_{p,\cD(u)}$ are bounded by~$C$, simultaneously for all~$e=(u,v)\in\E$, $\tau\in[T]$, and~$k\in[\mathfrak b]$. On $\Omega_{\mathrm K}$, applying the polynomial growth bound for the optimizers $\varphi^{(e,s)}$  in \eqref{eq:compact-op-finite-kernel} and using that $T$ and $\mathfrak b$ are fixed gives
\[
 \begin{aligned}
 \frac{\cD(u)}{\cD(v)}\|K^{(e,t)}\|_{\mathrm F}^2
 &\le C\left(1+\frac1{\cD(u)\cD(v)}\sum_{i,j}\sum_{\tau\in[t-1],\,k\in[\mathfrak b]}
 |A_{i,k}^{(\backvec e,\tau)}|^p |A_{j,k}^{(e,\tau)}|^p\right)\\
 &= C\left(1+\sum_{\tau\in[t-1],\,k\in[\mathfrak b]}
 \|A_{\bullet,k}^{(\backvec e,\tau)}\|_{p,\cD(v)}^p\,
 \|A_{\bullet,k}^{(e,\tau)}\|_{p,\cD(u)}^p\right)\le C.
 \end{aligned}
\]
\end{proof}

For $e\in\E$ and $s\in\{0,\ldots,T\}$, write $W^{(\backvec e)}(s):=W^{(\backvec e,\theta(s))}$ for the rescaled transpose in Notation~\ref{nota:backward_weights_and_activations}.

\begin{cor}[Weight-matrix bounds]
\label{cor:compact-op-weights}
There are $C,c,a>0$, depending only on the data in Setting~\ref{setting:compact-op}, such that there is an event $\Omega_{\mathrm W}$ on the ANN probability space with $\P(\Omega_{\mathrm W}^c)\le C\exp(-c d_{\min}^a)$ on which
\begin{equation}\label{eq:compact-op-weight-bound}
 \max_{\substack{e=(u,v)\in\E\,\cup\,(\backvec\E\cap\bar\E_{\to\hidd})\\s\in\{0,\ldots,T\}}}
 \sqrt{\frac{\cD(u)}{\cD(v)}}\|W^{(e)}(s)\|_{\op}\le C.
\end{equation}
\end{cor}
\begin{proof}
For $e=(u,v)\in\E$, let $\sigma_e^2$ be the variance of each entry of $W^{(e)}(0)$. Apply Lemma~\ref{lem:compact-op-gaussian-matrix-norm} with $m=\cD(v)$, $n=\cD(u)$, $\sigma=\sigma_e$, and $h=\sqrt{m+n}$. Using the $\mu P$ initialization variances, we obtain, except with probability at most $2\exp(-(\cD(u)+\cD(v))/2)$,
\[
 \begin{aligned}
 \sqrt{\frac{\cD(u)}{\cD(v)}}\|W^{(e)}(0)\|_{\op}
 &\le C\sqrt{\frac{\cD(u)}{\cD(v)}}\,\sigma_e\bigl(\sqrt{\cD(u)}+\sqrt{\cD(v)}\bigr)\\
 &=C\begin{cases}
 1+\sqrt{\cD(u)/\cD(v)},&v\in\V_\hidd,\\
 1+\cD(u)^{-1/2},&v\in\V_\out.
 \end{cases}
 \end{aligned}
\]
In the first case, either $\cD(u)=1$ or $e\in\E_\hidd$ and the width-ratio condition~\eqref{eq:compact-op-ratios} bounds $\sqrt{\cD(u)/\cD(v)}$. Every edge has a hidden endpoint, so a union bound gives the initialization estimates simultaneously except with probability at most $C\exp(-c d_{\min})$.

By Corollary~\ref{cor:compact-op-finite-kernel} and a union bound, there is an event $\Omega_{\mathrm W}$ with the claimed probability bound on which the initialization estimates, the bounds on $K^{(e,t)}$ and the decomposition~\eqref{eq:compact-op-finite-weight-decomposition} hold simultaneously. Thus for $e=(u,v)\in\E$ and $s\in\{0,\ldots,T\}$,
\[
 \sqrt{\frac{\cD(u)}{\cD(v)}}\|W^{(e)}(s)\|_{\op}
 \le\sqrt{\frac{\cD(u)}{\cD(v)}}\Bigl(|1-r|^s\|W^{(e)}(0)\|_{\op}+\|K^{(e,s+1)}\|_{\mathrm F}\Bigr)\le C.
\]
For $e=(u,v)\in\E$ with $u\in\V_\hidd$, the rescaled transpose formula \eqref{def W backward} gives
\[
 \sqrt{\frac{\cD(v)}{\cD(u)}}\,\|W^{(\backvec e)}(s)\|_{\op}
 =\begin{cases}
 \|W^{(e)}(s)\|_{\op},&v\in\V_\hidd,\\
 \sqrt{\cD(u)}\,\|W^{(e)}(s)\|_{\op},&v\in\V_\out.
 \end{cases}
\]
In the hidden case, $\cD(v)/\cD(u)$ is bounded; in the output case, $\cD(v)=1$ and $\cD(u)=d_\final$. Thus the forward bounds also give \eqref{eq:compact-op-weight-bound} for these backward edges.
\end{proof}

\begin{cor}[Lipschitz continuity of the forward activations]
\label{cor:compact-op-ann-forward-Lip}
There are $C,c,a>0$, depending only on the data in Setting~\ref{setting:compact-op}, and an event $\Omega_{\mathrm{Lip}}$ on the ANN probability space with $\P(\Omega_{\mathrm{Lip}}^c)\le C\exp(-c d_{\min}^a)$ on which, for every compact $X\subseteq\cX$,
\begin{equation}\label{eq:compact-op-ann-forward-Lip}
 \max_{e=(u,v)\in\E,\,t\in[T]}
 \max\left\{
 \frac{\Lip_X(A^{(e,\theta(t-1))})}{\sqrt{\cD(u)}},
 \frac{\Lip_X(G^{(e,\theta(t-1))})}{\sqrt{\cD(v)}}
 \right\}\le C.
\end{equation}
\end{cor}
\begin{proof}
By Corollary~\ref{cor:compact-op-weights}, there are $C_0,c,a>0$ and an event $\Omega_{\mathrm{Lip}}$ with $\P(\Omega_{\mathrm{Lip}}^c)\le C_0\exp(-c d_{\min}^a)$ on which
\[
 \sqrt{\frac{\cD(u)}{\cD(v)}}\|W^{(e)}(t-1)\|_{\op}\le C_0,
 \qquad e=(u,v)\in\E,\quad t\in[T].
\]
By the forward recursion in Definition~\ref{forward construction} and global Lipschitzness of the activation functions, for every $e=(u,v)\in\E$ and $t\in[T]$,
\[
 \begin{aligned}
 \frac{\Lip_X(A^{(e,\theta(t-1))})}{\sqrt{\cD(u)}}
 &\le\begin{cases}
 1,&u\in\V_\In,\\
 C\displaystyle\max_{\mathfrak e\in\E_\In(u)}
 \frac{\Lip_X(G^{(\mathfrak e,\theta(t-1))})}{\sqrt{\cD(u)}},&u\in\V_\hidd,
 \end{cases}\\
 \frac{\Lip_X(G^{(e,\theta(t-1))})}{\sqrt{\cD(v)}}
 &\le\sqrt{\frac{\cD(u)}{\cD(v)}}\|W^{(e)}(t-1)\|_{\op}
 \frac{\Lip_X(A^{(e,\theta(t-1))})}{\sqrt{\cD(u)}}.
 \end{aligned}
\]
On $\Omega_{\mathrm{Lip}}$, induction in topological order starting at the input vertices gives \eqref{eq:compact-op-ann-forward-Lip} with a constant depending only on the data in Setting~\ref{setting:compact-op}.
\end{proof}

We have bounded the trained weight matrices and established Lipschitz bounds for the forward activations. At a hidden vertex, each backward post-activation is a sum of products of backward pre-activations and partial derivatives of forward activation functions. To bound the backward increments, we therefore also need to control the increments of these derivatives weighted by the backward pre-activations.

\begin{prop}[Increment bound for backward activation functions]\label{prop:compact-op-backward-activation-increment}
There are $C'>0$ and $m\ge2$, depending only on the data in Setting~\ref{setting:compact-op}, such that for every $v\in\V_\hidd$, $e\in\E_\In(v)$, $x_1,x_2\in\R^{\E_\In(v)}$ and $\backvec x_1,\backvec x_2\in\R^{\E_\out(v)}$,
\begin{equation}\label{eq:compact-op-backward-activation-increment}
 \begin{aligned}
 &|\Psi^{(\backvec e)}(x_1,\backvec x_1)-\Psi^{(\backvec e)}(x_2,\backvec x_2)|^2\\
 &\quad\le C'\|\backvec x_1-\backvec x_2\|_2^2
 +C'(1+\|x_2\|_2+\|\backvec x_2\|_2)^m\|x_1-x_2\|_2.
 \end{aligned}
\end{equation}
\end{prop}
\begin{proof}
Let $v\in\V_\hidd$ and $e\in\E_\In(v)$. Choose $m\ge2$ so that $m/2$ is a common pseudo-Lipschitz exponent for the finitely many backward activation functions $\Psi^{(\backvec e)}$ at hidden vertices. There is a constant $C>0$, depending only on the data in Setting~\ref{setting:compact-op}, such that for all $x_1,x_2\in\R^{\E_\In(v)}$ and $\backvec x\in\R^{\E_\out(v)}$,
\begin{equation}\label{eq:compact-op-backward-fixed-signal}
 |\Psi^{(\backvec e)}(x_1,\backvec x)-\Psi^{(\backvec e)}(x_2,\backvec x)|^2
 \le C(1+\|x_2\|_2+\|\backvec x\|_2)^m\|x_1-x_2\|_2.
\end{equation}
For $\|x_1-x_2\|_2\le1$, square the pseudo-Lipschitz bound and use $\|x_1\|_2\le1+\|x_2\|_2$ and $\|x_1-x_2\|_2^2\le\|x_1-x_2\|_2$. For $\|x_1-x_2\|_2>1$, write
\[
 \begin{aligned}
 &|\Psi^{(\backvec e)}(x_1,\backvec x)-\Psi^{(\backvec e)}(x_2,\backvec x)|^2\\
 &\quad=\left|\sum_{e'\in\E_\out(v)}
 \bigl(\partial_{x_e}\Psi^{(e')}(x_1)-\partial_{x_e}\Psi^{(e')}(x_2)\bigr)\backvec x_{e'}\right|^2
 \le C\|\backvec x\|_2^2.
 \end{aligned}
\]
The partial derivatives are bounded by the global Lipschitz assumption in Setting~\ref{setting:compact-op}. Since $m\ge2$ and $\|x_1-x_2\|_2>1$, the last bound implies \eqref{eq:compact-op-backward-fixed-signal} in this case as well.

For $\backvec x_1,\backvec x_2\in\R^{\E_\out(v)}$, we obtain
\[
 \begin{aligned}
 &|\Psi^{(\backvec e)}(x_1,\backvec x_1)-\Psi^{(\backvec e)}(x_2,\backvec x_2)|^2\\
 &\quad\overset{\mathrm{(i)}}{=}
 \bigl|\Psi^{(\backvec e)}(x_1,\backvec x_1-\backvec x_2)
 +\Psi^{(\backvec e)}(x_1,\backvec x_2)-\Psi^{(\backvec e)}(x_2,\backvec x_2)\bigr|^2\\
 &\quad\overset{\mathrm{(ii)}}{\le}
 2|\Psi^{(\backvec e)}(x_1,\backvec x_1-\backvec x_2)|^2
 +2|\Psi^{(\backvec e)}(x_1,\backvec x_2)-\Psi^{(\backvec e)}(x_2,\backvec x_2)|^2\\
 &\quad\overset{\mathrm{(iii)}}{\le}
 2|\Psi^{(\backvec e)}(x_1,\backvec x_1-\backvec x_2)|^2
 +2C(1+\|x_2\|_2+\|\backvec x_2\|_2)^m\|x_1-x_2\|_2\\
 &\quad\overset{\mathrm{(iv)}}{=}
 2\left|\sum_{e'\in\E_\out(v)}\partial_{x_e}\Psi^{(e')}(x_1)(\backvec x_1-\backvec x_2)_{e'}\right|^2
 +2C(1+\|x_2\|_2+\|\backvec x_2\|_2)^m\|x_1-x_2\|_2\\
 &\quad\overset{\mathrm{(v)}}{\le}
 2\|\backvec x_1-\backvec x_2\|_2^2\sum_{e'\in\E_\out(v)}|\partial_{x_e}\Psi^{(e')}(x_1)|^2
 +2C(1+\|x_2\|_2+\|\backvec x_2\|_2)^m\|x_1-x_2\|_2\\
 &\quad\overset{\mathrm{(vi)}}{\le}
 C'\|\backvec x_1-\backvec x_2\|_2^2+C'(1+\|x_2\|_2+\|\backvec x_2\|_2)^m\|x_1-x_2\|_2.
 \end{aligned}
\]
Here (i) uses linearity of $\Psi^{(\backvec e)}(x_1,\cdot)$, (ii) uses $|a+b|^2\le2|a|^2+2|b|^2$, (iii) uses \eqref{eq:compact-op-backward-fixed-signal}, and in (iv) we expand the backward activation by Definition~\ref{defin backward activation}. In (v) we applied Cauchy--Schwarz and in (vi) we choose $C'\ge2C$ such that
\[
 2\sum_{e'\in\E_\out(v)}\|\partial_{x_e}\Psi^{(e')}\|_\infty^2\le C'
 \qquad(v\in\V_\hidd,\ e\in\E_\In(v)),
\]
which is possible since the partial derivatives are bounded and the graph is finite.
\end{proof}

To extend the coupling estimates from a finite net $F$ to all of $X$, we need to control the error incurred by replacing an arbitrary input $x\in X$ by a nearby net point $y\in F$. For the backward activations of the ANN, the following lemma allows us to make this error uniformly small by choosing a sufficiently fine net, while requiring empirical moment bounds only at the net points.

\begin{lemma}[Backward increments near a finite set]\label{lem:compact-op-ann-backward-modulus}
Let $X\subseteq\cX$ be compact. There is $C_X<\infty$, depending only on $X$ and the data in Setting~\ref{setting:compact-op}, such that for each finite $F\subseteq X$ there are $C,c,a>0$, depending only on $X,F$ and the data in that setting, and an event $\Omega_F$ with $\P(\Omega_F^c)\le C\exp(-c d_{\min}^a)$. On $\Omega_F$, for all $y\in F$, $x\in X$ with
$\|x-y\|_2\le1$, $t\in[T]$, and $e=(u,v)\in\E$,
\begin{equation}\label{eq:compact-op-ann-backward-modulus}
 \begin{array}{r@{\;}l@{\qquad}l}
 \|A^{(\backvec e,\theta(t-1))}(x)-A^{(\backvec e,\theta(t-1))}(y)\|_{2,\cD(v)}
 &\le C_X\|x-y\|_2^{1/2}, & \text{if }v\in\V_\hidd,\\
 \|G^{(\backvec e,\theta(t-1))}(x)-G^{(\backvec e,\theta(t-1))}(y)\|_{2,\cD(u)}
 &\le C_X\|x-y\|_2^{1/2}, & \text{if }u\in\V_\hidd.
 \end{array}
\end{equation}
\end{lemma}
\begin{proof}
By Proposition~\ref{prop:compact-op-backward-activation-increment}, there are $C'>0$ and $m\ge2$, depending only on the data in Setting~\ref{setting:compact-op}, such that for every $v\in\V_\hidd$, $e\in\E_\In(v)$, $x_1,x_2\in\R^{\E_\In(v)}$ and $\backvec x_1,\backvec x_2\in\R^{\E_\out(v)}$,
\begin{equation}\label{eq:compact-op-ann-psi-increment}
 \begin{aligned}
 &|\Psi^{(\backvec e)}(x_1,\backvec x_1)-\Psi^{(\backvec e)}(x_2,\backvec x_2)|^2\\
 &\quad\le C'\|\backvec x_1-\backvec x_2\|_2^2
 +C'(1+\|x_2\|_2+\|\backvec x_2\|_2)^m\|x_1-x_2\|_2.
 \end{aligned}
\end{equation}
Put $p:=2m$. By Lemma~\ref{lem:compact-op-ann-empirical-moments}, there are constants $C_{X,p},C,c,a>0$ and an event $\Omega_F$ with $\P(\Omega_F^c)\le C\exp(-c d_{\min}^a)$ on which
\begin{equation}\label{eq:compact-op-backward-net-preactivations}
 \sup_{\substack{y\in F,\ s\in[T]\\ e=(u,v)\in\bar\E_{\to\hidd}}}
 \|G^{(e,\theta(s-1))}(y)\|_{p,\cD(v)}\le C_{X,p}.
\end{equation}

\smallskip\noindent\emph{Induction over exploration instances.}
Fix $t\in\{0,\ldots,T-1\}$ and $\vartheta:=\theta(t)$. We prove the bounds at time $t+1$. Define $\IT_0,\IT^\ast\in\II_\IA$ by setting, for every $e\in\bar\E$,
\[
 \IT_0^{(e)}:=\begin{cases}
 t+1,&e\in\E,\\
 t,&e\in\backvec\E,
 \end{cases}
 \qquad (\IT^\ast)^{(e)}:=t+1.
\]
At $\IT_0$ all forward edges have already been explored through time $t+1$. At each subsequent instance $\IT$ we claim that on $\Omega_F$ the bounds in \eqref{eq:compact-op-ann-backward-modulus} at time $t+1$ hold for every $e=(u,v)\in\E$ with $\IT^{(\backvec e)}=t+1$, uniformly for $x_1\in X$ and $x_2\in F$ with $\|x_1-x_2\|_2\le1$. The claim is vacuous at $\IT_0$.

Suppose the claim holds at $\IT$ with $\IT_0\le\IT\le\IT^\ast$ and $\IT\ne\IT^\ast$. Since only backward edges can be incremented, Lemma~\ref{lem:always next IT} gives an edge $e=(u,v)\in\E$ such that
\[
 \IT':=\IT+\mathbf1_{\backvec e}\in\II_\IA,\qquad \IT'\le\IT^\ast,\qquad (\IT')^{(\backvec e)}=t+1.
\]
It suffices to prove the bounds for just this incremented edge $\backvec e$. If $v\in\V_\out$, the claim is trivial since $A^{(\backvec e,\vartheta)}(x_j,z)=z_v$ and $G^{(\backvec e,\vartheta)}(x_j,z)=W^{(\backvec e,\vartheta)}z_v$ for $j\in\{1,2\}$.

Now suppose $v\in\V_\hidd$. For $j\in\{1,2\}$ and $i\in[\cD(v)]$, put
\[
 g_{j,i}:=[G_i^{(\mathfrak e,\vartheta)}(x_j)]_{\mathfrak e\in\E_\In(v)},\qquad
 \backvec g_{j,i}:=[G_i^{(\backvec{e'},\vartheta)}(x_j)]_{e'\in\E_\out(v)}.
\]
Then $A_i^{(\backvec e,\vartheta)}(x_j,z)=\Psi^{(\backvec e)}(g_{j,i},\backvec g_{j,i}z)$.
For $i\in[\cD(v)]$ and $z\in\cY$, substitute $g_{j,i}$ for $x_j$ and $\backvec g_{j,i}z$ for $\backvec x_j$ in \eqref{eq:compact-op-ann-psi-increment}, $j\in\{1,2\}$. Since $\|Dz\|_2\le\|D\|_{\mathrm F}\|z\|_2$ for every $D\in\mathcal L(\cY,\R^{\E_\out(v)})$, we obtain
\[
 \begin{aligned}
 &\|A_i^{(\backvec e,\vartheta)}(x_1)-A_i^{(\backvec e,\vartheta)}(x_2)\|_{\cY^*}^2\\
 &\quad=\sup_{\|z\|_2\le1}\bigl|\Psi^{(\backvec e)}(g_{1,i},\backvec g_{1,i}z)-\Psi^{(\backvec e)}(g_{2,i},\backvec g_{2,i}z)\bigr|^2\\
 &\quad\le C'\|\backvec g_{1,i}-\backvec g_{2,i}\|_{\mathrm F}^2
 +C'(1+\|g_{2,i}\|_2+\|\backvec g_{2,i}\|_{\mathrm F})^m\|g_{1,i}-g_{2,i}\|_2.
 \end{aligned}
\]
Averaging over $i$ and applying Cauchy--Schwarz with $p=2m$ gives
\begin{equation}\label{eq:compact-op-ann-backward-post-increment}
 \begin{aligned}
 &\|A^{(\backvec e,\vartheta)}(x_1)-A^{(\backvec e,\vartheta)}(x_2)\|_{2,\cD(v)}^2\\
 &\quad\le C'\underbrace{\frac1{\cD(v)}\sum_i\|\backvec g_{1,i}-\backvec g_{2,i}\|_{\mathrm F}^2}_{=:\backvec D_v}\\
 &\qquad+C'\left(
 \underbrace{\frac1{\cD(v)}\sum_i\|g_{1,i}-g_{2,i}\|_2^2}_{=:D_v}
 \;\underbrace{\frac1{\cD(v)}\sum_i(1+\|g_{2,i}\|_2+\|\backvec g_{2,i}\|_{\mathrm F})^p}_{=:M_v}
 \right)^{1/2}.
 \end{aligned}
\end{equation}
It therefore suffices to show that, for a constant $C_X$ depending only on $X$ and the data in Setting~\ref{setting:compact-op}, the following bounds hold on $\Omega_F$:
\begin{equation}\label{eq:compact-op-ann-backward-term-bounds}
 \backvec D_v\le C_X\|x_1-x_2\|_2,\qquad D_v\le C_X\|x_1-x_2\|_2^2,\qquad M_v\le C_X.
\end{equation}

For each $e'\in\E_\out(v)$, the edge $\backvec{e'}$ enters $v$ and differs from $\backvec e$. Since $\IT'\le\IT^\ast$, local chronology at $\IT'$ gives
\[
 t+1=(\IT')^{(\backvec e)}\le(\IT')^{(\backvec{e'})}=\IT^{(\backvec{e'})}\le t+1.
\]
Thus the induction hypothesis at $\IT$ applies to every term in the sum over $e'$ below. On $\Omega_F$,
\[
 \begin{aligned}
 \backvec D_v&=\sum_{e'\in\E_\out(v)}\|G^{(\backvec{e'},\vartheta)}(x_1)-G^{(\backvec{e'},\vartheta)}(x_2)\|_{2,\cD(v)}^2\\
 &\le C_X\|x_1-x_2\|_2.
 \end{aligned}
\]
This proves the first inequality in \eqref{eq:compact-op-ann-backward-term-bounds}.

By Corollary~\ref{cor:compact-op-ann-forward-Lip} and a union bound, we may shrink $\Omega_F$, adjusting only the probability constants $C,c,a$, so that on $\Omega_F$,
\[
 \|G^{(\mathfrak e,\vartheta)}(x_1)-G^{(\mathfrak e,\vartheta)}(x_2)\|_{2,\cD(v)}
 \le C_{\mathrm{Lip}}\|x_1-x_2\|_2,\qquad \mathfrak e\in\E_\In(v),
\]
where $C_{\mathrm{Lip}}>0$ depends only on the data in Setting~\ref{setting:compact-op}. Thus
\[
 D_v=\sum_{\mathfrak e\in\E_\In(v)}\|G^{(\mathfrak e,\vartheta)}(x_1)-G^{(\mathfrak e,\vartheta)}(x_2)\|_{2,\cD(v)}^2
 \le |\E_\In(v)|\,C_{\mathrm{Lip}}^2\|x_1-x_2\|_2^2.
\]
This proves the second inequality in \eqref{eq:compact-op-ann-backward-term-bounds}.

For the third inequality in \eqref{eq:compact-op-ann-backward-term-bounds}, Minkowski's inequality and the bound \eqref{eq:compact-op-backward-net-preactivations} at $y=x_2\in F$ and $s=t+1$ give
\[
 \begin{aligned}
 M_v^{1/p}&\le 1+\sum_{\mathfrak e\in\bar\E_\In(v)}\|G^{(\mathfrak e,\vartheta)}(x_2)\|_{p,\cD(v)}\\
 &\le 1+|\bar\E_\In(v)|\,C_{X,p}.
 \end{aligned}
\]

Therefore the first bound from the induction claim follows. For the second we apply Corollary~\ref{cor:compact-op-weights} and a union bound to likewise require the weight-matrix bounds on $\Omega_F$, again adjusting only $C,c,a$ in the probability estimate. For $u\in\V_\hidd$, these bounds and $\|WD\|_{\mathrm F}\le\|W\|_{\op}\|D\|_{\mathrm F}$ give
\[
 \begin{aligned}
 &\|G^{(\backvec e,\vartheta)}(x_1)-G^{(\backvec e,\vartheta)}(x_2)\|_{2,\cD(u)}^2\\
 &\quad\le\frac{\cD(v)}{\cD(u)}\,\|W^{(\backvec e)}(t)\|_{\op}^2
 \|A^{(\backvec e,\vartheta)}(x_1)-A^{(\backvec e,\vartheta)}(x_2)\|_{2,\cD(v)}^2
 \le C_X\|x_1-x_2\|_2.
 \end{aligned}
\]
Taking square roots proves the claim at $\IT'$. After $|\E|$ increments we reach $\IT^\ast\equiv t+1$, so the bounds hold for every backward edge. Taking the maximum over the finitely many edges and times gives a common $C_X$.
\end{proof}

\begin{cor}[ANN increments near finite sets and Lipschitz bounds for the responses]
\label{cor:compact-op-ann-increments}
Let $X\subseteq\cX$ be compact. There exists $L_X>0$, depending only on $X$ and the data in Setting~\ref{setting:compact-op}, such that for every $\varepsilon>0$ there exists $\delta>0$, depending only on $X$, $\varepsilon$ and the data in that setting, with the following property.

For each finite $F\subseteq X$ there exist $C_F,c_F,a_F>0$, depending only on $X$, $F$, $\varepsilon$ and the data in Setting~\ref{setting:compact-op}, such that for every mean-field coupling as in Proposition~\ref{prop:compact-op-full-coupling} there is an event $\Omega_F$ in the extended probability space so that
\[
 \P\bigl(\Omega_F^c\bigr)\le C_F\exp(-c_F d_{\min}^{a_F})
\]
and on $\Omega_F$ the following bounds hold simultaneously for every $t\in[T]$.
\begin{enumerate}
\item\label{itm:compact-op-ann-increments} \emph{Activations at hidden vertices.} For every $v\in\V_\hidd$ and all $x\in X$, $y\in F$ with $\|x-y\|_2\le1$,
\[
 \begin{aligned}
 \|G^{(e,\theta(t-1))}(x)-G^{(e,\theta(t-1))}(y)\|_{2,\cD(v)}
 &\le L_X\|x-y\|_2^{1/2}, &&e\in\bar\E_\In(v),\\
 \|A^{(e,\theta(t-1))}(x)-A^{(e,\theta(t-1))}(y)\|_{2,\cD(v)}
 &\le L_X\|x-y\|_2^{1/2}, &&e\in\bar\E_\out(v).
 \end{aligned}
\]
\item\label{itm:compact-op-response-lipschitz} \emph{Responses on the whole of $X$.} For all $x,y\in X$,
\[
 \begin{aligned}
 \|G^{(\theta(t-1))}(x)-G^{(\theta(t-1))}(y)\|_2&\le L_X\|x-y\|_2,\\
 \|\cG(t,x)-\cG(t,y)\|_2&\le L_X\|x-y\|_2.
 \end{aligned}
\]
(The second inequality holds also deterministically and outside of $\Omega_F$.)
\item\label{itm:compact-op-coupled-increments} \emph{Coupled mean-field activations at hidden vertices.} For every $v\in\V_\hidd$ and all $x,y\in X$ with $\|x-y\|_2\le\delta$,
\[
 \begin{aligned}
 \|\widehat{\cG}^{(e)}(t,x)-\widehat{\cG}^{(e)}(t,y)\|_{2,\cD(v)}
 &\le\varepsilon, &&e\in\bar\E_\In(v),\\
 \|\widehat{\cA}^{(e)}(t,x)-\widehat{\cA}^{(e)}(t,y)\|_{2,\cD(v)}
 &\le\varepsilon, &&e\in\bar\E_\out(v).
 \end{aligned}
\]
\end{enumerate}
\end{cor}
\begin{proof}
On forward edges, both inequalities in~\eqref{itm:compact-op-ann-increments} are weakenings of the Lipschitz bounds in Corollary~\ref{cor:compact-op-ann-forward-Lip}, since
\[
 \|x-y\|_2\le\|x-y\|_2^{1/2}\qquad\text{whenever }\|x-y\|_2\le1.
\]
On backward edges, both inequalities are established in Lemma~\ref{lem:compact-op-ann-backward-modulus}.

For~\eqref{itm:compact-op-response-lipschitz}, the definitions of the two responses give, for every $t\in[T]$,
\[
 \begin{aligned}
 \Lip_X(G^{(\theta(t-1))})^2
 &\le\sum_{w\in\V_\out}\Lip_X(G^{(e_w^{\mathrm{out}},\theta(t-1))})^2,\\
 \Lip_X(\cG(t,\cdot))^2
 &\le\sum_{w\in\V_\out}\Lip_X(\cG^{(e_w^{\mathrm{out}})}(t,\cdot))^2.
 \end{aligned}
\]
Since $\cD(w)=1$ for $w\in\V_\out$, Corollary~\ref{cor:compact-op-ann-forward-Lip} bounds every summand in the first sum on $\Omega_{\mathrm{Lip}}$. Since $H_w=\R$ for $w\in\V_\out$, Proposition~\ref{prop:compact-op-forward-lipschitz} bounds every summand in the second sum deterministically. Both bounds depend only on the data in Setting~\ref{setting:compact-op}. Thus a common $L_X$ for~\eqref{itm:compact-op-ann-increments} and~\eqref{itm:compact-op-response-lipschitz} can be chosen to depend only on $X$ and these data.

For~\eqref{itm:compact-op-coupled-increments}, fix $\varepsilon>0$, $v\in\V_\hidd$, $t\in[T]$ and $e\in\bar\E_\out(v)$. For $x,y\in X$,
\[
 \|\widehat{\cA}^{(e)}(t,x)-\widehat{\cA}^{(e)}(t,y)\|_{2,\cD(v)}^2
 =\frac{1}{\cD(v)}\sum_{i=1}^{\cD(v)}
 \|\widehat{\cA}^{(e)}_i(t,x)-\widehat{\cA}^{(e)}_i(t,y)\|^2,
\]
where $\|\cdot\|$ denotes the absolute value on forward edges and the dual norm on backward edges. Under any coupling as in Proposition~\ref{prop:compact-op-full-coupling}, the coordinate paths are continuous and are i.i.d. copies of the mean-field post-activation $\cA^{(e)}(t,\cdot)$. By the supremum bound in Lemma~\ref{lem:compact-op-regularity}, $\sup_{x\in X}\|\widehat{\cA}^{(e)}_i(t,x)\|$ is sub-Weibull. The sub-Weibull concentration bound for the empirical modulus of continuity (Lemma~\ref{lem:compact-op-empirical-modulus}) therefore gives $\delta,C_1,c,a>0$, depending only on $X$, $\varepsilon$ and the data in Setting~\ref{setting:compact-op}, and an event $\Omega_{v,t,e}$ with $\P(\Omega_{v,t,e}^c)\le C_1\exp(-c\cD(v)^a)$ on which, for all $x,y\in X$,
\[
 \|x-y\|_2\le\delta
 \quad\Longrightarrow\quad
 \|\widehat{\cA}^{(e)}(t,x)-\widehat{\cA}^{(e)}(t,y)\|_{2,\cD(v)}\le\varepsilon.
\]
The pre-activation bound for $e\in\bar\E_\In(v)$ follows analogously. Since there are only finitely many choices of $v,t,e$, we may take the same $\delta,C_1,c,a$ for all of them.

Since we have considered only finitely many events, intersecting them yields $\Omega_F$ as required.
\end{proof}

\subsubsection{Uniform error bounds}
\label{sec:compact-op-uniform}

\begin{proof}[Proof of Theorem~\ref{thm:compact-op-uniform}]
Fix a compact $X\subseteq\cX$ and $\varepsilon>0$. Replacing $X$ by $X\cup X_{\mathrm{tr}}$, we may assume $X_{\mathrm{tr}}\subseteq X$.

\emph{Choice of the net.} By Corollary~\ref{cor:compact-op-ann-increments} with tolerance $\varepsilon/3$, there exist $L_X>0$, depending only on $X$ and the data in Setting~\ref{setting:compact-op}, and $\delta>0$, depending only on $X$, $\varepsilon$ and the data in that setting, such that for a finite $\delta$-net $F$ over $X$ there exist $C_F,c_F,a_F>0$, depending only on $X$, $F$, $\varepsilon$ and the data in Setting~\ref{setting:compact-op}, with the following property: for every coupling for $F$ as in Proposition~\ref{prop:compact-op-full-coupling}, there is an event $\Omega_\varepsilon$ on which~\eqref{itm:compact-op-ann-increments}--\eqref{itm:compact-op-coupled-increments} of the corollary hold simultaneously, with
\[
 \widehat\P(\Omega_\varepsilon^c)\le C_F\exp(-c_F d_{\min}^{a_F}).
\]
We may take $\delta\le1$ and $L_X\sqrt\delta\le\varepsilon/3$, and $F$ finite with $X_{\mathrm{tr}}\subseteq F$. We fix any such coupling for $F$ and a corresponding event $\Omega_\varepsilon$ for the remainder of the proof.

\emph{Coupling and regularity.} For each $v\in\V_\hidd$, $t\in[T]$ and $e\in\bar\E_\In(v)\cup\bar\E_\out(v)$, write
\[
 H^{(v,t,e)}:=\begin{cases}
 G^{(e,\theta(t-1))}, & e\in\bar\E_\In(v),\\[0.4em]
 A^{(e,\theta(t-1))}, & e\in\bar\E_\out(v),
 \end{cases}
 \qquad
 \widehat H^{(v,t,e)}:=\begin{cases}
 \widehat{\cG}^{(e)}(t,\cdot), & e\in\bar\E_\In(v),\\[0.4em]
 \widehat{\cA}^{(e)}(t,\cdot), & e\in\bar\E_\out(v),
 \end{cases}
\]
where $\bigl(\widehat{\cG}^{(e)}(t,\cdot)\bigr)_{t\in[T],\,e\in\bar\E_\In(v)}$ and $\bigl(\widehat{\cA}^{(e)}(t,\cdot)\bigr)_{t\in[T],\,e\in\bar\E_\out(v)}$ are the fields at $v$ of the fixed coupling. The coupled forward paths are $C^1$, hence locally Lipschitz, and the coupled backward paths are continuous.

The Lemma~\ref{lem:compact-op-regularity} shows that on each compact $K\subseteq\cX$, $\widehat H^{(v,t,e)}_1$ is Lipschitz as a map into $L^2(\R)$ on forward edges and into $L^2(\cY^*)$ on backward edges. Thus there is $C_K<\infty$ depending only on $K$ and the data in Setting~\ref{setting:compact-op} such that for all $v\in\V_\hidd$, $t\in[T]$, $e\in\bar\E_\In(v)\cup\bar\E_\out(v)$ and $x,y\in K$,
\[
 \begin{aligned}
 \E\|\widehat H^{(v,t,e)}(x)-\widehat H^{(v,t,e)}(y)\|_{\mathrm F}^2
 &=\cD(v)\,\E\|\widehat H^{(v,t,e)}_1(x)-\widehat H^{(v,t,e)}_1(y)\|^2\\
 &\le \cD(v) C_K\|x-y\|_2^2.
 \end{aligned}
\]
This proves that both the coupled forward and backward fields are locally Lipschitz on $\cX$ as maps into $L^2$, using the Euclidean norm for forward fields and the Frobenius norm for backward fields.

\emph{Probability estimates.} By Corollary~\ref{cor:compact-op-ann-output-finite} with tolerance $\varepsilon/3$ and a union bound, we may enlarge $\Omega_\varepsilon^c$, adjusting $C_F,c_F,a_F$, so that on $\Omega_\varepsilon$ we additionally have, for every $y\in F$ and $t\in[T]$,
\[
 \begin{aligned}
 \|G^{(\theta(t-1))}(y)-\cG(t,y)\|_2&\le\frac{\varepsilon}{3},\\
 \|H^{(v,t,e)}(y)-\widehat H^{(v,t,e)}(y)\|_{2,\cD(v)}&\le\frac{\varepsilon}{3},
 \end{aligned}
\]
where the second bound holds for every $v\in\V_\hidd$ and $e\in\bar\E_\In(v)\cup\bar\E_\out(v)$.

\emph{Uniform error estimates.} Since~\eqref{itm:compact-op-coupled-increments} remains valid for any smaller radius, we may assume that $\delta$ was chosen before fixing $F$ so that $\delta\le1$ and $L_X\sqrt\delta\le\varepsilon/3$. On $\Omega_\varepsilon$, take $x\in X$ and choose $y\in F$ with $\|x-y\|_2\le\delta$. For every $v\in\V_\hidd$, $t\in[T]$ and $e\in\bar\E_\In(v)\cup\bar\E_\out(v)$, we have
\[
 \begin{aligned}
 \|H^{(v,t,e)}(x)-\widehat H^{(v,t,e)}(x)\|_{2,\cD(v)}
 &\le\|H^{(v,t,e)}(x)-H^{(v,t,e)}(y)\|_{2,\cD(v)}\\
 &\quad+\|H^{(v,t,e)}(y)-\widehat H^{(v,t,e)}(y)\|_{2,\cD(v)}\\
 &\quad+\|\widehat H^{(v,t,e)}(y)-\widehat H^{(v,t,e)}(x)\|_{2,\cD(v)}\\
 &\le L_X\sqrt\delta+\frac{\varepsilon}{3}+\frac{\varepsilon}{3}\le\varepsilon.
 \end{aligned}
\]
Since $\|D\|_{2,\cD(v)}=\|D\|_{\mathrm F}/\sqrt{\cD(v)}$ for $D:=H^{(v,t,e)}(x)-\widehat H^{(v,t,e)}(x)$, this proves~\eqref{eq:compact-op-uniform-G} for $e\in\bar\E_\In(v)$ and~\eqref{eq:compact-op-uniform-A} for $e\in\bar\E_\out(v)$. Finally, for every $t\in[T]$,
\[
 \begin{aligned}
 \|G^{(\theta(t-1))}(x)-\cG(t,x)\|_2
 &\le \|G^{(\theta(t-1))}(x)-G^{(\theta(t-1))}(y)\|_2+\frac{\varepsilon}{3}\\
 &\quad+\|\cG(t,y)-\cG(t,x)\|_2\\
 &\le 2L_X\delta+\frac{\varepsilon}{3}\le\varepsilon.
 \end{aligned}
\]
\end{proof}

\appendix
\section{Finite-sample mean-field dynamics}
\label{sec:compact-op-finite-mf}

We extend the finite mean-field activation law, its regularity, and the finite-width coupling of \cite{altrock:hal-05765241} to finite sets $X\subseteq\cX$ and $Z\subseteq\cY$.

\begin{defi}[Pseudo-Lipschitz maps]\label{def:compact-op-pseudo-lipschitz}
Let $E_1,E_2$ be normed spaces and let $F:E_1\to E_2$ be a map.
We call $F$ \emph{pseudo-Lipschitz} if there are $C<\infty$ and $m\ge0$ such that
\[
 \|F(a)-F(b)\|\le C(1+\|a\|^m+\|b\|^m)\|a-b\|,
 \qquad \forall a,b\in E_1.
\]
\end{defi}

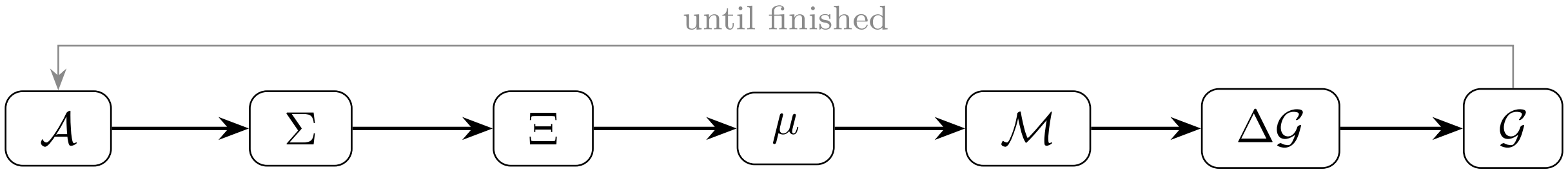
\begin{figure}[H]
  \centering
  \resizebox{\textwidth}{!}{%
    \begin{tikzpicture}[
      quantity/.style={draw,rounded corners,inner xsep=8pt,inner ysep=5pt},
      flow/.style={-{Stealth[length=2.5mm]},thick},
      return/.style={-{Stealth[length=1.8mm]},thin,gray!92}
    ]
      \node[quantity] (activation) at (0,0) {$\cA$};
      \node[quantity] (covariance) at (2,0) {$\Sigma$};
      \node[quantity] (gaussian) at (4,0) {$\Xi$};
      \node[quantity] (memory) at (6,0) {$\mu$};
      \node[quantity] (measurement) at (8,0) {$\mathcal M$};
      \node[quantity] (update) at (10,0) {$\Delta\mathcal G$};
      \node[quantity] (preactivation) at (12,0) {$\mathcal G$};
      \draw[flow] (activation) -- (covariance);
      \draw[flow] (covariance) -- (gaussian);
      \draw[flow] (gaussian) -- (memory);
      \draw[flow] (memory) -- (measurement);
      \draw[flow] (measurement) -- (update);
      \draw[flow] (update) -- (preactivation);
      \draw[return] (preactivation.north) -- ++(0,0.35) coordinate (return-top) --
        node[above,midway,font=\scriptsize,text=gray!92] {until finished}
        (activation.north |- return-top) -- (activation.north);
    \end{tikzpicture}%
  }
  \caption{Computation order for the finite mean-field activation law extended to $X$ and $Z$ in Theorem~\ref{thm:compact-op-finite-mf-law}.}
  \label{fig:full-mf-computation-order}
\end{figure}

\begin{theorem}[Finite mean-field activation law extended to $X$ and $Z$]
\label{thm:compact-op-finite-mf-law}
Let $\IA=(\V,\E,\Psi)$ be an architecture and let
$\IM=\bigl((\varphi^{(e,t)})_{e\in\E,\,t\in[T]},r; (x_k^{(t)})_{k\in[\mathfrak b],t\in[T]},(\cL_k^{(t)})_{t\in[T],\,k\in[\mathfrak b]}\bigr)$
be a training setup with time horizon $T$ and batch size $\mathfrak b$.
Let $(\mathfrak r^{(e)})_{e\in\E_\hidd}$ be strictly positive ratios and put $\mathfrak r^{(\backvec e)}=(\mathfrak r^{(e)})^{-1}$.
Assume that each forward activation function has a pseudo-Lipschitz derivative and that the optimizers and loss-gradient maps are pseudo-Lipschitz.
For all finite sets $X\subseteq\cX$ and $Z\subseteq\cY$, there exist a unique probability law $\nu_{X,Z}$ and a unique family of deterministic training loss gradients $(\mathfrak z_{k,X,Z}^{(t)})_{t\in[T],\,k\in[\mathfrak b]}$ in $\cY$ satisfying the conditions below.

We call $\nu_{X,Z}$ the \emph{extended finite mean-field activation law  induced by $[\IA,\IM,(\mathfrak r^{(e)})_{e\in\E_\hidd}]$ (extended to $X$ and $Z$)}. For $X=Z=\varnothing$, we write $\mathfrak z_k^{(t)}:=\mathfrak z_{k,\varnothing,\varnothing}^{(t)}$ and call these gradients the \emph{mean-field error signals}.

The law $\nu_{X,Z}$ is given by
\begin{equation}\label{eq:compact-op-finite-mf-local-family}
 \begin{aligned}
 \cN_{X\times Z}^{(v)}
 &:=\Bigl(\bigl(\cG^{(e)}([T]\times X)\bigr)_{e\in\E_\In(v)},
          \bigl(\cG^{(\backvec e)}([T]\times X\times Z)\bigr)_{e\in\E_\out(v)},\\
 &\qquad\quad\bigl(\cA^{(e)}([T]\times X)\bigr)_{e\in\E_\out(v)},
          \bigl(\cA^{(\backvec e)}([T]\times X\times Z)\bigr)_{e\in\E_\In(v)}\Bigr),\\
 \nu_{X,Z}&=\Law\!\left(\bigl(\cN_{X\times Z}^{(v)}\bigr)_{v\in\V_\hidd}\right),
 \end{aligned}
\end{equation}
where the pre- and post-activations and the training loss gradients are defined by items~1--4 below. The response $\cG_{X,Z}$ in item~2 is deterministic and the same for every such solution.

For each $t\in[T]$ and $e\in\bar\E$, let $\zeta$ range over the following arguments:
\[
 \begin{aligned}
 \zeta=x&\in\{x_k^{(t)}:k\in[\mathfrak b]\}\cup X &&\text{if }e\in\E,\\
 \zeta=(x,z)&\in\{(x_k^{(t)},\mathfrak z_{k,X,Z}^{(t)}):k\in[\mathfrak b]\}\cup(X\times Z) &&\text{if }e\in\backvec\E.
 \end{aligned}
\]

\begin{enumerate}
\item \emph{Covariance operators and Gaussian fields.}
For $e\in\bar\E$ and $s\in\{0,\ldots,T\}$, define the family of training arguments by
\[
 \mathcal T_{X,Z}^{(e,s)}:=
 \begin{cases}
 \bigl((\tau,x_k^{(\tau)})\bigr)_{\tau\in[s],\,k\in[\mathfrak b]},&e\in\E,\\
 \bigl((\tau,x_k^{(\tau)},\mathfrak z_{k,X,Z}^{(\tau)})\bigr)_{\tau\in[s],\,k\in[\mathfrak b]},&e\in\backvec\E.
 \end{cases}
\]
For finite families $I,I'$ of arguments on $e$, write the evaluations as row vectors, e.g., $\cA^{(e)}(I)\in\R^{1\times I}$, and define the Gram kernel by
\[
 \Sigma^{(e)}(I,I'):=\E\bigl[\cA^{(e)}(I)^\dagger\cA^{(e)}(I')\bigr]:\R^{I'}\to\R^I.
\]

For $e\in\bar\E_{\to\hidd}$, the Gaussian evaluations satisfy
\begin{equation}\label{eq:compact-op-finite-mf-gaussian}
 \Xi^{(e)}(I)^\dagger\sim\mathcal N\bigl(0,\Sigma^{(e)}(I,I)\bigr)
 \qquad\text{for every finite evaluation set }I.
\end{equation}
These Gaussian families are mutually independent across distinct extended edges.

\item \emph{Post-activations and boundary values.}
For $e=(u,v)$, set $\cA^{(e)}(t,\zeta)=x_u$ if $e\in\E$ and $u\in\V_\In$, and $\cA^{(e)}(t,\zeta)=z_u$ if $e\in\backvec\E$ and $u\in\V_\out$. For $u\in\V_\hidd$, the post-activation rule is
\begin{equation}\label{eq:compact-op-finite-mf-postactivation}
 \boxed{\cA^{(e)}(t,\zeta)=\begin{cases}
 \Psi^{(e)}\bigl([\cG^{(e')}(t,x)]_{e'\in\E_\In(u)}\bigr),
 &e\in\E,\\[0.3em]
 \displaystyle\sum_{\mathfrak e\in\E_\out(u)}
 \partial_{g_{\backvec e}}\Psi^{(\mathfrak e)}\bigl([\cG^{(e')}(t,x)]_{e'\in\E_\In(u)}\bigr)\,
 \cG^{(\backvec{\mathfrak e})}(t,x,z),
 &e\in\backvec\E.
 \end{cases}}
\end{equation}
The response and training loss gradients satisfy
\begin{equation}\label{eq:compact-op-finite-mf-output}
 \cG_{X,Z}(t,x):=(\cG^{(e_v^{\mathrm{out}})}(t,x))_{v\in\V_\out},
 \qquad
 \mathfrak z_{k,X,Z}^{(t)}=\nabla\cL_k^{(t)}\bigl(\cG_{X,Z}(t,x_k^{(t)})\bigr),\quad \forall k\in[\mathfrak b].
\end{equation}

\item \emph{Memory coefficients and measurements.}
Gaussian regression on $\backvec e$ uses the full family of training and adjoined arguments, including repetitions:
\begin{equation}\label{eq:compact-op-finite-mf-memory-sets}
 \mathcal S_{X,Z}^{(e,t)}:=
 \begin{cases}
 \mathcal T_{X,Z}^{(\backvec e,t-1)}\sqcup\bigl((s,x,z)\bigr)_{s\in[t-1],\,x\in X,\,z\in Z}, & e\in\E,\\
 \mathcal T_{X,Z}^{(\backvec e,t)}\sqcup\bigl((s,x)\bigr)_{s\in[t],\,x\in X}, & e\in\backvec\E.
 \end{cases}
\end{equation}
For $e\in\bar\E_\hidd\cup\E_\In(\V_\out)$, define the deterministic memory coefficient by
\begin{equation}\label{eq:compact-op-finite-mf-memory}
 \mu_{X,Z}^{(e,t)}(\zeta)
 =\bigl[\Sigma^{(\backvec e)}\bigl(\mathcal S_{X,Z}^{(e,t)},\mathcal S_{X,Z}^{(e,t)}\bigr)\bigr]^+
   \E\!\left[\Xi^{(\backvec e)}\bigl(\mathcal S_{X,Z}^{(e,t)}\bigr)^\dagger\cA^{(e)}(t,\zeta)\right].
\end{equation}
Empty histories give zero memory contributions. The measurements satisfy
\begin{equation}\label{eq:compact-op-finite-mf-measurements}
 \boxed{\mathcal M^{(e)}(t,\zeta)=
 \begin{cases}
 \mathfrak r^{(e)}\cA^{(\backvec e)}\bigl(\mathcal S_{X,Z}^{(e,t)}\bigr)\mu_{X,Z}^{(e,t)}(\zeta)+\Xi^{(e)}(t,\zeta),
   & e\in\bar\E_\hidd,\\
 \cA^{(\backvec e)}\bigl(\mathcal S_{X,Z}^{(e,t)}\bigr)\mu_{X,Z}^{(e,t)}(\zeta),
   & e\in\E_\In(\V_\out),\\
 \Xi^{(e)}(t,\zeta), & e\in\bar\E_\out(\V_\bou).
 \end{cases}}
\end{equation}

\item \emph{Accumulated updates and pre-activations.}
Use $\varphi^{(\backvec e,s)}=\varphi^{(e,s)}$ for $e\in\E$.
For $e\in\bar\E\setminus\backvec{\E_\out(\V_\In)}$ and deterministic $\eta\in\R^{1\times(t-1)\mathfrak b}$ indexed by $[t-1]\times[\mathfrak b]$, define
\begin{equation}\label{eq:compact-op-finite-mf-update}
 \begin{aligned}
 \Delta\cG^{(e)}(t,\zeta;\eta)
 &:=-\sum_{s=1}^{t-1}(1-r)^{t-1-s}
 \E\!\left[\varphi^{(e,s)}\!\left(
 \eta|_{[s]\times[\mathfrak b]}\odot\cA^{(e)}(\mathcal T_{X,Z}^{(e,s)})
 \right)\cA^{(e)}(t,\zeta)\right]\\
 &\qquad{}\times\begin{cases}
 \mathfrak r^{(e)}, & e\in\backvec{\E_\hidd},\\
 1, & e\in\E\cup\backvec{\E_\In(\V_\out)}.
 \end{cases}
 \end{aligned}
\end{equation}
Here $\odot$ denotes entrywise multiplication. At step $s$, the optimizer uses only the post-activations at the arguments in $\mathcal T_{X,Z}^{(e,s)}$. The pre-activation rule is
\begin{equation}\label{eq:compact-op-finite-mf-preactivation}
 \boxed{\cG^{(e)}(t,\zeta)=(1-r)^{t-1}\mathcal M^{(e)}(t,\zeta)
   +\Delta\cG^{(e)}\bigl(t,\zeta;\cA^{(\backvec e)}(\mathcal T_{X,Z}^{(\backvec e,t-1)})\bigr)}.
\end{equation}
\end{enumerate}
\end{theorem}
\begin{proof}
Enumerate $X\times Z$ as $(x_\ell,z_\ell)_{\ell=1}^n$, using $X\times\{0\}$ instead when $Z=\varnothing$ . We augment $\IM$ to $\widetilde{\IM}$ by appending to each batch the samples and losses
\[
 x_{\mathfrak b+\ell}^{(t)}:=x_\ell,\qquad
 \cL_{\mathfrak b+\ell}^{(t)}(y):=\langle z_\ell,y\rangle,\qquad \ell\in[n],
\]
and setting $\widetilde\varphi^{(e,t)}(g):=\varphi^{(e,t)}(g|_{[t]\times[\mathfrak b]})$, so that only the original samples enter the updates.

The added loss gradients are constant and the optimizers remain pseudo-Lipschitz. Thus, by Theorems~1.22 and~4.4 of~\cite{altrock:hal-05765241}, the mean-field dynamics for $[\IA,\widetilde{\IM},(\mathfrak r^{(e)})_{e\in\E_\hidd}]$ exist with a unique joint law and deterministic outputs and loss gradients. Since $\nabla\cL_{\mathfrak b+\ell}^{(t)}\equiv z_\ell$, the added samples give the prescribed evaluations.

Compared with item~3, we have only repeated forward evaluations or, if $Z=\varnothing$, zero backward evaluations. These leave the $L^2$-span of the Gaussian evaluations on $\backvec e$ unchanged. The memory coefficients represent the orthogonal projection of $\cA^{(e)}(t,\zeta)$ onto this span. Since the corresponding post-activations have the same Gram matrix, the same coefficients give an unchanged linear combination of post-activations. Thus omitting or reinserting the repetitions and zeros preserves the measurements, proving existence and uniqueness as claimed.
\end{proof}

\subsection{Sub-Weibull notation}

Let $Y$ be a real-valued random variable on a probability space $(\Omega,\cF,\P)$ and let $\alpha>0$.
Its sub-Weibull Orlicz (quasi-)norm is
\[
 \|Y\|_{\psi_\alpha}
 =\inf\{c>0:\E\exp((|Y|/c)^\alpha)\le2\}.
\]
Let $Z$ be a finite-dimensional real random vector.
We call $Z$ \emph{componentwise sub-Weibull} if each coordinate has finite such norm for some $\alpha>0$.

By \cite[Theorem~2.1]{vlamar2020}, with their tail parameter $1/\alpha$,
\begin{equation}\label{eq:compact-op-sub-weibull-moments}
 \|Y\|_{\psi_\alpha}\asymp_\alpha\sup_{p\ge1}p^{-1/\alpha}\|Y\|_{L^p},
\end{equation}
where the comparison constants depend only on $\alpha$. The triangle inequality in $L^p$ for $p\ge1$ makes the right-hand side a norm on $L^{\psi_\alpha}$. The equivalence holds also for $0<\alpha<1$, when $\|\cdot\|_{\psi_\alpha}$ may be only a quasi-norm.

The definition also gives, for $K>0$,
\begin{equation}\label{eq:compact-op-sub-weibull-tail}
 \|Y\|_{\psi_\alpha}\le K
 \quad\Longrightarrow\quad
 \P(|Y|>t)\le 2\exp\bigl(-(t/K)^\alpha\bigr),\qquad \forall t\ge0.
\end{equation}
For jointly defined (not necessarily independent) real random variables $U,V$ with finite $\psi_\alpha$ and $\psi_\beta$ norms, respectively, we use the product bound
\begin{equation}\label{eq:compact-op-sub-weibull-product}
 \|UV\|_{\psi_\gamma}\le\|U\|_{\psi_\alpha}\|V\|_{\psi_\beta},
 \qquad \frac1\gamma=\frac1\alpha+\frac1\beta.
\end{equation}
For the product closure, see \cite[Proposition~2.3]{vlamar2020}. The constant one follows by applying weighted AM--GM to $(|U|/a)^\alpha$ and $(|V|/b)^\beta$ with weights $\gamma/\alpha$ and $\gamma/\beta$, then H\"older's inequality to the resulting exponential moment and letting $a\downarrow\|U\|_{\psi_\alpha}$ and $b\downarrow\|V\|_{\psi_\beta}$.

\begin{theorem}[Sub-Weibull regularity of the finite mean-field dynamics]
\label{thm:compact-op-finite-mf-subweibull}
Under the assumptions of Theorem~\ref{thm:compact-op-finite-mf-law}, all random vectors at training and prescribed arguments are componentwise sub-Weibull. All Gram matrices and memory coefficients have finite entries, and the update maps $\Delta\cG^{(e)}(t,\zeta;\cdot)$ are everywhere finite and pseudo-Lipschitz. The forward output pre-activations and the error signals $\mathfrak z_{k,X,Z}^{(t)}$ are deterministic.
\end{theorem}
\begin{proof}
For the training setup $\widetilde{\IM}$ constructed in the proof of Theorem~\ref{thm:compact-op-finite-mf-law}, \cite[Theorem~4.4]{altrock:hal-05765241} gives componentwise sub-Weibull activations, deterministic outputs and error signals, and everywhere finite pseudo-Lipschitz update maps. Each training or prescribed evaluation is a column of these dynamics, so all Gram matrices and cross moments in item~3 are finite. Extending $\eta$ by zero on the added columns and selecting the corresponding coordinate of the augmented update gives $\Delta\cG^{(e)}(t,\zeta;\eta)$ after multiplication by $\mathfrak r^{(e)}$ on backward hidden edges. These linear operations preserve pseudo-Lipschitz continuity.
\end{proof}

\subsection{Finite-width coupling}

\begin{theorem}[Finite-width coupling on finite sets]
\label{thm:compact-op-finite-mf-coupling}
Assume the hypotheses of Theorem~\ref{thm:compact-op-finite-mf-law}. Write $\nu_{X,Z}^{(v)}$ for the vertex marginal of $\nu_{X,Z}$ at $v$.
There are $C,c,\alpha,\beta>0$, depending only on $\IA$, $\IM$, $(\mathfrak r^{(e)})_{e\in\E_\hidd}$, $X$, and $Z$, such that the following holds.
Let $\cD$ be a sequence of widths satisfying
\[
 \begin{gathered}
 d_{\min}:=\min_{v\in\V_\hidd}\cD(v)
 \ge\max\{2,T(\mathfrak b+|X|\max\{1,|Z|\})\},\\
 \left|\sqrt{\frac{\cD(u)}{\cD(v)}}-\mathfrak r^{(e)}\right|
 \le d_{\min}^{-1/2},\qquad \forall e=(u,v)\in\bar\E_\hidd,
 \end{gathered}
\]
and let $\theta$ be an $[\IA,\IM,\cD]$-training on $(\Omega,\mathcal F,\P)$.
We use Notation~\ref{nota:backward_weights_and_activations} for the finite backward activations.
There is an extension $(\hat\Omega,\hat{\mathcal F},\hat\P)$ carrying mutually independent tuples, for $v\in\V_\hidd$ and $i\in[\cD(v)]$,
\[
 \widehat{\cN}^{(v)}_i
 :=\Bigl(
 (\widehat{\cG}^{(e)}_i(t,\cdot))_{e\in\bar\E_\In(v),\,t\in[T]},
 (\widehat{\cA}^{(e)}_i(t,\cdot))_{e\in\bar\E_\out(v),\,t\in[T]}
 \Bigr)
 \sim\nu_{X,Z}^{(v)}.
\]
These coordinates are functions on $X$ for forward edges and on $X\times Z$ for backward edges. Stacking them over $i$ defines the vector-valued fields $\widehat{\cA}^{(e)}$ and $\widehat{\cG}^{(e)}$.
There is an event $\Omega_0\in\hat{\mathcal F}$ such that
\[
 \hat\P(\Omega_0^c)\le C\exp(-c d_{\min}^{\alpha}).
\]
The following bounds hold for all $t\in[T]$, $e=(u,v)\in\E$ and $x\in X$, and for all $z\in Z$ in the backward bounds.
If $u\in\V_\hidd$,
\begin{align}
 \Bigl\|\mathbf1_{\Omega_0}
 \bigl\|A^{(e,\theta(t-1))}(x)-\widehat{\cA}^{(e)}(t,x)\bigr\|_2\Bigr\|_{\psi_\alpha}
 &\le C(\log d_{\min})^\beta,\\
 \Bigl\|\mathbf1_{\Omega_0}
 \bigl\|G^{(\backvec e,\theta(t-1))}(x,z)-\widehat{\cG}^{(\backvec e)}(t,x,z)\bigr\|_2\Bigr\|_{\psi_\alpha}
 &\le C(\log d_{\min})^\beta.
\end{align}
If $v\in\V_\hidd$,
\begin{align}
 \Bigl\|\mathbf1_{\Omega_0}
 \bigl\|G^{(e,\theta(t-1))}(x)-\widehat{\cG}^{(e)}(t,x)\bigr\|_2\Bigr\|_{\psi_\alpha}
 &\le C(\log d_{\min})^\beta,\\
 \Bigl\|\mathbf1_{\Omega_0}
 \bigl\|A^{(\backvec e,\theta(t-1))}(x,z)-\widehat{\cA}^{(\backvec e)}(t,x,z)\bigr\|_2\Bigr\|_{\psi_\alpha}
 &\le C(\log d_{\min})^\beta.
\end{align}
For $e\in\E_\In(\V_\out)$,
\[
 \Bigl\|\mathbf1_{\Omega_0}
 \bigl\|G^{(e,\theta(t-1))}(x)-\cG^{(e)}(t,x)\bigr\|_2\Bigr\|_{\psi_\alpha}
 \le C d_\final^{-1/2}(\log d_{\min})^\beta.
\]
For $e\in\E\cap\bar\E_{\to\hidd}$ and $k\in[\mathfrak b]$, write $A_{\bullet,k}^{(\backvec e,t)}:=A^{(\backvec e,\theta(t-1))}(x_k^{(t)},z_k^{(t)})$ with the finite-network error signal $z_k^{(t)}$ of Lemma~\ref{lem:compact-op-finite-training-update}. Whenever $x_k^{(t)}\in X$ and $\mathfrak z_{k,X,Z}^{(t)}\in Z$, the coupling also satisfies
\begin{equation}\label{eq:compact-op-training-column-coupling}
 \Bigl\|\mathbf1_{\Omega_0}
 \bigl\|A_{\bullet,k}^{(\backvec e,t)}
       -\widehat{\cA}^{(\backvec e)}(t,x_k^{(t)},\mathfrak z_{k,X,Z}^{(t)})\bigr\|_2\Bigr\|_{\psi_\alpha}
 \le C(\log d_{\min})^\beta.
\end{equation}
\end{theorem}
\begin{proof}
The projected optimizers in the proof of Theorem~\ref{thm:compact-op-finite-mf-law} make $\theta$ an $[\IA,\widetilde{\IM},\cD]$-training with batch size $\mathfrak b+n=\mathfrak b+|X|\max\{1,|Z|\}$. Thus the width assumptions of \cite[Theorems~1.21 and~1.24]{altrock:hal-05765241} hold. These theorems give an extension carrying independent neuron histories with the augmented mean-field laws and an event $\Omega_0$ with $\hat\P(\Omega_0^c)\le C\exp(-c d_{\min}^{\alpha})$. For each edge and time, let $D$ be the matrix of augmented finite-network pre- or post-activations minus its coupled mean-field counterpart, with columns indexed by $[\mathfrak b+n]$. The same theorems give
\[
 \Bigl\|\mathbf1_{\Omega_0}\|D\|_{\op}\Bigr\|_{\psi_\alpha}
 \le C(\log d_{\min})^\beta
 \begin{cases}
 1,&\text{at a hidden vertex},\\
 d_\final^{-1/2},&\text{for an output pre-activation},
 \end{cases}
\]
since the columns for one edge form a submatrix of the corresponding vertex error matrix.

In both networks, column $\mathfrak b+\ell$ evaluates the forward activations at $x_\ell$ and the backward activations at $(x_\ell,z_\ell)$ since $\nabla\cL_{\mathfrak b+\ell}^{(t)}\equiv z_\ell$. Restricting each neuron history to the prescribed evaluations preserves independence and gives the laws $\nu_{X,Z}^{(v)}$ by Theorem~\ref{thm:compact-op-finite-mf-law}. The error bounds follow from $\|D_{\bullet,j}\|_2\le\|D\|_{\op}$ for every $j\in[\mathfrak b+n]$. For \eqref{eq:compact-op-training-column-coupling} take $j=k$: when $x_k^{(t)}\in X$ and $\mathfrak z_{k,X,Z}^{(t)}\in Z$, the mean-field training column $k$ agrees almost surely with the prescribed evaluation at $(x_k^{(t)},\mathfrak z_{k,X,Z}^{(t)})$.
\end{proof}

\section{Auxiliary results}
\label{sec:compact-op-appendix}

We collect results on exploration orders, Gaussian regression, continuity, extension of couplings, Gaussian matrix norms, and empirical estimates.
Each statement uses only its own hypotheses, independently of Setting~\ref{setting:compact-op}.

\subsection{Extension of exploration instances}

\begin{lemma}[An admissible next exploration step]\label{lem:always next IT}
Let $\IA$ be an architecture and let $\IT,\IT^\ast\in\II_\IA$ satisfy $\IT\le\IT^\ast$ componentwise and $\IT\ne\IT^\ast$. Then there is an edge $e_0\in\bar\E$ such that
\[
 \IT^{(e_0)}<(\IT^\ast)^{(e_0)},\qquad
 \hat\IT:=\IT+\mathbf1_{e_0}\in\II_\IA,\qquad
 \hat\IT\le\IT^\ast.
\]
Consequently, any two comparable exploration instances can be joined by a finite chain of admissible single-coordinate increments.
\end{lemma}
\begin{proof}
Define a dependency relation $\mathfrak e\prec e$ on $\bar\E$ by the following rules:
\[
 \begin{array}{ll}
 e=(u,v)\in\E\setminus\E_\out(\V_\In):
 &\mathfrak e\prec e\ \Longleftrightarrow\ \mathfrak e\in\E_\In(u),\\
 e=(u,v)\in\backvec\E\setminus\backvec{\E_\In(\V_\out)}:
 &\mathfrak e\prec e\ \Longleftrightarrow\ \mathfrak e\in\bar\E_\In(u),\\
 e\in\backvec{\E_\In(\V_\out)}:
 &\mathfrak e\prec e\ \Longleftrightarrow\ \mathfrak e\in\E_\In(\V_\out).
 \end{array}
\]
Input edges have no predecessors. This relation is acyclic: forward edges can be ordered topologically, followed by backward edges in reverse topological order, with every predecessor occurring earlier. Local and output chronology give
\begin{equation}\label{eq:compact-op-exploration-dependency}
 \IT^{(e)}\le\IT^{(\mathfrak e)},\qquad
 (\IT^\ast)^{(e)}\le(\IT^\ast)^{(\mathfrak e)}
 \qquad\text{whenever }\mathfrak e\prec e.
\end{equation}
Put
\[
 k:=\min_{e\in\bar\E}\IT^{(e)},\qquad
 S:=\{e:\IT^{(e)}=k\},\qquad
 D:=\{e:\IT^{(e)}<(\IT^\ast)^{(e)}\},\qquad
 S_\ast:=S\cap D.
\]
The set $S_\ast$ is nonempty. Otherwise every coordinate in $S$ would also equal $k$ in $\IT^\ast$, while any $d\in D$ would satisfy $\IT^{(d)}=k+1$ and $(\IT^\ast)^{(d)}\ge k+2$, contradicting one-step balance for $\IT^\ast$.

Choose $e_0\in S_\ast$ with no predecessor in $S_\ast$, using acyclicity. It has no predecessor in $S$ either: if $\mathfrak e\in S$ and $\mathfrak e\prec e_0$, then \eqref{eq:compact-op-exploration-dependency} gives $(\IT^\ast)^{(\mathfrak e)}\ge(\IT^\ast)^{(e_0)}>k$, so $\mathfrak e\in S_\ast$, a contradiction. Thus every predecessor of $e_0$ has time index $k+1$.

Increase the time index of $e_0$ from $k$ to $k+1$, leaving all other time indices unchanged. The same-time local constraints and the output chronology constraints for $e_0$ hold because its predecessors have time index $k+1$. If $e_0$ is forward, its remaining local constraints have left-hand side $k$ and hold because every time index is at least $k$. For other edges, left-hand sides are unchanged and right-hand sides can only increase. Finally,
\[
 \max_e\hat\IT^{(e)}\le k+1
 \le1+\min_e\hat\IT^{(e)},
\]
so one-step balance is preserved. Since $e_0\in D$, also $\hat\IT\le\IT^\ast$. Iterating decreases $\sum_e((\IT^\ast)^{(e)}-\IT^{(e)})$ by one at each step and proves the chain assertion.
\end{proof}

\subsection{Gaussian regression}

\begin{lemma}[Gaussian regression and an adjoint]\label{lem:compact-op-regression}
Let $H$ be a real Hilbert space, let $(\Omega,\cF,\P)$ be a probability space, and let $\mathsf Z:H\to L^2(\Omega,\P;\R)$ be a linear isometry such that $(\mathsf Za)_{a\in H}$ is a centered Gaussian family.
Let $n$ be a nonnegative integer and choose $a_1,\ldots,a_n\in H$.
Put
\[
 Y=(\mathsf Za_1,\ldots,\mathsf Za_n)^\dagger,
 \qquad Q=(\langle a_i,a_j\rangle_H)_{i,j\in[n]}.
\]
Let $\mathscr B\subset\cF$ be a $\sigma$-algebra independent of $\sigma(\mathsf Za:a\in H)$, and let $b$ be a square-integrable real random variable that is $\sigma(Y)\vee\mathscr B$-measurable.
Then
\begin{equation}\label{eq:compact-op-regression}
 \mathsf Z^*b=[a_1\ \cdots\ a_n]Q^+\E[Yb].
\end{equation}
Here $[a_1\ \cdots\ a_n]:\R^n\to H$ maps $(c_i)_{i\in[n]}$ to $\sum_{i=1}^n c_i a_i$.
For $n=0$ the right-hand side is zero.
\end{lemma}
\begin{proof}
Singular Gaussian regression gives, for $a\in H$,
\[
 \E[\mathsf Za\mid\sigma(Y)\vee\mathscr B]
 = (\langle a,a_i\rangle_H)_{i\in[n]}Q^+Y.
\]
Multiply by $b$, take expectations, and use Hilbert-space duality.
For $n=0$, independence and centering give zero.
\end{proof}

\begin{lemma}[A uniform Gaussian regression bound]\label{lem:compact-op-coefficient}
Let $k,\ell$ be nonnegative integers.
Let $U,H$ be independent centered Gaussian column vectors taking values in $\R^k,\R^\ell$, respectively, and let $F:\R^k\times\R^\ell\to\R$ be pseudo-Lipschitz.
Put $Q=\E[UU^\dagger]$.
There are $C>0$ and $m\ge0$, depending only on the dimensions and the pseudo-Lipschitz bounds, such that
\begin{equation}\label{eq:compact-op-coefficient-bound}
 \bigl\|Q^+\E[UF(U,H)]\bigr\|_2
 \le C\bigl(1+\E\|U\|_2^m+\E\|H\|_2^m\bigr).
\end{equation}
\end{lemma}
\begin{proof}
The function $g(u)=\E[F(u,H)]$ is locally Lipschitz with polynomially bounded local Lipschitz constants.
On $S=\ran Q$, its weak gradient $\nabla_Sg$ has the corresponding bound.
Sobolev Gaussian integration by parts on $S$ gives
\[
 \E[Ug(U)]=Q\E[\nabla_Sg(U)].
\]
Polynomial growth ensures integrability.
Since $\nabla_Sg$ takes values in $S$, multiplication by $Q^+$ proves the assertion, including the case $S=\{0\}$.
\end{proof}

\subsection{Continuity}

\begin{defi}[$\varepsilon$-net]\label{def:compact-op-epsilon-net}
Let $(K,d)$ be a metric space and $\varepsilon>0$. A set $F\subseteq K$ is an $\varepsilon$-net of $K$ if for every $x\in K$ there exists $y\in F$ with $d(x,y)\le\varepsilon$.
If $K$ is compact, it has a finite $\varepsilon$-net: take the centres of a finite subcover of the open $\varepsilon$-balls centred at points of $K$. Adjoining any prescribed finite subset of $K$ preserves this property.
\end{defi}

\begin{lemma}[Continuous and $C^1$ modifications on a cube]\label{lem:compact-op-cube-modification}
Let $K\subset\R^d$ be a closed cube and $\gamma>0$. If a real field $U$ satisfies $U(x_0)\in L^{\psi_\gamma}$ at one point of $K$ and
\[
 \|U(x)-U(y)\|_{\psi_\gamma}\le L\|x-y\|_2,\qquad \forall x,y\in K,
\]
then it has a continuous modification with $\sup_K|U|\in L^{\psi_\gamma}$.
If $F$ is $C^1$ into $L^{\psi_\gamma}$ on a neighborhood of $K$ and each component of $\nabla F$ satisfies the increment bound on $K$, then $F$ has a continuous modification on $K$ that is $C^1$ in the interior, with gradient extending continuously to $K$ and $\sup_K|F|+\sup_K\|\nabla F\|_2\in L^{\psi_\gamma}$.
\end{lemma}
\begin{proof}
Rescale to $K=[0,1]^d$. On the dyadic grid of mesh $2^{-n}$ let $M_n$ be the largest absolute increment between adjacent vertices. There are at most $C_d2^{nd}$ such pairs. For $p\ge1$, taking $q=p+n$ and using \eqref{eq:compact-op-sub-weibull-moments} gives
\[
 \|M_n\|_{L^p}\le (C_d2^{nd})^{1/q} C_\gamma L2^{-n}q^{1/\gamma},
 \qquad \sum_{n\ge0}\|M_n\|_{L^p}\le C_{d,\gamma} L p^{1/\gamma}.
\]
Thus $\sum_n M_n\in L^{\psi_\gamma}$. The multilinear interpolants on successive grids differ uniformly by at most $2d M_{n+1}$: within a coarse cell any two fine-grid vertices are joined by at most $2d$ fine edges. The interpolants converge uniformly almost surely to a continuous field with supremum bounded by $|U(0)|+2d\sum_n M_n$. This is a modification since it agrees at dyadic points and $U$ is continuous in probability.

For the second assertion, $\nabla F$ is bounded on $K$ in $L^{\psi_\gamma}$. Integrating along segments in $L^p$ gives $\|F(x)-F(y)\|_{L^p}\le Cp^{1/\gamma}\|x-y\|_2$ for every $p\ge1$. The first assertion therefore gives continuous modifications of $F$ and of each derivative, with the claimed supremum bounds. On every coordinate segment between dyadic points, the $L^2$ fundamental theorem of calculus identifies the increment of $F$ with the integral of the corresponding continuous derivative modification (take dyadic Riemann sums). These identities hold simultaneously on the countable family of such segments and extend by continuity to all coordinate segments. Hence the modified derivatives are the pathwise derivatives in the interior.
\end{proof}

\begin{lemma}[Continuity of finite linear combinations]\label{lem:compact-op-memory-continuity}
Let $m\in\N$, let $K$ be a compact metric space, and let $(V(x))_{x\in K}$ be an $\R^{1\times m}$-valued random field on a probability space $(\Omega,\cF,\P)$, continuous almost surely and in $L^2$.
Let $c:K\to\R^m$ be a bounded deterministic function, with values regarded as column vectors.
If $V(x)c(x)$ is continuous in $L^2$, then it is continuous almost surely and
\begin{equation}\label{eq:compact-op-memory-sup}
 \sup_{x\in K}|V(x)c(x)|
 \le\sup_{x\in K}\|c(x)\|_2\sup_{x\in K}\|V(x)\|_2.
\end{equation}
\end{lemma}
\begin{proof}
The matrix $\Gamma(x)=\E[V(x)^\dagger V(x)]$ is continuous.
The set of $(x,a)$ with $x\in K$, $\|a\|_2\le1$, and $a^\dagger\Gamma(x)a=0$ is compact.
On a countable dense subset, $V(x)a=0$ almost surely; pathwise continuity extends these equalities to the whole set on one event of probability one.
Thus $V(x)$ annihilates $\ker\Gamma(x)$ for every $x$ simultaneously.

If $x_n\to x$, every subsequence has a further subsequence with $c(x_{n_k})\to c_*$.
The two $L^2$ continuity assumptions imply
$V(x)(c_*-c(x))=0$ in $L^2$.
The simultaneous kernel identities and pathwise continuity of $V$ therefore give
$V(x_{n_k})c(x_{n_k})\to V(x)c(x)$ on that same event.
This proves continuity; the supremum bound is immediate.
\end{proof}

\subsection{Extension of finite couplings}

\begin{theorem}[Extension of a finite coupling]\label{prop:compact-op-extension}
Let $S_1,S_2$ be Polish spaces, let $\mu$ be a Borel probability measure on $S_1$, and let $\pi:S_1\to S_2$ be Borel measurable.
Let $Y$ be an $S_2$-valued random variable on a probability space $(\Omega,\cF,\P)$ with $\Law(Y)=\mu\circ\pi^{-1}$.
Then this probability space can be extended to carry an $S_1$-valued random variable $Z$ such that $\Law(Z)=\mu$ and $\pi(Z)=Y$ almost surely, preserving all original random variables and their joint laws.
\end{theorem}
\begin{proof}
Disintegration of $\mu$ with respect to $\pi$ \cite[Theorem~8.5]{kallenberg2021} gives a conditional probability kernel $\nu(y,dz)$, supported on $\pi^{-1}(\{y\})$ for $(\mu\circ\pi^{-1})$-almost every $y$.
On $\Omega\times S_1$, take the product $\sigma$-algebra and the probability measure
\[
 \widetilde\P(d\omega,dz)=\P(d\omega)\nu(Y(\omega),dz).
\]
Pull back the original random variables through the projection onto $\Omega$, and let $Z$ be the $S_1$-coordinate.
The equality $\Law(Y)=\mu\circ\pi^{-1}$ gives $\Law(Z)=\mu$, and the support property gives $\pi(Z)=Y$ almost surely.
The $\Omega$-marginal is $\P$, so all original joint laws are preserved.
\end{proof}

\subsection{Gaussian matrix norm}

\begin{lemma}[Operator norm of a Gaussian matrix]\label{lem:compact-op-gaussian-matrix-norm}
Let $W\in\R^{m\times n}$ have independent $\cN(0,\sigma^2)$ entries, where $m,n\ge1$ and $\sigma>0$. For every $h\ge0$,
\[
 \P\bigl(\|W\|_{\op}>\sigma(\sqrt m+\sqrt n+h)\bigr)\le 2\exp(-h^2/2).
\]
\end{lemma}
\begin{proof}
Apply the upper singular-value bound of \cite[Corollary~5.35]{Vershynin_2012} to $W/\sigma$, whose entries are independent standard normal variables.
\end{proof}

\subsection{Empirical estimates}

\begin{lemma}[Concentration of sub-Weibull averages]\label{lem:compact-op-average-concentration}
Let $Y_1,\ldots,Y_n$ be independent copies of a real random variable with $\|Y_1\|_{\psi_\alpha}\le K$ for some $\alpha,K>0$. For every $\delta>0$ there are $C_\delta,c_\delta>0$, depending only on $\alpha,K,\delta$, such that
\begin{equation}\label{eq:compact-op-average-concentration}
 \P\left(\left|\frac1n\sum_{i=1}^nY_i-\E Y_1\right|>\delta\right)
 \le C_\delta\exp(-c_\delta n^{1\wedge\alpha}).
\end{equation}
\end{lemma}
\begin{proof}
Put $\gamma=1\wedge\alpha$. The centered variables have bounded $\psi_\gamma$ norms by the moment characterization \eqref{eq:compact-op-sub-weibull-moments}. Apply \cite[Theorem~3.1]{KuchibhotlaChakrabortty2022} to these variables with weights $1/n$. With probability at least $1-2e^{-s}$, the absolute centered average is at most
\[
 C\left(\sqrt{s/n}+s^{1/\gamma}/n\right).
\]
Taking $s=c_\delta n^\gamma$ with $c_\delta>0$ sufficiently small makes this bound at most $\delta$.
\end{proof}

\begin{lemma}[Empirical modulus of continuous independent fields]\label{lem:compact-op-empirical-modulus}
Let $Z$ be a random field on a compact metric space $(L,d)$ with continuous paths in a finite-dimensional normed space $E$. Assume $\sup_{x\in L}\|Z(x)\|_E$ is sub-Weibull and let $Z_1,\ldots,Z_n$ be independent copies.
For each $\eta>0$ there are $\delta,C,c,a>0$ such that, for every $n\ge1$,
\begin{equation}\label{eq:compact-op-empirical-modulus}
 \P\left(\sup_{d(x,y)\le\delta}
 \left(\frac1n\sum_{i=1}^n\|Z_i(x)-Z_i(y)\|_E^2\right)^{1/2}>\eta\right)
 \le C\exp(-c n^a).
\end{equation}
\end{lemma}
\begin{proof}
The claim is trivial if $L=\varnothing$. Otherwise, for $i\in[n]$ put
\[
 M_i(\delta):=\sup_{\substack{x,y\in L\\d(x,y)\le\delta}}\|Z_i(x)-Z_i(y)\|_E.
\]
By uniform continuity, $M_i(\delta)\to0$ almost surely as $\delta\downarrow0$. Since $M_i(\delta)\le2\sup_{x\in L}\|Z_i(x)\|_E$, dominated convergence gives $\delta>0$ with $\E M_i(\delta)^2<\eta^2/2$. The supremum in \eqref{eq:compact-op-empirical-modulus} is bounded by $(n^{-1}\sum_{i=1}^n M_i(\delta)^2)^{1/2}$. The result follows from Lemma~\ref{lem:compact-op-average-concentration} applied to the independent sub-Weibull variables $M_i(\delta)^2$.
\end{proof}

\section*{Acknowledgements}

Funded by the Deutsche Forschungsgemeinschaft (DFG, German Research Foundation) under Germany's Excellence Strategy EXC 2044/2 – 390685587, Mathematics Münster: Dynamics–Geometry–Structure.

\bibliographystyle{plain}
\bibliography{biblio}

\end{document}